\documentclass{article}

\usepackage{microtype}
\usepackage{graphicx}
\usepackage{subcaption}
\usepackage{wrapfig}
\usepackage{booktabs} 
\usepackage{tabularray} 
\graphicspath{{figures/}} 

\usepackage{hyperref}

\usepackage[preprint]{icml2027}

\usepackage{amsmath}
\usepackage{amssymb}
\usepackage{mathtools}
\usepackage{amsthm}

\usepackage[capitalize,noabbrev]{cleveref}
\hypersetup{colorlinks=true,linkcolor=red!70!black,linktocpage=false,citebordercolor=blue!70!black,citecolor=blue!70!black,anchorcolor=blue!70!black}

\theoremstyle{plain}
\newtheorem{theorem}{Theorem}[section]
\newtheorem{proposition}[theorem]{Proposition}
\newtheorem{lemma}[theorem]{Lemma}
\newtheorem{corollary}[theorem]{Corollary}
\newtheorem{definition}[theorem]{Definition}
\theoremstyle{definition}

\theoremstyle{remark}
\newtheorem{remark}[theorem]{Remark}
\usepackage[most]{tcolorbox}
\definecolor{resultbg}{HTML}{E2E8F1}
\tcbset{result/.style={enhanced jigsaw,breakable,sharp corners,boxrule=0pt,frame hidden,colback=resultbg,
  boxsep=0pt,left=4pt,right=4pt,top=3pt,bottom=3pt,grow to left by=4pt,grow to right by=4pt,before skip=6pt,after skip=6pt}}
\let\plaintheorem\theorem\let\endplaintheorem\endtheorem
\let\plainproposition\proposition\let\endplainproposition\endproposition
\renewenvironment{theorem}{\begin{tcolorbox}[result]\plaintheorem}{\endplaintheorem\end{tcolorbox}}
\renewenvironment{proposition}{\begin{tcolorbox}[result]\plainproposition}{\endplainproposition\end{tcolorbox}}

\usepackage{tikz}
\usepackage{pgfplots} 
\pgfplotsset{compat=1.18}
\usepgfplotslibrary{fillbetween}
\definecolor{boundline}{HTML}{AD661C}
\definecolor{boundfill}{HTML}{F7DBAA}
\definecolor{cfline}{HTML}{306DA5}

\newif\ifglab\glabtrue\newif\ifgshape\gshapetrue
\colorlet{xifill}{black}\colorlet{xidraw}{black}\colorlet{pfill}{white}
\colorlet{subfill}{black!12}\colorlet{subdraw}{black!55}
\tikzset{
 g xi/.style={circle,fill=xifill,draw=xidraw,line width=0.4pt,inner sep=0pt,minimum size=4.2pt},
 g nd/.style={circle,fill=white,draw=black,line width=0.4pt,inner sep=0pt,minimum size=4.2pt},
 g p/.style={rectangle,fill=pfill,draw=black,line width=0.4pt,inner sep=0pt,minimum size=4.2pt},
 g ie/.style={line width=0.45pt}, g de/.style={line width=1.2pt},
 g sub/.style={fill=subfill,draw=subdraw,line width=0.45pt,line join=round},
 g lab/.style={font=\scriptsize,inner sep=0pt},
 g tlab/.style={font=\tiny,inner sep=0pt}}
\newcommand{\GS}[1]{\ifgshape#1\fi}\newcommand{\GL}[1]{\ifglab#1\fi}
\newcommand{\gtree}[1]{\begin{tikzpicture}[baseline={([yshift=-0.55ex]current bounding box.center)},x=\gunit,y=\gunit,line cap=round,line join=round,anchor=center]#1\end{tikzpicture}}
\newlength{\gunit}
\newcommand{\GXi}{\gtree{\GS{\node[g xi] at (0,0) {};}}}
\newcommand{\GP}{\gtree{\path (-9,-3) rectangle (9,12);\GS{\draw[g ie] (0,0)--(0,9);\node[g nd] at (0,0) {};\node[g p] at (0,9) {};}\GL{\node[g lab,anchor=west] at (2.6,4.5) {$k$};}}}
\newcommand{\GI}{\gtree{\path (-9,-3) rectangle (9,20);\GS{\draw[g ie] (0,0)--(0,8);\filldraw[g sub] (0,8)--(-7,19)--(7,19)--cycle;\node[g nd] at (0,0) {};}\GL{\node[g lab] at (0,15.3) {$\tau$};\node[g lab,anchor=west] at (2.6,5.5) {$k$};}}}
\newcommand{\GJoin}{\gtree{\path (-26,-3) rectangle (26,26);\GS{\filldraw[g sub] (0,0)--(-25,24)--(-6.5,24)--cycle;\filldraw[g sub] (0,0)--(6.5,24)--(25,24)--cycle;}
 \GL{\node[g tlab] at (-12.2,19) {$\tau_1$};\node[g tlab] at (11.9,19) {$\tau_n$};\foreach \d in {-2.6,0,2.6}{\fill (\d,21) circle [radius=0.45pt];}}}}
\newcommand{\GPsi}{\gtree{\GS{\draw[g ie] (0,0)--(0,9);\node[g nd] at (0,0) {};\node[g xi] at (0,9) {};}}}
\newcommand{\GCherry}{\gtree{\GS{\draw[g de] (-5,8.5)--(0,0)--(5,8.5);\node[g nd] at (0,0) {};\node[g xi] at (-5,8.5) {};\node[g xi] at (5,8.5) {};}}}
\newcommand{\GCherryLeaf}{\gtree{\GS{\draw[g de] (-5,8.5)--(0,0)--(5,8.5);\draw[g de] (1.4,17)--(5,8.5)--(8.6,17);
 \node[g nd] at (0,0) {};\node[g nd] at (5,8.5) {};\node[g xi] at (-5,8.5) {};\node[g xi] at (1.4,17) {};\node[g xi] at (8.6,17) {};}}}
\newcommand{\GTwo}{\gtree{\GS{\draw[g ie] (0,0)--(0,9);\node[g xi] at (0,0) {};\node[g xi] at (0,9) {};}}}
\newcommand{\GThree}{\gtree{\GS{\draw[g ie] (0,0)--(0,18);\node[g xi] at (0,0) {};\node[g xi] at (0,9) {};\node[g xi] at (0,18) {};}}}

\newcommand{\GIntegrated}[1]{%
  \scalebox{0.78}{\gtree{\GS{%
    \draw[g ie] (0,-9)--(0,0);
    \node[g nd] at (0,-9) {};
    #1}}}}
\newcommand{\GReaction}[1]{\GIntegrated{%
  \draw[g ie] (0,0)--(0,9*#1);
  \foreach \i in {0,...,#1} {\node[g xi] at (0,9*\i) {};}
}}
\newcommand{\GKPZ}{\GIntegrated{%
  \draw[g de] (-5,9)--(0,0)--(5,9);
  \node[g nd] at (0,0) {};
  \foreach \x in {-5,5} {\node[g xi] at (\x,9) {};}
}}
\newcommand{\GPsiBranches}[3]{%
  \foreach \i in {1,...,#1} {%
    \draw[g ie] (#2,#3)--({#2+8*(\i-(#1+1)/2)},{#3+9});
    \node[g xi] at ({#2+8*(\i-(#1+1)/2)},{#3+9}) {};
  }%
}
\newcommand{\GPower}[1]{\GIntegrated{%
  \GPsiBranches{#1}{0}{0}
  \node[g nd] at (0,0) {};
}}
\newcommand{\GNestedPower}[1]{\GIntegrated{%
  \draw[g ie] (-8,9)--(0,0)--(0,9) (0,0)--(8,9);
  \GPsiBranches{#1}{8}{9}
  \node[g nd] at (0,0) {};
  \node[g nd] at (8,9) {};
  \foreach \x in {-8,0} {\node[g xi] at (\x,9) {};}
}}

\definecolor{ttfut}{gray}{0.50}
\definecolor{ttghost}{gray}{0.80}
\newcommand{\ttPast}[1]{%
  \draw[#1,line width=1.1pt] (0,9.5) .. controls (-5,13) and (-11,14.5) .. (-15.5,20.5);
  \draw[#1,line width=0.75pt] (-15.5,20.5) .. controls (-20,22.5) and (-25,23.5) .. (-29,28);
  \draw[#1,line width=0.75pt] (-15.5,20.5) .. controls (-18,24) and (-21.4,27) .. (-22.4,33.5);
  \draw[#1,line width=0.75pt] (-15.5,20.5) .. controls (-15.6,24) and (-15.9,26) .. (-15.7,30);
  \draw[#1,line width=0.75pt] (-15.5,20.5) .. controls (-13.4,25) and (-10,29) .. (-9.2,36);
  \filldraw[draw=#1,fill=white,line width=0.75pt] (-15.5,20.5) circle [radius=1.45pt];
  \foreach \x/\y in {-29/28,-22.4/33.5,-15.7/30,-9.2/36} {\fill[#1] (\x,\y) circle [radius=1.75pt];}}
\newcommand{\ttFuture}[1]{%
  \draw[#1,line width=1.0pt,dash pattern=on 1.8pt off 1.9pt] (0,9.5) .. controls (5,13) and (11,14.5) .. (15.5,20.5);
  \draw[#1,line width=0.7pt,dash pattern=on 1.8pt off 1.5pt] (15.5,20.5) .. controls (13.4,24) and (10.2,26) .. (9.2,31);
  \draw[#1,line width=0.7pt,dash pattern=on 1.8pt off 1.5pt] (15.5,20.5) .. controls (15.6,26) and (15.9,31) .. (15.7,37.5);
  \draw[#1,line width=0.7pt,dash pattern=on 1.8pt off 1.5pt] (15.5,20.5) .. controls (18,23.5) and (21.4,26) .. (22.4,31);
  \draw[#1,line width=0.7pt,dash pattern=on 1.8pt off 1.5pt] (15.5,20.5) .. controls (20,22.5) and (26,27) .. (29,35);
  \filldraw[draw=#1,fill=white,line width=0.7pt] (15.5,20.5) circle [radius=1.45pt];
  \foreach \x/\y in {9.2/31,15.7/37.5,22.4/31,29/35} {\fill[#1] (\x,\y) circle [radius=1.75pt];}}
\newcommand{\ttpicture}[1]{\begin{tikzpicture}[baseline=(c.base),line cap=round,line join=round,x=1pt,y=1pt]
  \node[inner sep=0pt,outer sep=0pt] (c) at (0,18.2) {};#1\end{tikzpicture}}
\newcommand{\TitleTreeFull}{\ttpicture{\ttFuture{ttfut}\ttPast{black}%
  \draw[line width=1.1pt] (0,9.5)--(0,33.5);
  \draw[line width=1.6pt] (0,0)--(0,9.5);
  \filldraw[fill=white,line width=0.75pt] (0,9.5) circle [radius=1.45pt];
  \fill (0,33.5) circle [radius=1.75pt];
  \filldraw[fill=white,line width=0.9pt] (0,0) circle [radius=2.2pt];}}
\newcommand{\TitleTreePresent}{\ttpicture{\ttFuture{ttghost}\ttPast{ttghost}%
  \fill[cfline!25] (0,33.5) circle [radius=5.2pt];
  \draw[line width=2.1pt,cfline] (0,0)--(0,33.5);
  \fill[cfline] (0,33.5) circle [radius=2.9pt];
  \filldraw[draw=cfline,fill=white,line width=0.9pt] (0,9.5) circle [radius=1.6pt];
  \filldraw[draw=cfline,fill=white,line width=1.1pt] (0,0) circle [radius=2.3pt];}}

\usepackage[textsize=tiny]{todonotes}

\icmltitlerunning{FNO Is Already a Strong Baseline for Learning SPDEs}

\begin{document}

\twocolumn[
  \icmltitle{Don't Worry About the \texorpdfstring{{\color{ttfut}Future}}{Future}, Live in the \texorpdfstring{{\color{cfline}Present}}{Present}: \\ \texorpdfstring{\leavevmode\llap{\smash{\raisebox{13.2pt}{\TitleTreeFull}}\hspace{10pt}}}{}FNO Is Already a Strong Baseline for Learning SPDEs\texorpdfstring{\rlap{\hspace{10pt}\smash{\raisebox{13.2pt}{\TitleTreePresent}}}}{}}

  \icmlsetsymbol{equal}{*}

  \begin{icmlauthorlist}
    \icmlauthor{Dai Shi}{cambridge}
    \icmlauthor{Luke Thompson}{usyd}
    \icmlauthor{Zhiyong Wang}{usyd} 
    \icmlauthor{Junbin Gao}{usyd}
    \icmlauthor{José Miguel Hernández-Lobato}{cambridge}
  \end{icmlauthorlist}

  \icmlaffiliation{cambridge}{University of Cambridge}
  \icmlaffiliation{usyd}{University of Sydney}

  \icmlcorrespondingauthor{Dai Shi}{ds2213@cam.ac.uk}

  \icmlkeywords{Machine Learning, ICML}

  \vskip 0.3in
]

\printAffiliationsAndNotice{}

\begin{abstract}
In learning stochastic partial differential equations (SPDEs), the Fourier neural operator (FNO) usually underperforms SPDE-specific models such as the neural operator with regularity structure (NORS). We find that the weak performance of FNO stems mainly from previous studies supplying the entire Brownian trajectory at every space-time point, which causes information compression in the lifting layer. We prove that this compression imposes a strictly positive lower bound on the error of FNO. To avoid this information loss, we propose FNO with causal features (FNO-CF), which takes the instantaneous Brownian increment as input. FNO-CF requires no prior knowledge of the SPDE while improving on FNO by up to an order of magnitude and even surpassing NORS on the singular dynamical $\boldsymbol{\Phi}^4_2$ model. Although FNO-CF already challenges NORS, we show that the weak performance of NORS across noise resolutions also arises because previous studies renormalise only the solution data and fail to renormalise the input model feature vectors (MFVs). NORS is thus forced to predict a convergent solution from a divergent input. We develop \texttt{BPHZ-Renorm}, the first package for BPHZ renormalisation of MFVs, which reduces the error of NORS by up to another order of magnitude. Our results show that FNO is already a strong baseline for many SPDE benchmarks and that theoretically informed adjustments to existing SPDE-specific models unlock substantial further performance.
Our code and \texttt{BPHZ-Renorm} can be found at \url{https://github.com/EEthanShi/FNO-is-already-clean}.

\end{abstract}

\section{Introduction}

Stochastic partial differential equations (SPDEs) describe the spatiotemporal dynamics of systems subject to random forcing, such as growing interfaces \citep{kardar1986dynamic}, quantum fields \citep{parisi1981perturbation} and turbulent flows \citep{mikulevicius2004stochastic}.
Neural operators (NOs) learn the map from the driving noise to the solution, avoiding the cost of solving the SPDE numerically for each new noise realisation \citep{salvi2022neural,hu2022neural,gong2023deep}.
Among these, the Fourier neural operator (FNO) \citep{li2020fourier} serves as an equation-agnostic baseline, whereas SPDE-specific NOs such as the neural operator with regularity structure (NORS) \citep{hu2022neural} and DLR-Net \citep{gong2023deep} incorporate equation-dependent features.
These features, known as model feature vectors (MFVs), are constructed through iterated integration and multiplication of the driving noise \citep{chevyrev2024feature}.
Such SPDE-specific NOs generally outperform FNO on SPDE benchmarks \citep{li2025spdebench}.

We first show that the poor performance of FNO stems largely from the common practice of supplying the entire Brownian trajectory as input at every space-time point \citep{salvi2022neural,li2025spdebench,shi2026expanding,hu2022neural,gong2023deep}. This forces the initial lifting layer to compress all time steps into a smaller number of channels.
All later layers receive the noise through these channels, so the information loss in this compression is irreversible, even for a deeper or better-trained FNO. We verify this by proving that the smallest FNO error has a positive lower bound whenever the width is below the number of time steps.
To avoid this information loss, we propose FNO with causal features (FNO-CF), which takes the instantaneous Brownian increment as a single scalar input at each space-time point,
and prove that this input removes the lower bound, even at widths below the number of time steps. FNO-CF propagate feature information \textit{without prior knowledge} of the SPDE and improves on FNO by up to an order of magnitude, showing that FNO is already a strong baseline for learning SPDEs with appropriate input features. 
Notably, FNO-CF even surpasses NORS on the singular dynamic $\boldsymbol{\Phi}^4_2$ model, where products in the nonlinear term diverge.

This result is surprising, since MFVs come from the theory of regularity structures, which was developed for singular SPDEs \citep{hairer2014theory}.
It is then natural to ask \emph{what happens to the advantage of SPDE-specific NOs in the singular case?}.
We find that this advantage is again limited by the input, since previous studies renormalize the data of singular SPDEs \citep{li2025spdebench} but not the MFVs of NORS. These MFVs also contain divergent products, so NORS predicts a \textit{converging} solution from a \textit{diverging} input.
To provide NORS with a valid input, we develop \texttt{BPHZ-Renorm}, the first package that renormalizes MFVs according to the Bogoliubov--Parasiuk--Hepp--Zimmermann (BPHZ) renormalization of regularity structures \citep{bruned2019algebraic}.
For each MFV, \texttt{BPHZ-Renorm} locates the divergent products and subtracts their expectations at every place where these products occur in the MFV. These expectations are computed from the noise covariance without fitting to data.
With these renormalized MFVs, the error of NORS on such test data decreases by up to an order of magnitude.

Finally, since the noise is unobserved in practice, we train NOs to both generate the noise and predict the solution, and FNO-CF fits the law of the data better than FNO.
We summarize our main contributions as follows.
\begin{enumerate}
\item We explain FNO's weak performance on SPDEs by analysing the information compression in the lifting layer when the entire Brownian trajectory is supplied as input at every space-time point. We prove that this compression imposes a positive lower bound on FNO's error (Proposition~\ref{prop:bound}) and determines its minimum achievable error (Theorem~\ref{thm:width}).

\item We propose FNO-CF, which takes the instantaneous Brownian increment as input and avoids the information loss in the lifting layer at any width (Theorem~\ref{thm:causal}). It achieves up to an order-of-magnitude improvement over FNO on five SPDE benchmarks (Section~\ref{sec:fno_exp}) and also fits the law of the data better when the noise is unobserved (Section~\ref{sec:generator}).

\item We develop \texttt{BPHZ-Renorm}, the first package for the BPHZ renormalization of MFVs, to remove the mismatch between the diverging input of NORS and the convergent SPDE solution (Section~\ref{sec:renorm}). In cross-truncation evaluation, NORS with the renormalized MFVs performs more consistently, and its error decreases by up to an order of magnitude (Section~\ref{sec:renorm_exp}).
\end{enumerate}


\section{Preliminaries}
\label{sec:prelim}
We consider subcritical SPDEs of the form
\begin{equation}\label{eq:spde}
\partial_t u-\mathcal{L}u=F(u)+G(u)\,\xi\quad\text{in }(0,\infty)\times\mathbb{T}^d,
\end{equation}
with deterministic initial condition $u(0)=u_0$, where $\mathbb{T}^d$ is the $d$-dimensional torus, $\mathcal{L}$ is a linear differential operator of second order, $F$ and $G$ are given nonlinearities of $u$ and its spatial derivatives, and $\xi$ is the
time derivative $\xi=\partial_tW$ of a Wiener process $W(t,x)=\sum_{j}\sqrt{q_j}\,\phi_j(x)\beta_j(t)$, where $(\phi_j)$ is an orthonormal basis of $L^2(\mathbb{T}^d)$, $(\beta_j)$ are independent standard Brownian motions.
In computations, $\xi$ is replaced by the truncated noise $\xi^J=\partial_tW^J$, where $W^J$ is built from the finitely many modes of $W$ set by the noise truncation $J$.
The mild form of~\eqref{eq:spde} is
\begin{equation}\label{eq:mild}
u=P+\mathcal{I}[F(u)]+\mathcal{I}[G(u)\,\xi],
\end{equation}
where $P(t)=e^{t\mathcal{L}}u_0$, $\mathcal{I}[g](t)=\int_0^te^{(t-s)\mathcal{L}}g(s)\,ds$, $(e^{t\mathcal{L}})_{t\ge0}$ is the semigroup generated by $\mathcal{L}$, and the last term is an It\^o integral against $W$.
It is well known that the singularity of an SPDE depends on the regularity of the noise and the form of its nonlinear term \citep{hairer2014theory}, as we will show in the following definition.
\begin{definition}[Singularity]\label{def:singular}
Let $\alpha<0$ be the H\"older regularity of the noise $\xi$ under the parabolic scaling, i.e., with time taken as two space dimensions.
The SPDE \eqref{eq:spde} is singular if a term of $F(u)$ contains a product of two factors $\partial^ku$ and $\partial^{k'}u$ with $(\alpha+2-|k|)+(\alpha+2-|k'|)\le0$, where $k,k'\in\mathbb{N}^d$ are multi-indices of orders $|k|,|k'|$ and $\partial^0u=u$.
Otherwise, \eqref{eq:spde} is non-singular.
\end{definition}

Singular SPDEs pose more challenging learning tasks for machine learning models, since their data require renormalization as in SPDEBench \citep{li2025spdebench}.
Furthermore, one needs to evaluate whether a model performs consistently under changes of $J$, because the renormalized solution converges with increasing $J$.
Therefore, \textbf{we train at one $J$ and test at other values of $J$} in Section~\ref{sec:renorm_exp}.
In Appendix~\ref{app:simulation}, we show the form of the SPDEs in this paper, their simulation and their renormalization where necessary.

\paragraph{Fourier neural operator.}
FNO learns the map $\xi\to u$ at a specified noise truncation $J$ from the numerical solution $u$ of \eqref{eq:spde} at the grid points $z=(t_m,x)$ with times $0=t_0<t_1<\dots<t_T$.
To this end, it maps an input $a$ on these grid points to a prediction $\hat u$ of $u$ by
\begin{align}
v_0(z)&=B\,a(z)+b,\tag{lifting}\label{eq:lifting}\\
v_{\ell+1}(z)&=\rho\bigl(A_\ell v_\ell(z)+\mathcal{F}^{-1}(R_\ell\cdot\mathcal{F}v_\ell)(z)\bigr),\label{eq:fno}\\
\hat u(z)&=Q(v_L(z)),\tag{projection}\label{eq:projection}
\end{align}
where $a(z)\in\mathbb{R}^{d_a}$ is computed from $W^J$ (Section~\ref{sec:fno}) or from the MFVs (Section~\ref{sec:renorm}), together with the coordinates $t_m$ and $x$, $\ell=0,\dots,L-1$ with $L$ the number of Fourier layers, the lifting layer $(B,b)$ with $B\in\mathbb{R}^{w\times d_a}$ maps $a(z)$ to $w$ channels with $w$ the width, $A_\ell$ is a pointwise affine map, $\mathcal{F}$ is the Fourier transform over time and space, $R_\ell$ is a learnable multiplier of the lowest Fourier modes, $\rho$ is an activation function, and $Q$ is a pointwise projection.
FNO is a widely applied generic NO \citep{kovachki2023neural} and can approximate any continuous operator between Sobolev spaces of nonnegative order on the torus to any accuracy on compact sets \citep{kovachki2021universal}. However, as we will show in the next section, due to insufficient utilisation of the input noise, i.e., information compression, the power of FNO for SPDEs is largely underestimated.

\section{Information Compression in FNO and Causal Features}
\label{sec:fno}

In this section, we first show that the compression of the noise trajectory in the lifting layer causes an irreversible error.
When the width of FNO is below the number $T$ of noise increments in its input, part of the noise is lost before the first Fourier layer, so even a deeper or better trained FNO misses this part.
We verify this by Proposition~\ref{prop:bound}, which shows that this loss imposes a lower bound on the error of FNO.
This bound states how large the error is at least, but not whether FNO can come close to the smallest error possible after the compression.
We then further show in Theorem~\ref{thm:width} that the smallest error of FNO is determined by the compression, and that the later layers account for at most $d+5$ channels of the width. Proofs are contained in Appendix~\ref{app:bound} and are verified formally in Lean~4.


\subsection{Error Bounds from the Lifting Layer}
\label{sec:fno_bound}
In the FNO settings of previous studies \citep{salvi2022neural,li2025spdebench,shi2026expanding,hu2022neural,gong2023deep}, the input $a$ in \eqref{eq:lifting} contains the whole trajectory of the noise at every grid point, i.e.,
\begin{equation}\label{eq:fno_input}
\begin{split}
a(z)=\bigl(&W^J(t_1,x)-W^J(t_0,x),\dots,\\
&W^J(t_T,x)-W^J(t_{T-1},x),\,t_m,\,x\bigr).
\end{split}
\end{equation}
With this input, the lifting layer compresses the $T$ increments of the noise at $x$ to $w$ channels if $w<T$, and we define the error caused by this compression as follows.
\begin{definition}[Information Compression]\label{def:complexity}
Let $V(x)\in\mathbb{R}^T$ collect the $T$ increments of the noise at the spatial grid point $x$ in \eqref{eq:fno_input}, and let $V=(V(x))_x$.
Let $f(z)\in\mathbb{R}^{n_f}$ be a feature computed from $V$ at every grid point $z$, and let $\|\cdot\|$ be the Euclidean norm over the grid points $z=(t_m,x)$ with $m\ge1$.
For an integer $w\ge0$ and a matrix $C\in\mathbb{R}^{w\times n_f}$, the compression of the noise to the $w$ channels $Cf=(Cf(z))_z$ is lossless for the prediction of $u$ if
\begin{equation}\label{eq:lossless}
\mathbb{E}\bigl\|u-\mathbb{E}[u\mid Cf]\bigr\|^2=\mathcal{E}_0
\end{equation}
and lossy otherwise, where $\mathcal{E}_0=\mathbb{E}\|u-\mathbb{E}[u\mid V]\|^2$ is the smallest mean-square error of a prediction from all $T$ increments.
The irreversible error of the feature $f$ at width $w$ is the increase of the smallest prediction error when $w$ linear combinations of $f$ replace the $T$ increments, i.e.,
\begin{equation}\label{eq:complexity}
\mathcal{D}_f(w)=\inf_{C\in\mathbb{R}^{w\times n_f}}\mathbb{E}\bigl\|u-\mathbb{E}[u\mid Cf]\bigr\|^2-\mathcal{E}_0.
\end{equation}
\end{definition}

Here $C$ plays the role of the lifting layer, and $\mathbb{E}[u\mid Cf]$ is the best prediction of $u$ from the $w$ channels at all grid points, so $\mathcal{D}_f(w)$ remains for every choice of the later layers.
Since $Cf$ is a function of $V$, the condition \eqref{eq:lossless} means $\mathbb{E}[u\mid Cf]=\mathbb{E}[u\mid V]$, which defines dimension reduction for the conditional mean in regression \citep{cook2002dimension}.

The trajectory in \eqref{eq:fno_input} is the feature $f(z)=V(x)$, and we omit the index $f$ and write $CV=(CV(x))_x$ in this case.
The next proposition gives a lower bound on the error from its compression and a condition for it to be positive.
\begin{proposition}[Lower bound from the lifting layer]\label{prop:bound}
Let $\zeta_j\in\mathbb{R}^T$ collect the normalized increments $\zeta_{j,m}=(\beta_j(t_m)-\beta_j(t_{m-1}))/\sqrt{t_m-t_{m-1}}$ of the Brownian motion $\beta_j$ in $W^J$.
Assume $\mathbb{E}\|u\|^2<\infty$, and let $\theta_1\ge\dots\ge\theta_T\ge0$ be the eigenvalues of the $T\times T$ matrix
\begin{equation}\label{eq:theta}
\Theta=\sum_{z}\sum_{j}\mathbb{E}[u(z)\,\zeta_j]\,\mathbb{E}[u(z)\,\zeta_j]^\top,
\end{equation}
where the sums are over the grid points $z=(t_m,x)$ with $m\ge1$ and the modes $j$ of $W^J$.
Then the prediction $\hat u$ of every FNO with the input \eqref{eq:fno_input} and with parameters independent of the noise satisfies
\begin{equation}\label{eq:bound}
\mathbb{E}\|u-\hat u\|^2\ \ge\sum_{m=w+1}^{T}\theta_m,
\end{equation}
where the right-hand side is zero for $w\ge T$.
Moreover, the right-hand side is positive for every $w<T$ if, for each $m\ge1$, $u(t_m,\cdot)$ is independent of the increments of the Brownian motions $\beta_j$ after $t_m$ and $\mathbb{E}[u(t_m,x)\,\zeta_{j,m}]\neq0$ for some $x$ and $j$.
If the restrictions of the functions $\sqrt{q_j}\,\phi_j$ to the spatial grid are linearly independent (Remark~\ref{rem:modes}), then also $\mathcal{D}(w)\ge\sum_{m=w+1}^{T}\theta_m$, so the compression of the trajectory is lossy if this sum is positive.
\end{proposition}


Proposition~\ref{prop:bound} holds for any Fourier layers, since they receive the noise via the $w$ channels.
It remains to show that FNO can come close to the smallest error possible after the compression.
We show this for every feature $f$.


\begin{theorem}[Width of FNO]\label{thm:width}
Assume $\mathbb{E}\|u\|^2<\infty$, and let the activation $\rho$ be Lipschitz, not affine, and differentiable with $\rho'(y_0)\neq0$ at some point $y_0$, as GELU and ReLU are.
Let $\mathcal{E}^*_f(w)$ be the infimum of $\mathbb{E}\|u-\hat u\|^2$ over all FNOs of width $w$ with the input $a(z)=(f(z),t_m,x)$ for a feature $f$ of Definition~\ref{def:complexity}, any number of Fourier layers and parameters independent of the noise.
Then $\mathcal{E}^*_f(w)$ does not increase with $w$, and
\begin{equation}\label{eq:width}
\mathcal{D}_f(w)\ \le\ \mathcal{E}^*_f(w)-\mathcal{E}_0\ \le\ \mathcal{D}_f(w-d-5),
\end{equation}
where the right inequality requires $w\ge d+5$.
In particular, $\mathcal{E}^*_f(w)=\mathcal{E}_0$ if the compression to $Cf$ is lossless for some $C\in\mathbb{R}^{(w-d-5)\times n_f}$, e.g., for the trajectory if $w\ge T+d+5$.
\end{theorem}


By \eqref{eq:width}, the later layers account for at most $d+5$ channels of the width, and the remaining error beyond $\mathcal{E}_0$ comes from the compression.
The upper bound describes what FNO can reach with sufficiently many Fourier layers (Appendix~\ref{app:bound}), and training may end at a larger error.
We therefore list the mean-square error (MSE) of the trained FNO next to both bounds in Table~\ref{tab:bound}.
The bounds are estimated from the linear part of each scheme (Corollary~\ref{cor:computable}).

\begin{table}[t]
\caption{Test error of the trained FNO and the estimated lower and upper bounds on the smallest error $\mathcal{E}^*(w)$ at width $w$ (Corollary~\ref{cor:computable}). All errors are mean-square errors divided by $\mathbb{E}\|u\|^2$.}
\label{tab:bound}
\centering
\small
\definecolor{boundlow}{HTML}{CCDDAA}\definecolor{boundup}{HTML}{FFCCCC}
\begin{tblr}{
  width = \linewidth, colspec = {Q[l,m] Q[l,m] X[1.14,l,m] X[l,m] X[0.85,l,m] X[1.14,l,m]},
  colsep = 3pt, rowsep = 1.2pt,
  column{1} = {leftsep=0pt}, column{Z} = {rightsep=0pt},
  cell{2,5,8}{2-Z} = {bg=boundlow!60},
  cell{3,6,9}{2-Z} = {bg=black!7},
  cell{4,7,10}{2-Z} = {bg=boundup!60},
  row{1} = {rowsep=2pt}, row{2,5,8} = {abovesep=3pt}, row{4,7,10} = {belowsep=3pt},
  hline{1,Z} = {0.8pt}, hline{2} = {0.5pt}, hline{5,8} = {0.3pt},
}
\SetCell[c=2]{l,m} Width & & $\boldsymbol{\Phi}^4_1$ & $\boldsymbol{\Phi}^4_2$ & $\boldsymbol{\Phi}^4_3$ & KPZ\\
\SetCell[r=3]{l,m} $8$ & Lower bound & $0.00164$ & $0.00473$ & $0.258$ & $0.000700$\\
 & FNO & $\mathbf{0.00195}$ & $\mathbf{0.00525}$ & $\mathbf{0.264}$ & $\mathbf{0.000922}$\\
 & Upper bound & $0.00436$ & $0.00821$ & $1.01$ & $0.00229$\\
\SetCell[r=3]{l,m} $16$ & Lower bound & $0.000875$ & $0.00343$ & $0.132$ & $0.000350$\\
 & FNO & $\mathbf{0.000997}$ & $\mathbf{0.00396}$ & $\mathbf{0.138}$ & $\mathbf{0.000471}$\\
 & Upper bound & $0.00137$ & $0.00461$ & $0.265$ & $0.000770$\\
\SetCell[r=3]{l,m} $32$ & Lower bound & $0.000327$ & $0.00201$ & $0.0505$ & $0.000113$\\
 & FNO & $\mathbf{0.000372}$ & $\mathbf{0.00224}$ & $\mathbf{0.0554}$ & $\mathbf{0.000211}$\\
 & Upper bound & $0.000480$ & $0.00261$ & $0.0848$ & $0.000292$\\
\end{tblr}
\end{table}



\subsection{FNO with Causal Features}
\label{sec:fno_cf}
We now show that the irreversible error vanishes, even at widths far below $T$, if the input of FNO brings in a new increment of the noise at every time.
The error in Proposition~\ref{prop:bound} arises for $w<T$ because the channels contain the same $w$ linear combinations of the $T$ increments at every time $t_m$.
With a new increment at every time, the channels at different times differ, and together they can determine all $T$ increments even for $w<T$.
\begin{definition}[Causal Feature]\label{def:causal}
Let $V_m=(V_m(x))_x$ collect the increments $W^J(t_m,x)-W^J(t_{m-1},x)$ at all spatial grid points $x$.
A feature $f$ of Definition~\ref{def:complexity} is causal if, for every $m=0,\dots,T$, $f(t_m,\cdot)$ depends only on the increments $V_1,\dots,V_m$, i.e., if it is adapted to the noise.
\end{definition}
Likewise, $u(t_m,\cdot)$ in \eqref{eq:mild} depends only on the noise up to time $t_m$.
Hence the noise after $t_m$, which the trajectory in \eqref{eq:fno_input} also contains, is not needed for the prediction of $u(t_m,\cdot)$.
It remains to keep the increments up to $t_m$ after the lifting layer, and the next theorem shows that one channel suffices.
\begin{theorem}[Causal Features]\label{thm:causal}
Let the assumptions of Theorem~\ref{thm:width} hold, and let $f$ be a causal feature.
Suppose that, for some $C\in\mathbb{R}^{1\times n_f}$ and every $m\ge1$, the current increment $V_m$ is a function of $Cf(t_m,\cdot)$ and of the earlier increments $V_1,\dots,V_{m-1}$.
Then the compression of the noise to the single channel $Cf$ is lossless for the prediction of $u$, the irreversible error $\mathcal{D}_f(w)$ is zero for every $w\ge1$, and $\mathcal{E}^*_f(w)=\mathcal{E}_0$ for every $w\ge d+6$.
\end{theorem}
The proof recovers $V_1$ from the channel at $t_1$, then $V_2$ from the channel at $t_2$ and $V_1$, and so on up to $V_T$ (Appendix~\ref{app:causal}).
With such a feature and sufficiently many Fourier layers, FNO comes arbitrarily close to the smallest error $\mathcal{E}_0$ at every width $w\ge d+6$, for every number $T$ of increments.
With the trajectory, this requires a width of at least $T$ under the conditions of Proposition~\ref{prop:bound}.

The simplest feature that satisfies the condition of Theorem~\ref{thm:causal} is the current increment itself, with $f(t_m,\cdot)=V_m$ and $C=1$.
We therefore propose FNO with causal features (FNO-CF), which replaces the $T$ increments in \eqref{eq:fno_input} by the current one, i.e.,
{\setlength{\abovedisplayskip}{3pt}\setlength{\belowdisplayskip}{3pt}
\begin{equation}\label{eq:cf_input}
a(z)=\bigl(W^J(t_m,x)-W^J(t_{m-1},x),\,t_m,\,x\bigr),
\end{equation}}%
where the increment at $t_0$ is set to zero.
The noise enters the channels at time $t_m$ only through the current increment, and the Fourier layers, which act over time and space, combine it with the increments at the other times.
Like the trajectory, the current increment is computed from the noise alone, without $\mathcal{L}$, $F$ or $G$, so the input of FNO-CF is equation free.

NORS \citep{hu2022neural} also gives FNO causal features, the MFVs of Section~\ref{sec:mfv}, together with $t_m$ and $x$.
Up to a constant factor, the current increment is the simplest MFV, the noise itself, whereas NORS uses MFVs that are computed from the noise and $u_0$ by integration, differentiation and multiplication.
This computation requires $\mathcal{L}$ and an equation-specific rule for the choice of the MFVs, so the input of NORS is not equation free.
In all our experiments, the MFVs include $\Psi=\mathcal{I}[\xi]$, whose time step from $t_{m-1}$ to $t_m$ on the grid can be solved for $V_m$ (Remark~\ref{rem:causal}).
Theorem~\ref{thm:causal} therefore applies to NORS, and FNO-CF and NORS have the same smallest error $\mathcal{E}_0$ for $w\ge d+6$.
At these widths, the MFVs thus do not lower the smallest error, but they give NORS integrals and products in advance, which the input of FNO-CF does not contain.
Theorem~\ref{thm:causal} does not say which has the smaller error after training, and we compare them with FNO at the same widths in Section~\ref{sec:fno_exp}.

\begin{remark}[Difference in the Selected Epoch]\label{rem:training}
In training, FNO and FNO-CF often reach their smallest validation error at very different epochs, e.g., $70$, $130$ and $190$ for FNO and $980$, $1000$ and $980$ for FNO-CF on the dynamic $\boldsymbol{\Phi}^4_1$ model at $w=8$, $16$ and $32$.
Since the error of FNO with the trajectory is at least $\mathcal{E}^*(w)$, a training error below this bound only fits the training paths and cannot lower the validation error, which instead increases while the training error keeps decreasing.
For FNO-CF, this bound is $\mathcal{E}_0$, and its training error can decrease towards $\mathcal{E}_0$ without this increase.
\end{remark}

\section{Numerical Verifications I}
\label{sec:fno_exp}
In this section, we verify that FNO-CF improves on FNO by up to an order of magnitude on many SPDE benchmarks, including singular SPDEs.
We then show that this improvement comes mainly from the removal of the information compression, and finally compare FNO-CF with NORS.

    \paragraph{Setup.}
All data sets follow the generation protocol of SPDEBench \citep{li2025spdebench}.
We consider two non-singular SPDEs, the dynamic $\boldsymbol{\Phi}^4_1$ model and the Navier--Stokes equations, and three singular SPDEs, the KPZ equation and the dynamic $\boldsymbol{\Phi}^4_2$ and $\boldsymbol{\Phi}^4_3$ models.
We note that a nearly linear relationship exists between the noise and the solution on these data sets.
This relationship does not affect our conclusion on the information compression, since the lower bound estimated from the linear part already amounts to $54\%$ to $98\%$ of the MSE of FNO in Table~\ref{tab:bound}.
For each SPDE, FNO, FNO-CF and NORS share the same architecture and differ only in the input of the lifting layer.
DLR-Net \citep{gong2023deep} also takes MFVs as input but learns part of them with an additional network, so a direct comparison is difficult, and we show only NORS here and report DLR-Net in Appendix~\ref{app:implementation}.
We train every model at the widths $8$, $16$ and $32$, which are smaller than the number $T$ of increments on all five SPDEs ($49\le T\le99$), and compare the relative $L^2$ errors on the test set. Appendix~\ref{app:implementation} also lists the hyperparameters and four additional metrics.

\begin{table}[t]
\caption{Relative $L^2$ error on the test set, with the full results (mean $\pm$ standard deviation) in Table~\ref{tab:main_std} of Appendix~\ref{app:implementation}.
The ratio is the error of FNO divided by the error of FNO-CF.}
\label{tab:main}
\centering
\small
\begin{tblr}{
  width = \linewidth, colspec = {Q[l,m] Q[c,m] X[0.85,l,m] X[l,m] X[1.1,l,m] Q[r,m]},
  colsep = 3pt, rowsep = 0.4pt,
  column{1} = {leftsep=0pt}, column{Z} = {rightsep=0pt},
  cell{2-Z}{4} = {bg=resultbg},
  row{1} = {rowsep=1.2pt},
  hline{1,Z} = {0.8pt}, hline{2} = {0.5pt}, hline{5,8,11,14} = {0.3pt},
}
SPDE & Width & FNO & \mbox{FNO-CF} & NORS & Ratio\\
\SetCell[r=3]{l,m} $\boldsymbol{\Phi}^4_1$ & $8$ & $0.0444$ & $0.00107$ & $\mathbf{0.000208}$ & $41.7$\\
 & $16$ & $0.0318$ & $0.00101$ & $\mathbf{0.000118}$ & $31.4$\\
 & $32$ & $0.0194$ & $0.000752$ & $\mathbf{0.000135}$ & $25.8$\\
\SetCell[r=3]{l,m} {Navier--\\Stokes} & $8$ & $0.0768$ & $0.0388$ & $\mathbf{0.0200}$ & $1.98$\\
 & $16$ & $0.0511$ & $0.0294$ & $\mathbf{0.0195}$ & $1.74$\\
 & $32$ & $0.0361$ & $0.0287$ & $\mathbf{0.0193}$ & $1.25$\\
\SetCell[r=3]{l,m} KPZ & $8$ & $0.0304$ & $0.00824$ & $\mathbf{0.00268}$ & $3.69$\\
 & $16$ & $0.0217$ & $0.00809$ & $\mathbf{0.00231}$ & $2.69$\\
 & $32$ & $0.0146$ & $0.00759$ & $\mathbf{0.00198}$ & $1.92$\\
\SetCell[r=3]{l,m} $\boldsymbol{\Phi}^4_2$ & $8$ & $0.0725$ & $\mathbf{0.0335}$ & $0.0427$ & $2.16$\\
 & $16$ & $0.0629$ & $\mathbf{0.0335}$ & $0.0427$ & $1.88$\\
 & $32$ & $0.0473$ & $\mathbf{0.0335}$ & $0.0409$ & $1.41$\\
\SetCell[r=3]{l,m} $\boldsymbol{\Phi}^4_3$ & $8$ & $0.514$ & $0.179$ & $\mathbf{0.0727}$ & $2.87$\\
 & $16$ & $0.372$ & $0.132$ & $\mathbf{0.0726}$ & $2.81$\\
 & $32$ & $0.235$ & $0.113$ & $\mathbf{0.0727}$ & $2.08$\\
\end{tblr}
\end{table}

\paragraph{FNO-CF against FNO.}
Table~\ref{tab:main} shows that FNO-CF has a smaller error than FNO on all five SPDEs and at all three widths.
The improvement is largest on the dynamic $\boldsymbol{\Phi}^4_1$ model, by a factor of $26$ to $42$, and this factor is $1.4$ to $3.7$ on the three singular SPDEs and $1.3$ to $2.0$ on the Navier--Stokes equations.
On all SPDEs except the Navier--Stokes equations, FNO-CF at $w=8$ has a smaller error than FNO at $w=32$, which has about $16$ times as many parameters.
On every SPDE, the improvement is larger at smaller widths, where the lifting layer of FNO keeps fewer linear combinations of the $T$ increments.

\paragraph{Effect of the information compression.}
This dependence on the width suggests that the improvement comes from the removal of the information compression.
We test this with the lower bound of Corollary~\ref{cor:computable}, which holds for every FNO with the trajectory as input and is estimated in Table~\ref{tab:bound} for four of the five SPDEs.
On these SPDEs and at all three widths, the MSE of FNO-CF is smaller than the estimated bound, by a factor of $1.8$ to about $1400$ (Table~\ref{tab:cf_bound}).
By these estimates, an FNO with the trajectory has a larger MSE than FNO-CF of the same width, even with more Fourier layers or better training.
We also show in Appendix~\ref{app:lower_bound} that a nonlinear lifting layer hardly reduces the error of FNO on the dynamic $\boldsymbol{\Phi}^4_1$ model.
The gap between the bound and the MSE of FNO-CF makes up at least $70\%$ of the improvement in MSE, except on the KPZ at $w=32$, where it is $36\%$.

\begin{figure}[t]
\centering
\begin{tikzpicture}
\begin{axis}[
  width=\linewidth, height=0.62\linewidth,
  xmin=5, xmax=67, ymin=2e-7, ymax=1.2e-2, ymode=log,
  xtick={8,16,24,32,40,48,56,64}, ytick={1e-6,1e-5,1e-4,1e-3,1e-2},
  xlabel={Width $w$}, ylabel={Normalized MSE},
  label style={font=\small}, tick label style={font=\footnotesize},
  xlabel style={yshift=2pt}, ylabel style={yshift=-4pt},
  axis line style={black!60}, tick style={black!60}, tick align=outside,
  tick pos=left, ymajorgrids, grid style={black!12},
  legend style={at={(0.025,0.61)}, anchor=north west, draw=none, fill=none,
    font=\footnotesize, row sep=0pt, inner sep=1.5pt},
  legend cell align=left, clip=true,
]
\addplot[name path=up, draw=boundline, line width=0.8pt, forget plot] coordinates {(7,0.006506) (8,0.004362) (9,0.003367) (10,0.00277) (11,0.002363) (12,0.002064) (13,0.001834) (14,0.001649) (15,0.001497) (16,0.001369) (17,0.001259) (18,0.001164) (19,0.00108) (20,0.001006) (21,0.0009392) (22,0.000879) (23,0.0008242) (24,0.0007741) (25,0.0007279) (26,0.0006851) (27,0.0006454) (28,0.0006082) (29,0.0005734) (30,0.0005406) (31,0.0005096) (32,0.0004802) (33,0.0004522) (34,0.0004256) (35,0.0004001) (36,0.0003756) (37,0.0003521) (38,0.0003295) (39,0.0003076) (40,0.0002864) (41,0.0002658) (42,0.0002458) (43,0.0002264) (44,0.0002073) (45,0.0001887) (46,0.0001705) (47,0.0001526) (48,0.0001349) (49,0.0001175) (50,0.0001004) (51,8.34e-05) (52,6.658e-05) (53,4.987e-05) (54,3.325e-05) (55,1.667e-05) (56,8.825e-10)};
\addplot[name path=lo, draw=boundline, line width=0.8pt, forget plot] coordinates {(6,0.002059) (7,0.001828) (8,0.001644) (9,0.001492) (10,0.001364) (11,0.001255) (12,0.00116) (13,0.001076) (14,0.001002) (15,0.0009356) (16,0.0008755) (17,0.0008208) (18,0.0007708) (19,0.0007247) (20,0.000682) (21,0.0006423) (22,0.0006053) (23,0.0005705) (24,0.0005378) (25,0.0005069) (26,0.0004776) (27,0.0004497) (28,0.0004231) (29,0.0003977) (30,0.0003733) (31,0.0003499) (32,0.0003273) (33,0.0003055) (34,0.0002844) (35,0.0002639) (36,0.000244) (37,0.0002246) (38,0.0002056) (39,0.0001871) (40,0.0001689) (41,0.0001511) (42,0.0001335) (43,0.0001163) (44,9.919e-05) (45,8.232e-05) (46,6.561e-05) (47,4.903e-05) (48,3.257e-05) (49,1.619e-05) (50,1e-9)};
\addplot[fill=boundfill, forget plot] fill between[of=lo and up, soft clip={domain=7:56}];
\draw[black!55,densely dashed] (axis cs:50,2e-7) -- (axis cs:50,2.8e-3);
\draw[black!55,densely dashed] (axis cs:56,2e-7) -- (axis cs:56,1.2e-2);
\node[anchor=east,font=\footnotesize,inner sep=2pt] at (axis cs:50,2.4e-3) {$T=50$};
\node[anchor=east,font=\footnotesize,inner sep=2pt] at (axis cs:56,6.6e-3) {$T+d+5=56$};
\addplot[only marks, mark=*, mark size=2.2pt, black!85, mark options={draw=white,line width=0.35pt}] coordinates {(8,1.946e-3) (16,9.97e-4) (32,3.723e-4) (40,2.212e-4) (48,7.648e-5) (56,4.985e-6) (64,5.147e-6)};
\addlegendentry{Trained FNO}
\addplot[only marks, mark=square*, mark size=2pt, cfline] coordinates {(8,1.176e-6) (16,1.114e-6) (32,5.834e-7) (64,5.801e-7)};
\addlegendentry{Trained FNO-CF}
\addlegendimage{area legend,draw=boundline,fill=boundfill}
\addlegendentry{Bounds on FNO optimum}
\end{axis}
\end{tikzpicture}
\caption{On the dynamic $\boldsymbol{\Phi}^4_1$ model, the gap in test MSE narrows as FNO becomes wide enough to retain all $50$ increments. 
At $w\ge56$ both inputs have the same infimum over all depths. 
\label{fig:width}
}
\end{figure}
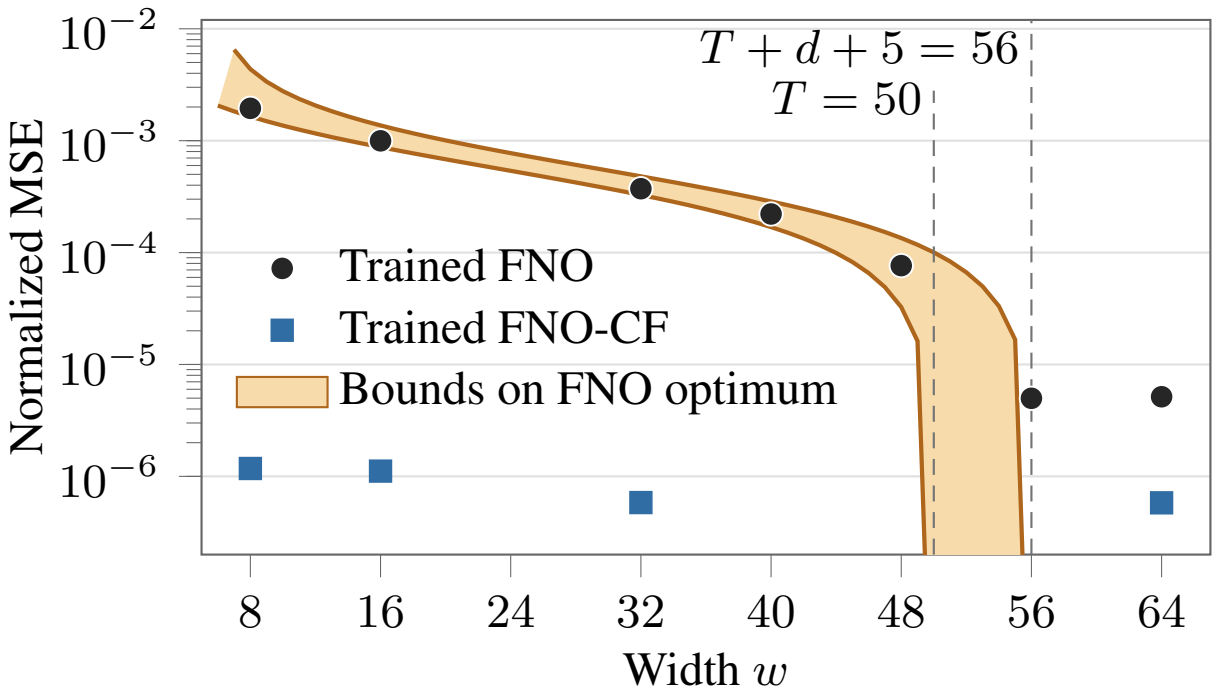
If the compression causes most of the improvement, FNO would come closer to FNO-CF for $w\ge T+d+5$, where both have the same smallest error $\mathcal{E}_0$ by Theorems~\ref{thm:width} and~\ref{thm:causal}.
We test this on the dynamic $\boldsymbol{\Phi}^4_1$ model, where $T+d+5=56$, and also train FNO at $w=40$, $48$, $56$ and $64$ and FNO-CF at $w=64$.
As shown in Figure~\ref{fig:width}, the MSE of FNO lies between the two bounds up to $w=48$ and decreases by a factor of $15$ from $w=48$ to $w=56$.
The MSE of FNO is about $640$ times that of FNO-CF at $w=32$ and only about $9$ times at $w=64$, where the remaining factor comes from finitely many Fourier layers and training.

\paragraph{FNO-CF against NORS.}
It remains to compare FNO-CF with NORS, whose input is also \textit{causal} but not \textit{equation free}.
In Table~\ref{tab:main}, NORS has a smaller error than FNO-CF on four SPDEs.
Since both inputs retain all the noise (Theorem~\ref{thm:causal}), this gap comes from the explicit integrals and products of the noise in the MFVs, whose effect FNO-CF must instead learn from the increments.
On the dynamic $\boldsymbol{\Phi}^4_2$ model with $J=32$, FNO-CF has a smaller error than NORS 
and the same holds for $J=64$ (Table~\ref{tab:metrics1}). Accordingly, 
FNO-CF is thus already a \textit{strong baseline} on these SPDEs, although its input is equation free. Note that for singular SPDEs, we need to train at one $J$ and test at other values of $J$, because their solution converges as $J$ increases.
This motivates a renormalization of MFVs that adapts to changes of $J$, which is the BPHZ renormalization designed in Section~\ref{sec:renorm}.






\section{Renormalization of MFVs}
\label{sec:renorm}
In the MFVs of NORS, the expectations of some products of the noise grow with $J$, whereas the solution converges as $J$ increases (Section~\ref{sec:prelim}).
In this section, we first locate these products and then renormalize the MFVs by our package \texttt{BPHZ-Renorm} according to the BPHZ renormalization.
Since such a product can lie inside another product, this renormalization subtracts its expectation times the remaining factors at every place where it occurs in an MFV.

\subsection{Regularity Structures and MFVs}
\label{sec:mfv}
To locate these products, we follow \citet{chevyrev2024feature} and represent the computation of each MFV from the noise and $u_0$ by a tree from regularity structures \citep{hairer2014theory}.
\begin{definition}[Trees and MFVs]\label{def:mfv}
A tree is the empty product $\mathbf{1}$ or a product of one or more factors, each of the form $\xi$, $\partial^kP$ or $\partial^k\mathcal{I}[\tau']$, where $\tau'$ is a tree and $k\in\mathbb{N}^d$.
Table~\ref{tab:tree_rules} defines the MFV $f_\tau$, degree $|\tau|$ and height $h(\tau)$ recursively, using $P$ and $\mathcal{I}$ from \eqref{eq:mild} and $\alpha$ from Definition~\ref{def:singular}, with $f_{\mathbf{1}}=1$, $|\mathbf{1}|=0$ and $h(\mathbf{1})=0$. We write $P$ and $\mathcal{I}[\tau']$ for $\partial^0P$ and $\partial^0\mathcal{I}[\tau']$.
\end{definition}
The degree extends these regularities to all trees, so a product of negative degree can have an expectation that grows with $J$.
\begin{table}[!ht]
\centering
\caption{Recursive rules and examples with $\Psi=\mathcal{I}[\xi]$. Trees are drawn with the root at the bottom and filled nodes for $\xi$, and in the examples thin edges denote $\mathcal{I}$ and thick edges $\partial_x\mathcal{I}$.}
\label{tab:tree_rules}
\small
\setlength{\gunit}{0.70pt}
\begin{tblr}{
  width = \linewidth, colspec = {Q[c,m] Q[c,m] X[1.7,c,m] X[1.15,c,m] X[1,c,m]},
  colsep = 3pt, rowsep = 1.0pt,
  column{1} = {leftsep=1pt,rightsep=1pt,bg=resultbg,font=\fontsize{8pt}{9pt}\selectfont\itshape},
  column{2} = {leftsep=5pt,rightsep=6pt}, column{Z} = {rightsep=0pt},
  cell{1}{1} = {bg=white},
  cell{3,5,7,9}{2-Z} = {bg=black!4}, row{10} = {abovesep=3pt},
  hline{1,Z} = {0.8pt}, hline{2} = {0.5pt}, hline{6} = {0.3pt},
}
 & Tree & MFV & Degree & Height\\
\SetCell[r=4]{c,m} \rotatebox{90}{\textbf{Rules}} & \GXi & $\xi$ & $\alpha$ & $0$\\
 & \GP & $\partial^kP$ & $2-|k|$ & $1$\\
 & \GI & $\partial^k\mathcal{I}[f_\tau]$ & $|\tau|+2-|k|$ & $h(\tau)+1$\\
 & \GJoin & $\prod_if_{\tau_i}$ & $\sum_i|\tau_i|$ & $\max_ih(\tau_i)$\\
\SetCell[r=5]{c,m} \rotatebox{90}{\textbf{Examples}} & \GPsi & $\Psi$ & $\alpha+2$ & $1$\\
 & \GCherry & $(\partial_x\Psi)^2$ & $2\alpha+2$ & $1$\\
 & \GCherryLeaf & $\partial_x\Psi\,\partial_x\mathcal{I}[(\partial_x\Psi)^2]$ & $3\alpha+4$ & $2$\\
 & \GTwo & $\xi\Psi$ & $2\alpha+2$ & $1$\\
 & \GThree & $\xi\,\mathcal{I}[\xi\Psi]$ & $3\alpha+4$ & $2$\\
\end{tblr}
\end{table}

We verify this on two of our equations and write $f_\tau^J$ and $\Psi^J$ for the MFVs computed on the grid.
To compute them, NORS replaces $\xi^J$ at $(t_m,x)$, $m\ge1$, by $\sigma V_m(x)/(t_m-t_{m-1})$, with $V_m$ from Definition~\ref{def:causal} and the noise strength $\sigma$ of Appendix~\ref{app:simulation}.
For KPZ, $(\partial_x\Psi)^2$ has degree $2\alpha+2<0$, and as $J$ increases, $\mathbb{E}[(\partial_x\Psi^J)^2]$ grows and raises the mean of $\mathcal{I}[(\partial_x\Psi^J)^2]$ \citep{hairer2013solving,li2025spdebench}.
For \eqref{eq:app_rd}, $\xi\Psi$ has the same degree, and since NORS uses the current increment in both factors, $\mathbb{E}[\xi^J\Psi^J]$ at every grid point grows from $10.5$ at $J=16$ to $15.7$ at $J=128$.
The It\^o scheme of the simulation instead multiplies each increment by the previous state, and its noise term has mean zero at every $J$.   


These products reach FNO via the MFVs of NORS of height $n$, which give the input $a(z)=\bigl((f_\tau^J(z))_{\tau\in\mathcal{S}_n},\,t_m,\,x\bigr)$ at each grid point $z$.
The set $\mathcal{S}_n$ contains the trees of the form $P$ or $\mathcal{I}[\tau']$ of height at most $n$ selected by the rule of Section~\ref{sec:fno_cf}.
For KPZ, NORS of height $2$ uses seven MFVs, including $\mathcal{I}[(\partial_x\Psi)^2]$, so changing $J$ from training to testing shifts the mean of an input of FNO.

\subsection{BPHZ Renormalization of MFVs}
\label{sec:renorm_alg}
The direct way to remove the expectations that grow with $J$ is centering, i.e., the subtraction of the mean of each MFV that contains the noise.
Since $\mathcal{I}$ is linear, centering turns the KPZ MFV $\mathcal{I}[(\partial_x\Psi^J)^2]$ into the renormalized MFV
\[
\mathcal{I}\bigl[(\partial_x\Psi^J)^2
  -\mathbb{E}[(\partial_x\Psi^J)^2]\bigr].
\]
Such an expectation can remain after centering when a product lies inside another product.
In $\xi\,\mathcal{I}[\xi\Psi]$, for example, the root $\xi$ can pair with the $\xi$ inside $\mathcal{I}[\xi\Psi]$, and for this pair BPHZ subtracts $\mathbb{E}[\xi^J\Psi^J]\,\Psi^J(z)$ at each grid point $z$ (Figure~\ref{fig:cut_trees}).
This correction is a constant times the random field $\Psi^J(z)$, whereas the MFV $\mathcal{I}[\xi\,\mathcal{I}[\xi\Psi]]$ has mean zero and stays unchanged under centering.

\begin{figure}[t]
\centering
\begin{tikzpicture}[line cap=round,
  cutshade/.style={line width=8.4pt,blue!18,line join=round},
  cutmark/.style={red!75!black,line width=0.9pt},
  iedge/.style={line width=0.45pt}, dedge/.style={line width=1.2pt},
  dot/.style={circle,draw,fill,inner sep=0pt,minimum size=4.2pt},
  open/.style={circle,draw,fill=white,inner sep=0pt,minimum size=4.2pt},
  init/.style={rectangle,draw,fill=white,inner sep=0pt,minimum size=4.2pt},
  lab/.style={anchor=north,inner sep=0pt,font=\scriptsize}]
\node[lab,anchor=north west] at (0pt,0pt) {\scriptsize\bfseries Reaction--diffusion: 10 of 34 MFVs};
\begin{scope}[shift={(9.76pt,-50.20pt)}]
\draw[cutshade] (0.00pt,11.00pt)--(0.00pt,22.00pt);
\draw[iedge] (0.00pt,0.00pt)--(0.00pt,11.00pt);
\draw[iedge] (0.00pt,11.00pt)--(0.00pt,22.00pt);
\node[open] at (0.00pt,0.00pt) {};
\node[dot] at (0.00pt,11.00pt) {};
\node[dot] at (0.00pt,22.00pt) {};
\end{scope}
\node[lab] at (9.76pt,-55.30pt) {$\mathcal I[\xi \Psi]$};
\begin{scope}[shift={(42.97pt,-50.20pt)}]
\draw[cutshade] (0.00pt,22.00pt)--(0.00pt,33.00pt);
\draw[iedge] (0.00pt,0.00pt)--(0.00pt,11.00pt);
\draw[iedge] (0.00pt,11.00pt)--(0.00pt,22.00pt);
\draw[iedge] (0.00pt,22.00pt)--(0.00pt,33.00pt);
\node[open] at (0.00pt,0.00pt) {};
\node[open] at (0.00pt,11.00pt) {};
\node[dot] at (0.00pt,22.00pt) {};
\node[dot] at (0.00pt,33.00pt) {};
\end{scope}
\node[lab] at (42.97pt,-55.30pt) {$\mathcal I[\mathcal I[\xi \Psi]]$};
\begin{scope}[shift={(76.05pt,-50.20pt)}]
\draw[cutshade] (0.00pt,22.00pt)--(0.00pt,33.00pt);
\draw[iedge] (0.00pt,0.00pt)--(0.00pt,11.00pt);
\draw[iedge] (0.00pt,11.00pt)--(0.00pt,22.00pt);
\draw[iedge] (0.00pt,22.00pt)--(0.00pt,33.00pt);
\node[open] at (0.00pt,0.00pt) {};
\node[dot] at (0.00pt,11.00pt) {};
\node[dot] at (0.00pt,22.00pt) {};
\node[dot] at (0.00pt,33.00pt) {};
\end{scope}
\begin{scope}[shift={(91.05pt,-50.20pt)}]
\draw[cutshade] (0.00pt,11.00pt)--(0.00pt,22.00pt);
\draw[iedge] (0.00pt,0.00pt)--(0.00pt,11.00pt);
\draw[iedge] (0.00pt,11.00pt)--(0.00pt,22.00pt);
\draw[iedge] (0.00pt,22.00pt)--(0.00pt,33.00pt);
\draw[cutmark] (3.40pt,29.04pt)--(-3.40pt,29.04pt);
\node[open] at (0.00pt,0.00pt) {};
\node[dot] at (0.00pt,11.00pt) {};
\node[dot] at (0.00pt,22.00pt) {};
\node[dot] at (0.00pt,33.00pt) {};
\end{scope}
\node[lab] at (83.55pt,-55.30pt) {$\mathcal I[\xi\,\mathcal I[\xi \Psi]]$};
\begin{scope}[shift={(126.77pt,-50.20pt)}]
\draw[cutshade] (0.00pt,11.00pt)--(0.00pt,22.00pt);
\draw[iedge] (0.00pt,0.00pt)--(0.00pt,11.00pt);
\draw[iedge] (0.00pt,11.00pt)--(0.00pt,22.00pt);
\draw[iedge] (0.00pt,22.00pt)--(0.00pt,33.00pt);
\draw[cutmark] (3.40pt,29.04pt)--(-3.40pt,29.04pt);
\node[open] at (0.00pt,0.00pt) {};
\node[dot] at (0.00pt,11.00pt) {};
\node[dot] at (0.00pt,22.00pt) {};
\node[init] at (0.00pt,33.00pt) {};
\end{scope}
\node[lab] at (126.77pt,-55.30pt) {$\mathcal I[\xi\,\mathcal I[\xi P]]$};
\begin{scope}[shift={(171.12pt,-50.20pt)}]
\draw[cutshade] (-5.22pt,22.00pt)--(-5.22pt,33.00pt);
\draw[iedge] (0.00pt,0.00pt)--(0.00pt,11.00pt);
\draw[iedge] (0.00pt,11.00pt)--(-5.22pt,22.00pt);
\draw[iedge] (-5.22pt,22.00pt)--(-5.22pt,33.00pt);
\draw[iedge] (0.00pt,11.00pt)--(5.22pt,22.00pt);
\node[open] at (0.00pt,0.00pt) {};
\node[open] at (0.00pt,11.00pt) {};
\node[dot] at (-5.22pt,22.00pt) {};
\node[dot] at (-5.22pt,33.00pt) {};
\node[dot] at (5.22pt,22.00pt) {};
\end{scope}
\node[lab] at (171.12pt,-55.30pt) {$\mathcal I[\Psi\,\mathcal I[\xi \Psi]]$};
\begin{scope}[shift={(216.60pt,-50.20pt)}]
\draw[cutshade] (-5.22pt,22.00pt)--(-5.22pt,33.00pt);
\draw[iedge] (0.00pt,0.00pt)--(0.00pt,11.00pt);
\draw[iedge] (0.00pt,11.00pt)--(-5.22pt,22.00pt);
\draw[iedge] (-5.22pt,22.00pt)--(-5.22pt,33.00pt);
\draw[iedge] (0.00pt,11.00pt)--(5.22pt,22.00pt);
\node[open] at (0.00pt,0.00pt) {};
\node[open] at (0.00pt,11.00pt) {};
\node[dot] at (-5.22pt,22.00pt) {};
\node[dot] at (-5.22pt,33.00pt) {};
\node[init] at (5.22pt,22.00pt) {};
\end{scope}
\node[lab] at (216.60pt,-55.30pt) {$\mathcal I[P\,\mathcal I[\xi \Psi]]$};
\begin{scope}[shift={(16.47pt,-110.50pt)}]
\draw[cutshade] (-5.22pt,22.00pt)--(-5.22pt,33.00pt);
\draw[cutshade] (5.22pt,22.00pt)--(5.22pt,33.00pt);
\draw[iedge] (0.00pt,0.00pt)--(0.00pt,11.00pt);
\draw[iedge] (0.00pt,11.00pt)--(-5.22pt,22.00pt);
\draw[iedge] (-5.22pt,22.00pt)--(-5.22pt,33.00pt);
\draw[iedge] (0.00pt,11.00pt)--(5.22pt,22.00pt);
\draw[iedge] (5.22pt,22.00pt)--(5.22pt,33.00pt);
\node[open] at (0.00pt,0.00pt) {};
\node[open] at (0.00pt,11.00pt) {};
\node[dot] at (-5.22pt,22.00pt) {};
\node[dot] at (-5.22pt,33.00pt) {};
\node[dot] at (5.22pt,22.00pt) {};
\node[dot] at (5.22pt,33.00pt) {};
\end{scope}
\node[lab] at (16.47pt,-115.60pt) {$\mathcal I[\mathcal I[\xi \Psi]^2]$};
\begin{scope}[shift={(66.49pt,-110.50pt)}]
\draw[cutshade] (-10.45pt,22.00pt)--(-10.45pt,33.00pt);
\draw[iedge] (0.00pt,0.00pt)--(0.00pt,11.00pt);
\draw[iedge] (0.00pt,11.00pt)--(-10.45pt,22.00pt);
\draw[iedge] (-10.45pt,22.00pt)--(-10.45pt,33.00pt);
\draw[iedge] (0.00pt,11.00pt)--(0.00pt,22.00pt);
\draw[iedge] (0.00pt,11.00pt)--(10.45pt,22.00pt);
\node[open] at (0.00pt,0.00pt) {};
\node[open] at (0.00pt,11.00pt) {};
\node[dot] at (-10.45pt,22.00pt) {};
\node[dot] at (-10.45pt,33.00pt) {};
\node[dot] at (0.00pt,22.00pt) {};
\node[dot] at (10.45pt,22.00pt) {};
\end{scope}
\node[lab] at (66.49pt,-115.60pt) {$\mathcal I[\Psi^2\,\mathcal I[\xi \Psi]]$};
\begin{scope}[shift={(120.26pt,-110.50pt)}]
\draw[cutshade] (-10.45pt,22.00pt)--(-10.45pt,33.00pt);
\draw[cutshade] (0.00pt,22.00pt)--(0.00pt,33.00pt);
\draw[iedge] (0.00pt,0.00pt)--(0.00pt,11.00pt);
\draw[iedge] (0.00pt,11.00pt)--(-10.45pt,22.00pt);
\draw[iedge] (-10.45pt,22.00pt)--(-10.45pt,33.00pt);
\draw[iedge] (0.00pt,11.00pt)--(0.00pt,22.00pt);
\draw[iedge] (0.00pt,22.00pt)--(0.00pt,33.00pt);
\draw[iedge] (0.00pt,11.00pt)--(10.45pt,22.00pt);
\node[open] at (0.00pt,0.00pt) {};
\node[open] at (0.00pt,11.00pt) {};
\node[dot] at (-10.45pt,22.00pt) {};
\node[dot] at (-10.45pt,33.00pt) {};
\node[dot] at (0.00pt,22.00pt) {};
\node[dot] at (0.00pt,33.00pt) {};
\node[dot] at (10.45pt,22.00pt) {};
\end{scope}
\node[lab] at (120.26pt,-115.60pt) {$\mathcal I[\Psi\,\mathcal I[\xi \Psi]^2]$};
\begin{scope}[shift={(170.28pt,-110.50pt)}]
\draw[cutshade] (-10.45pt,22.00pt)--(-10.45pt,33.00pt);
\draw[cutshade] (0.00pt,22.00pt)--(0.00pt,33.00pt);
\draw[cutshade] (10.45pt,22.00pt)--(10.45pt,33.00pt);
\draw[iedge] (0.00pt,0.00pt)--(0.00pt,11.00pt);
\draw[iedge] (0.00pt,11.00pt)--(-10.45pt,22.00pt);
\draw[iedge] (-10.45pt,22.00pt)--(-10.45pt,33.00pt);
\draw[iedge] (0.00pt,11.00pt)--(0.00pt,22.00pt);
\draw[iedge] (0.00pt,22.00pt)--(0.00pt,33.00pt);
\draw[iedge] (0.00pt,11.00pt)--(10.45pt,22.00pt);
\draw[iedge] (10.45pt,22.00pt)--(10.45pt,33.00pt);
\node[open] at (0.00pt,0.00pt) {};
\node[open] at (0.00pt,11.00pt) {};
\node[dot] at (-10.45pt,22.00pt) {};
\node[dot] at (-10.45pt,33.00pt) {};
\node[dot] at (0.00pt,22.00pt) {};
\node[dot] at (0.00pt,33.00pt) {};
\node[dot] at (10.45pt,22.00pt) {};
\node[dot] at (10.45pt,33.00pt) {};
\end{scope}
\node[lab] at (170.28pt,-115.60pt) {$\mathcal I[\mathcal I[\xi \Psi]^3]$};
\draw[black!45,line width=0.4pt] (193.41pt,-73.30pt)--(193.41pt,-123.60pt);
\node[lab,anchor=south] at (217.48pt,-80.80pt) {\scriptsize\bfseries KPZ: 1 of 7};
\begin{scope}[shift={(217.48pt,-110.50pt)}]
\draw[cutshade] (0.00pt,11.00pt)--(-5.22pt,22.00pt);
\draw[cutshade] (0.00pt,11.00pt)--(5.22pt,22.00pt);
\draw[iedge] (0.00pt,0.00pt)--(0.00pt,11.00pt);
\draw[dedge] (0.00pt,11.00pt)--(-5.22pt,22.00pt);
\draw[dedge] (0.00pt,11.00pt)--(5.22pt,22.00pt);
\node[open] at (0.00pt,0.00pt) {};
\node[open] at (0.00pt,11.00pt) {};
\node[dot] at (-5.22pt,22.00pt) {};
\node[dot] at (5.22pt,22.00pt) {};
\end{scope}
\node[lab] at (217.48pt,-115.60pt) {$\mathcal I[(\partial_x\Psi)^2]$};
\end{tikzpicture}
\caption{Trees of the MFVs changed by BPHZ in Table~\ref{tab:crossJ}, with the subtree $\varphi$ of each cut shaded. In $\mathcal{I}[\xi\,\mathcal{I}[\xi\Psi]]$, the marked cut isolates $\varphi=\xi\Psi$ and leaves $\upsilon=\Psi$.}
\label{fig:cut_trees}
\end{figure}

By the linearity of integration and differentiation, the corrections arise at the products of a tree.
The expectation of a product is a sum over pairings, which match all occurrences of $\xi$ in pairs.
In Figure~\ref{fig:cut_trees}, the pair involves part of the factor $\mathcal{I}[\xi\Psi]$, and we describe such parts of a tree by cuts.
\begin{definition}[Cut]
A cut selects a subset of factors at the root and repeats this selection in the argument $\tau'$ of each selected $\partial^k\mathcal{I}[\tau']$. An empty selection gives the empty product $\mathbf{1}$, so a selected integral may have argument $\mathbf{1}$.
The selected factors form the subtree $\varphi$. All omitted factors multiply to give $\upsilon$, with $\upsilon=\mathbf{1}$ if none are omitted.
Selecting different copies of a repeated factor gives different cuts.
\end{definition}
We evaluate all omitted factors at the grid point $z$ of the root, including those inside an integral, and thereby assume that the constant term of the Taylor expansion in BPHZ gives the whole correction \citep{bruned2019algebraic}.
We apply these cuts at every node of every tree in $\mathcal{S}_n$.
Let $\mathcal{R}_n$ be the set of resulting subtrees $\varphi$ with at least two factors at the root.
BPHZ corrects the potentially divergent products, i.e., the subtrees in $\mathcal{R}_n$ with $\xi$ and negative degree, which form $\mathcal{T}_-$, and leaves out trees without $\xi$, since their MFVs are deterministic for fixed $u_0$.
For the strict cutoff $|\varphi|<0$ to include the degree-zero products at $\alpha=-2$ and $-2.5$, such as $\Psi^2$ in two dimensions, we set $\alpha=-2.01$ in two and $-2.51$ in three dimensions.
In one dimension, we keep $\alpha=-1.5$, where every subtree in $\mathcal{R}_n$ has nonzero degree.

Following \citet{bruned2018recursive}, we compute the renormalized MFV $\widehat f_\tau^J$ of a tree $\tau$ by first renormalizing its factors and then correcting the product at the root.
For a product $\tau$ of factors $\tau_i$, we form $g_\tau^J=\prod_i\widehat f_{\tau_i}^J$ using the first three rows of Table~\ref{tab:tree_rules}, with $\widehat f_{\tau'}^J$ inside each integral, and set $g_{\mathbf{1}}^J=1$.
Before correcting the whole product, we add the corrections for all proper cuts, $r_\tau^J=g_\tau^J+\sum_{(\varphi,\upsilon)}c_\varphi^J g_\upsilon^J$, where the sum is over the cuts $(\varphi,\upsilon)$ of $\tau$ with $\varphi\in\mathcal T_-$ and $\varphi\ne\tau$.
At each grid point, we set $\widehat f_\tau^J=r_\tau^J+c_\tau^J$ with $c_\tau^J=-\mathbb E[r_\tau^J]$ if $\tau\in\mathcal T_-$ and $c_\tau^J=0$ otherwise.
For example, in $\boldsymbol{\Phi}^4_2$ the three choices of a pair in $\Psi^3$ give $(\Psi^J)^3-3\mathbb E[(\Psi^J)^2]\Psi^J$.

With $u_0$ fixed, we evaluate the expectations by Gaussian pairings, using the noise covariance and the same discrete operators as for the MFVs.
At test time, we recompute the corrections from the known truncation $J$ without fitting to test samples, and the numerical solutions used as targets are unchanged.
The renormalized MFVs remain causal, since each correction multiplies a deterministic constant by renormalized MFVs of smaller trees at the same grid point.
With $\Psi$ also unchanged, Theorem~\ref{thm:causal} applies to them as to the raw MFVs (Section~\ref{sec:fno_cf}) and gives both the same smallest error $\mathcal{E}_0$ at a fixed $J$ for $w\ge d+6$.
Section~\ref{sec:renorm_exp} compares raw and renormalized MFVs with $J$ changed between training and testing, and Appendix~\ref{app:mfv_stability} lists the change of selected raw, centered and BPHZ MFVs from $J$ to $2J$.


\section{Numerical Verification II}
\label{sec:renorm_exp}

\subsection{BPHZ Helps on Singular SPDEs}
In this section, we verify that renormalized MFVs reduce the error of NORS by up to an order of magnitude when the noise truncation $J$ is larger for the test data than for the training data.
As mentioned in Section~\ref{sec:prelim}, \textbf{we train NORS at one $J$ and test it at other values of $J$}.

\paragraph{Setup.}
We consider the reaction--diffusion equation \eqref{eq:app_rd} and the KPZ equation.
The former is non-singular, but its MFVs contain the product $\xi\Psi$, whose expectation also grows with $J$.
We train NORS at $J=16$ and test it at $J=16$, $32$, $64$ and $128$, once with ordinary products (raw MFVs) and once with the renormalization of Section~\ref{sec:renorm_alg} (BPHZ, Figure~\ref{fig:cut_trees}).
For the reaction--diffusion equation, we use NORS of height $3$ with $34$ MFVs, which is the smallest height with nested products such as $\xi\,\mathcal{I}[\xi\Psi]$, where BPHZ differs from centering.
For the KPZ equation, we use the seven MFVs of Section~\ref{sec:mfv} and simulate the data via the Hopf--Cole transform, which requires no renormalization constant in the solver, so the renormalization enters only through the MFVs. More details are in Appendix~\ref{app:crossJ}.

\begin{table}[t]
\caption{Relative $L^2$ error of NORS \textbf{trained at $J=16$} and tested at four values of $J$. 
}
\label{tab:crossJ}
\centering
\small
\begin{tblr}{
  width = \linewidth, colspec = {Q[l,m] Q[l,m] X[1.12,l,m] *{3}{X[l,m]}},
  colsep = 4pt, rowsep = 0.2pt,
  column{1} = {leftsep=0pt}, column{Z} = {rightsep=0pt},
  cell{4,6,8,11,13,15}{2-Z} = {bg=resultbg},
  row{1,2,9} = {rowsep=0.8pt},
  hline{1,Z} = {0.8pt}, hline{2} = {0.5pt}, hline{9} = {0.3pt},
}
Width & MFVs & $J=16$ & $J=32$ & $J=64$ & $J=128$\\
\SetCell[c=6]{l} Reaction--diffusion & & & & & \\
\SetCell[r=2]{l,m} $8$ & Raw & $0.00847$ & $0.0395$ & $0.0621$ & $0.0805$\\
 & BPHZ & $\mathbf{0.00815}$ & $\mathbf{0.0126}$ & $\mathbf{0.0131}$ & $\mathbf{0.0125}$\\
\SetCell[r=2]{l,m} $16$ & Raw & $0.00692$ & $0.0495$ & $0.0794$ & $0.102$\\
 & BPHZ & $\mathbf{0.00688}$ & $\mathbf{0.0114}$ & $\mathbf{0.0121}$ & $\mathbf{0.0120}$\\
\SetCell[r=2]{l,m} $32$ & Raw & $0.00579$ & $0.0588$ & $0.0957$ & $0.124$\\
 & BPHZ & $\mathbf{0.00554}$ & $\mathbf{0.0111}$ & $\mathbf{0.0121}$ & $\mathbf{0.0115}$\\
\SetCell[c=6]{l} KPZ (Hopf--Cole) & & & & & \\
\SetCell[r=2]{l,m} $8$ & Raw & $0.0156$ & $0.0755$ & $0.119$ & $0.143$\\
 & BPHZ & $\mathbf{0.0142}$ & $\mathbf{0.0213}$ & $\mathbf{0.0263}$ & $\mathbf{0.0277}$\\
\SetCell[r=2]{l,m} $16$ & Raw & $0.0125$ & $0.0564$ & $0.0938$ & $0.113$\\
 & BPHZ & $\mathbf{0.0107}$ & $\mathbf{0.0446}$ & $\mathbf{0.0606}$ & $\mathbf{0.0673}$\\
\SetCell[r=2]{l,m} $32$ & Raw & $0.00963$ & $0.0412$ & $0.0757$ & $0.0919$\\
 & BPHZ & $\mathbf{0.00935}$ & $\mathbf{0.0383}$ & $\mathbf{0.0654}$ & $\mathbf{0.0742}$\\
\end{tblr}
\end{table}

\paragraph{Renormalized MFVs against raw MFVs.}
Table~\ref{tab:crossJ} shows that raw and renormalized MFVs have similar errors at $J=16$, and that the renormalized MFVs have the smaller error at every larger $J$ on both equations and at all widths.
On \eqref{eq:app_rd}, the error with raw MFVs increases with $J$ at every width and reaches $0.0805$ to $0.124$ at $J=128$.
In contrast, the error with renormalized MFVs increases by a factor of $1.5$ to $2.0$ from $J=16$ to $J=32$ and then stays between $0.0111$ and $0.0131$.
The renormalization thus reduces the error at $J=128$ by a factor of $6.4$ to $10.8$.
On KPZ, it reduces the error at $J=128$ by a factor of $5.2$ at $w=8$, $1.7$ at $w=16$ and $1.2$ at $w=32$.
The error with renormalized MFVs also increases on this equation, by a factor of about $2$, $6$ and $8$ from $J=16$ to $J=128$ at these widths.

\paragraph{Effect of the divergent products.}
It remains to verify that the divergent products cause the larger error of the raw MFVs.
To this end, we test the models trained on raw MFVs once more and reset only the expectations subtracted by BPHZ to their values at $J=16$ (Table~\ref{tab:crossJ_reset}).
On the reaction--diffusion equation, the error at $J=128$ then decreases to between $0.0114$ and $0.0123$, as with renormalized MFVs.
On the KPZ equation, it decreases to between $0.0301$ and $0.0718$ but is still larger than at $J=16$, as with renormalized MFVs, so the remaining increase is not caused by these expectations.
The renormalization thus removes the error caused by the divergent products, and NORS should take renormalized MFVs for singular SPDEs, and for other SPDEs whose MFVs contain such products, if $J$ differs between training and testing.
Finally, NORS also has a smaller error than FNO-CF at every $J$ (Table~\ref{tab:crossJ_cf}).

\begin{figure}[t]
\centering
\includegraphics[width=\columnwidth]{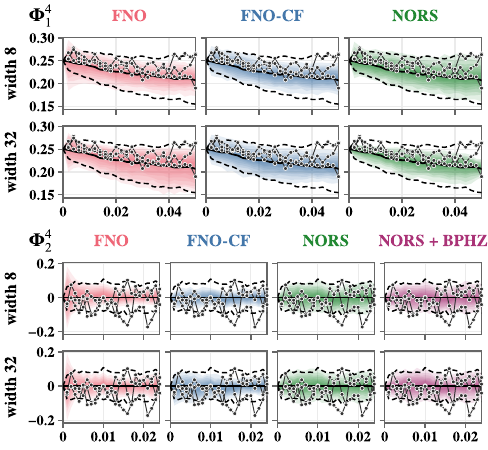}
\caption{Generated paths (shaded quantile bands) and test paths (dashed: $5\%$ and $95\%$ quantiles, solid: median, dots: three paths) near the center of the domain against time $t$, zoomed in on the dynamic $\boldsymbol{\Phi}^4_2$ model by subtracting the test median.}
\label{fig:generator}
\end{figure}

\subsection{FNO as both Generator and Predictor}
\label{sec:generator}
In this subsection, we verify that FNO-CF/NORS+BPHZ fits the law of the data better than FNO/NORS, when the increments of the noise are unobserved, as is the case in practice. A model then has to generate the noise as well as predict the solution, a more challenging task than the prediction from given increments in Section~\ref{sec:fno_exp}.

\paragraph{Setup.}
We consider the $\boldsymbol{\Phi}^4_1$ and $\boldsymbol{\Phi}^4_2$ model with $J=32$. For each SPDE, we train 4 models at the widths $8$, $16$ and $32$, and report $w=16$ in Appendix~\ref{app:generator}. In $\boldsymbol{\Phi}^4_1$, BPHZ leaves the MFVs unchanged, so \mbox{NORS + BPHZ} equals NORS on this model.
Every model computes its input from independent centered Gaussian variables in place of the increments, one at each spatial grid point and time $t_m$ with $m\ge1$.
A generated path thus lacks a target among the data paths, and we train each model with the energy score \citep{gneiting2007strictly}, whose expectation is smallest only for generated paths with the law of the data, as in previous work on neural operators \citep{bulte2025probabilistic} and, with another scoring rule, on neural SDEs \citep{issa2023nonadversarial}.
Our loss adds the energy scores of the paths and of their changes $u(t_m,\cdot)-u(t_{m-1},\cdot)$.
For each model, we generate ten sets of paths, each as large as the test set, and compute each set's loss against the test paths.
We report the score, i.e., the mean of this loss over the ten sets minus its mean over equally large blocks of real training paths.
Since the real training paths have the law of the data, the score estimates a weighted sum of energy distances \citep{szekely2013energy} between the law of the generated paths and that of the data, and this sum is zero only if the two laws agree.

\paragraph{Results.}
FNO-CF has a smaller score than FNO on both SPDEs and at both widths (Table~\ref{tab:generator_all} of Appendix~\ref{app:generator}).
Figure~\ref{fig:generator} shows the paths near the center of the domain, where the generated paths of FNO spread wider than the test paths shortly after $t=0$.
At $t_2$, the $5$--$95\%$ range of the generated paths of FNO is $2.3$ to $2.9$ times that of the test paths on the dynamic $\boldsymbol{\Phi}^4_1$ model and $2.6$ to $2.8$ times on the dynamic $\boldsymbol{\Phi}^4_2$ model, against $1.7$ and $0.70$ to $1.4$ times for FNO-CF. 

In terms of the comparison with FNO-CF, NORS and \mbox{NORS + BPHZ} compute their MFVs from the same Gaussian variables, but their input is not equation free.
On the dynamic $\boldsymbol{\Phi}^4_1$ model, FNO-CF has a smaller score than NORS at $w=8$ and a larger score at $w=32$.
On the dynamic $\boldsymbol{\Phi}^4_2$ model, NORS has a smaller score than FNO-CF at both widths,
whereas FNO-CF has the smaller error on this model in the prediction task of Table~\ref{tab:main}.
On this model, the score of \mbox{NORS + BPHZ} is within $6\%$ of that of NORS,
as with raw and renormalized MFVs at $J=16$ in Table~\ref{tab:crossJ}.
Overall, the causal input keeps its advantage over the trajectory when a model has to generate the noise and predict the solution.

\section{Conclusion}

In this paper, we show that FNO performs weakly on SPDEs mainly because previous studies supply the entire Brownian trajectory to every space-time point, and we prove that the resulting information compression in the lifting layer imposes a positive lower bound on the error of FNO. By taking the instantaneous Brownian increment as input, FNO-CF avoids this loss at any width and improves on FNO by up to an order of magnitude on five SPDE benchmarks. It even surpasses NORS on the singular dynamic $\boldsymbol{\Phi}^4_2$ model and fits the law of the data better than FNO when the noise is unobserved. Furthermore, we developed \texttt{BPHZ-Renorm}, the first package for the BPHZ renormalization of MFVs, with which NORS performs more consistently across noise truncations and its error decreases by up to an order of magnitude. These results show that FNO is already a strong generic baseline for learning SPDEs, and that NORS retains its advantages with renormalized MFVs. Two important future directions are renormalization-group enhanced NOs for critical SPDEs and more valid causal features beyond the current increment and MFVs (Appendix~\ref{app:future}).

\clearpage 
\bibliography{references}
\bibliographystyle{icml2027}


\appendix
\let\theorem\plaintheorem\let\endtheorem\endplaintheorem
\let\proposition\plainproposition\let\endproposition\endplainproposition
\onecolumn
\section{Related Work}
\label{app:related_work}

\paragraph{Neural operators for SPDEs.}
Neural operators for SPDEs typically learn a map from the driving noise to the solution \citep{salvi2022neural,hu2022neural}.
We distinguish two approaches according to how they represent the noise.
Generic operators use representations that can be applied across equations, such as a chaos expansion \citep{neufeld2024solving}.
Examples include the Fourier neural operator (FNO) \citep{li2020fourier}, DeepONet \citep{lu2019deeponet}, the wavelet neural operator \citep{tripura2023wavelet}, SPDENO \citep{shi2026expanding}, and WCE-FiLM-NO \citep{shi2026wiener}.

Equation-specific operators use the linear and nonlinear terms of the SPDE to construct features of the noise.
For example, the neural operator with regularity structure (NORS) \citep{hu2022neural} and the deep latent regularity network (DLR-Net) \citep{gong2023deep} use model feature vectors (MFVs) to approximate the model in the theory of regularity structures.
These features can substantially improve prediction accuracy across a range of SPDEs \citep{li2025spdebench}.
\citet{galimberti2022designing} design causal neural operators, whose architecture respects the order of time, whereas we keep the architecture of FNO and make its input causal.

\paragraph{Regularity structures and renormalization.}
The theory of regularity structures gives meaning to products of distributions that are classically undefined in singular SPDEs \citep{hairer2014theory}.
In this framework, a model provides the polynomials and tree-indexed distributions used to expand the solution locally \citep{hairer2014theory,bruned2019algebraic}.
The MFVs of \citet{chevyrev2024feature} used by NORS and DLR-Net consist of tree-indexed iterated integrals of the noise and initial condition evaluated on a space-time grid.
A related construction for time series uses rooted trees to encode iterated It\^o integrals and quadratic variation in branched neural rough differential equations \citep{thompson2026learning}.

The motivation for using MFVs in NORS comes from the continuity of the solution map \citep{hu2022neural}.
For singular SPDEs, the solution generally depends discontinuously on the driving noise \citep{bruned2019algebraic}.
However, \citet[Theorem~7.8 and Corollary~7.12]{hairer2014theory} proved that, locally in time, the solution depends continuously on the model and the initial condition.
The model constructed directly from regularized noise generally fails to converge as the regularization is removed.
Renormalizing the model introduces counterterms with diverging coefficients into the equation \citep{hairer2014theory}.
For a general class of singular SPDEs, \citet{bruned2019algebraic} construct the Bogoliubov--Parasiuk--Hepp--Zimmermann (BPHZ) renormalization, and \citet{chandra2016analytic} prove convergence of the resulting model.
SPDEBench \citep{li2025spdebench} provides training and evaluation data simulated from these renormalized equations.

\section{Simulation Details}
\label{app:simulation}
We follow the SPDEBench data generation protocol \citep{li2025spdebench} and impose periodic boundary conditions on all SPDEs.
Table~\ref{tab:simulation} summarizes the solver settings and classifies each equation according to Definition~\ref{def:singular}.
We use public SPDEBench datasets ($\dagger$) and generate additional data with the SPDEBench solvers.

\begin{table}[h]
\caption{Simulation settings for each SPDE. We report the noise strength $\sigma$ and the number of samples per truncation level $J$. Arrows indicate the change from simulation to storage resolution.}
\label{tab:simulation}
\centering
\small
\renewcommand{\arraystretch}{1.1}
\begin{tabular*}{\linewidth}{@{\extracolsep{\fill}}lll cc ll rc@{}}
\toprule
SPDE & Space & Time & Resolution & Steps & $\sigma$ & $J$ & Samples & Singular\\
\midrule
Dynamic $\boldsymbol{\Phi}^4_1$ & $[0,1]$ & $[0,0.05]$ & $128$ & $\phantom{0}50$ & $0.1$ & $128$ & $1200$ & No\\
Reaction--diffusion & $[0,1]$ & $[0,0.05]$ & $128$ & $\phantom{0}50$ & $1$ & $16,32,64,128$ & $1200$ & No\\
Navier--Stokes & $[0,1]^2$ & $[0,1]$ & $64^2\to16^2$ & $1000\to100$ & $0.005$ & $64$ & $1200$ & No\\
Dynamic $\boldsymbol{\Phi}^4_2$ & $[0,1]^2$ & $[0,0.025]$ & $32^2$ & $250\to50$ & $0.1$ & $32$\textsuperscript{$\dagger$}$,64$ & $1200$ & Yes\\
Dynamic $\boldsymbol{\Phi}^4_3$ & $[-1,1]^3$ & $[0,0.0354]$ & $17^3$ & $256\to52$ & $1$ & $8$ & $960$ & Yes\\
KPZ\textsuperscript{$\dagger$} & $[0,1]$ & $[0,0.05]$ & $128$ & $\phantom{0}50$ & $0.1$ & $32$ & $1200$ & Yes\\
KPZ (Hopf--Cole) & $[0,1]$ & $[0,0.05]$ & $128$ & $\phantom{0}50$ & $1$ & $16,32,64,128$ & $1200$ & Yes\\
\bottomrule
\end{tabular*}
\end{table}

\paragraph{Truncated noise.}
We write the truncated noise as $\xi^J=\partial_tW^J$. In one dimension, we use the expansion
\begin{equation}\label{eq:app_noise}
W^J(t,x)=\sum_{j=0}^{J}\sqrt{q_j}\,\phi_j(x)\,\beta_j(t),
\end{equation}
where the real Fourier basis consists of $\phi_0=1$, $\phi_{2p-1}(x)=\sqrt2\cos(2\pi px)$, and $\phi_{2p}(x)=\sqrt2\sin(2\pi px)$ for $p=1,\dots,J/2$.
Setting $q_j=1$ for all $j$ gives truncated space-time white noise.

Each solver advances the solution by $\Delta t$ using the increment $\Delta W^J(t)=W^J(t+\Delta t)-W^J(t)$.
The observation times $t_m$ in Section~\ref{sec:prelim} depend on how often we store the solution.
For the one-dimensional equations, we retain every step ($t_m=m\Delta t$, $T=50$), whereas for Navier--Stokes we retain every tenth step ($t_m=10m\Delta t$, $T=99$).
For the dynamic $\boldsymbol{\Phi}^4_2$ and $\boldsymbol{\Phi}^4_3$ models, we retain every fifth step ($t_m=5m\Delta t$), with $T=49$ and $T=51$, respectively.

\subsection{Non-singular SPDEs}
\paragraph{Dynamic $\boldsymbol{\Phi}^4_1$ model.}
We simulate the dynamic $\boldsymbol{\Phi}^4_1$ model
\begin{equation}\label{eq:app_phi41}\tag{$\boldsymbol{\Phi}^4_1$}
\partial_tu-\partial_x^2u=3u-u^3+\sigma\,\xi^J\quad\text{in }[0,0.05]\times\mathbb{T},
\end{equation}
on the torus $\mathbb{T}$ identified with $[0,1]$, with initial condition $u_0(x)=x(1-x)$.
We use truncated space-time white noise from \eqref{eq:app_noise} with $J=128$ and $\sigma=0.1$.
For all one-dimensional equations, we fix the mesh size at $\varepsilon=1/128$ and the time step at $\Delta t=10^{-3}$.
Treating the Laplacian implicitly and the remaining terms explicitly in \eqref{eq:app_phi41} gives the finite difference scheme
\begin{equation}\label{eq:app_scheme}
u(t+\Delta t)=u(t)+\Delta t\,\Delta_\varepsilon u(t+\Delta t)+\Delta t\,\bigl(3u(t)-u(t)^3\bigr)+\sigma\,\Delta W^J(t),
\end{equation}
where $\Delta_\varepsilon$ denotes the second-order central difference approximation to $\partial_x^2$.

\paragraph{Reaction--diffusion equation.}
Replacing the additive noise in \eqref{eq:app_phi41} with multiplicative noise gives
\begin{equation}\label{eq:app_rd}\tag{RD}
\partial_tu-\partial_x^2u=3u-u^3+\sigma\,u\,\xi^J\quad\text{in }[0,0.05]\times\mathbb{T},
\end{equation}
with the same initial condition $u_0(x)=x(1-x)$.
We use truncated space-time white noise from \eqref{eq:app_noise} with $\sigma=1$ and $J\in\{16,32,64,128\}$.
We interpret the stochastic integral in the It\^o sense and apply the Euler--Maruyama discretization, replacing the noise term in \eqref{eq:app_scheme} with $\sigma\,u(t)\,\Delta W^J(t)$.

\paragraph{Navier--Stokes equations.}
In two dimensions, the incompressible Navier--Stokes equations in vorticity form read
\begin{equation}\label{eq:app_ns}\tag{NS}
\partial_tu-\nu\Delta u=-(K\ast u)\cdot\nabla u+g+\sigma\,\xi^J\quad\text{in }[0,1]\times\mathbb{T}^2,
\end{equation}
where $u$ denotes the vorticity and $x=(x_1,x_2)\in\mathbb{T}^2$, which we identify with $[0,1]^2$.
The Biot--Savart law gives the velocity $K\ast u=\nabla^\perp(-\Delta)^{-1}u$, where $K$ is the Biot--Savart kernel and $\nabla^\perp=(\partial_{x_2},-\partial_{x_1})$.
We set $\nu=10^{-4}$, $g(x)=0.1\,(\sin(2\pi(x_1+x_2))+\cos(2\pi(x_1+x_2)))$, and $\sigma=0.005$, and use a single draw of the initial vorticity $u_0$ from a Gaussian random field for all samples.

The noise is white in time and smooth in space.
Specifically, $W^J$ is the sum of ten independent Wiener processes with Fourier frequencies $p=(p_1,p_2)\in\{-J/2+1,\dots,J/2\}^2$ and weights $q_p=\exp(-0.02\,\pi^2(p_1^2+p_2^2))$, where $J=64$.
We discretize space with a Fourier spectral method on a $64\times64$ grid and advance in time with $\Delta t=10^{-3}$, using Crank--Nicolson for the viscous term and explicit Euler for the remaining terms.
We store the solution every tenth step on a $16\times16$ subgrid.
We store the noise as $100$ sums of its increments over ten time steps.
The $m$-th sum, which FNO-CF and NORS take at $t_m$, is $W^J(t_m-\Delta t)-W^J(t_{m-1}-\Delta t)$ with $W^J(t)=0$ for $t<0$, and in Section~\ref{sec:fno_cf}, $V_m$ denotes this sum for the Navier--Stokes equations.
The input of FNO contains one further sum, $W^J(1-\Delta t)-W^J(t_{99}-\Delta t)$, which FNO-CF and NORS do not take.
The solution at $t_m$ also depends on the first increment of the next sum, $W^J(t_m)-W^J(t_m-\Delta t)$, which does not affect Theorem~\ref{thm:causal}, since its proof does not use that $u$ is adapted.

\subsection{Singular SPDEs}
\paragraph{Dynamic $\boldsymbol{\Phi}^4_2$ model.}
On the torus $\mathbb{T}^2$ identified with $[0,1]^2$, the stochastic convolution $X$ solves
\begin{equation}\label{eq:app_X}
\partial_tX-\Delta X=\sigma\,\xi^J,\qquad X(0)=0.
\end{equation}
We define the Wick powers $X^{\diamond2}=X^2-\gamma_J(t)$ and $X^{\diamond3}=X^3-3\gamma_J(t)X$ with time-dependent renormalization constant
\begin{equation}\label{eq:app_gamma}
\gamma_J(t)=\sigma^2\Bigl(t+\sum_{p}\frac{1-e^{-2\mu_pt}}{2\mu_p}\Bigr),\qquad\mu_p=4\pi^2(p_1^2+p_2^2),
\end{equation}
where $-\mu_p$ are the eigenvalues of the Laplacian on $\mathbb{T}^2$ and the sum runs over $p=(p_1,p_2)\in\mathbb{Z}^2\setminus\{0\}$ with $|p_1|,|p_2|\le J$.
Following \citet{daprato2003strong} and SPDEBench, we decompose the solution as $u=X+Y$, where $Y$ satisfies
\begin{equation}\label{eq:app_phi42}\tag{$\boldsymbol{\Phi}^4_2$}
\partial_tY-\Delta Y=3Y-u^{\diamond3},\qquad u^{\diamond3}=Y^3+3Y^2X+3YX^{\diamond2}+X^{\diamond3},
\end{equation}
in $[0,0.025]\times\mathbb{T}^2$ with $Y(0)=u_0$ and $u_0(x)=\sin(2\pi(x_1+x_2))+\cos(2\pi(x_1+x_2))$.
Here $u^{\diamond3}$ denotes the Wick-renormalized cubic term.

To generate truncated space-time white noise, we use the $J^2$ products $\phi_j(x_1)\phi_{j'}(x_2)$ of the basis functions in \eqref{eq:app_noise}, with $0\le j,j'<J$.
We fix $\sigma=0.1$ and consider $J\in\{32,64\}$, using the public dataset for $J=32$.
On a $32\times32$ grid with $\Delta t=10^{-4}$, we solve \eqref{eq:app_X} using Crank--Nicolson in Fourier space and \eqref{eq:app_phi42} using explicit Euler with a five-point finite difference Laplacian.
We evaluate the noise at $(k_1/31,k_2/31)$ for $k_1,k_2\in\{0,\dots,31\}$.

\paragraph{Dynamic $\boldsymbol{\Phi}^4_3$ model.}
Following SPDEBench, we use the lattice approximation of \citet{zhu2018lattice} on the torus $\mathbb{T}^3$ identified with $[-1,1]^3$.
For $J=8$ and mesh size $\varepsilon=2/(2J+1)$, the equation on $\Lambda_\varepsilon=\{-1,-1+\varepsilon,\dots,1-\varepsilon\}^3$ reads
\begin{equation}\label{eq:app_phi43}\tag{$\boldsymbol{\Phi}^4_3$}
\partial_tu-\Delta_\varepsilon u=-u^3+(3C_0-9C_1)\,u+\xi^J\quad\text{in }[0,0.0354]\times\Lambda_\varepsilon,
\end{equation}
with initial condition $u_0=0$.
Here $\Delta_\varepsilon u(x)=\varepsilon^{-2}\sum_{i=1}^3\bigl(u(x+\varepsilon e_i)+u(x-\varepsilon e_i)-2u(x)\bigr)$ is the lattice Laplacian, where $e_i$ are the coordinate unit vectors.
At each step, we draw independent centered Gaussian increments $\Delta W^J(t)$ with variance $\Delta t\,\varepsilon^{-3}$ across lattice points.
The time-independent renormalization constants are
\begin{equation}\label{eq:app_c0c1}
C_0=\frac18\sum_{p}\frac{1}{2\mu^\varepsilon_p},\qquad C_1=\frac1{32}\int_0^{s^*}\sum_{p,p'}\frac{e^{-s(\mu^\varepsilon_p+\mu^\varepsilon_{p'}+\mu^\varepsilon_{p+p'})}}{4\mu^\varepsilon_p\mu^\varepsilon_{p'}}\,ds,\qquad\mu^\varepsilon_p=\frac{4}{\varepsilon^2}\sum_{i=1}^3\sin^2\Bigl(\frac{\pi\varepsilon p_i}{2}\Bigr),
\end{equation}
where $-\mu^\varepsilon_p$ is the Fourier multiplier of $\Delta_\varepsilon$ and $s^*=12/\min_p\mu^\varepsilon_p$.
The sums run over $p=(p_1,p_2,p_3)$ and $p'$ in $\mathbb{Z}^3\setminus\{0\}$ with $|p_i|,|p'_i|\le J$.
Applying the trapezoidal rule with $48$ equally spaced nodes on $[0,s^*]$ gives $3C_0-9C_1\approx2.8075$.

We take $256$ steps of size $\Delta t=1.384\times10^{-4}$ using an implicit--explicit Euler scheme.
Treating the lattice Laplacian implicitly in Fourier space and the remaining terms explicitly gives
\begin{equation}\label{eq:app_phi43_scheme}
\mathcal{F}_\varepsilon[u(t+\Delta t)](p)=\frac{\mathcal{F}_\varepsilon\bigl[u(t)+\Delta t\,\bigl(-u(t)^3+(3C_0-9C_1)\,u(t)\bigr)+\Delta W^J(t)\bigr](p)}{1+\Delta t\,\mu^\varepsilon_p},
\end{equation}
where $\mathcal{F}_\varepsilon$ is the discrete Fourier transform on $\Lambda_\varepsilon$ and $p$ runs over the frequencies with $|p_i|\le J$.

\paragraph{KPZ equation.}
The direct KPZ benchmark simulates the regularized and renormalized equation \citep{hairer2013solving}
\begin{equation}\label{eq:app_kpz}\tag{KPZ}
\partial_tu-\partial_x^2u=\lambda\,(\partial_xu)^2-\lambda J+\sigma\,\xi^J\quad\text{in }[0,0.05]\times\mathbb{T},
\end{equation}
with $u_0(x)=x(1-x)$, $\lambda=0.5$, $\sigma=0.1$, and $J=32$.
The public dataset uses the renormalization constant $\lambda J$, which does not depend on $\sigma$.
To smooth the noise in \eqref{eq:app_noise}, we set $\sqrt{q_0}=1$ and $\sqrt{q_{2p-1}}=\sqrt{q_{2p}}=\chi(p/(J+1))$.
The mollifier $\chi$ equals $\exp\bigl(1-1/(1-(y/r)^2)\bigr)$ for $|y|<r$ and vanishes elsewhere, with $r\approx1.017$ chosen so that $\int\chi(y)^2dy=1$.
We adapt \eqref{eq:app_scheme} by replacing $3u(t)-u(t)^3$ with $\lambda\,(\partial_\varepsilon u(t))^2-\lambda J$, where $\partial_\varepsilon$ is the central difference approximation to $\partial_x$.
In this dataset, $\Delta_\varepsilon$ takes $u=0$ outside $[0,1]$ instead of the periodic values.

\paragraph{KPZ equation via the Hopf--Cole transform.}
For the KPZ equation with nonlinearity $\lambda(\partial_xu)^2$ and noise $\sigma\,\xi$, the Hopf--Cole transform gives $u=\lambda^{-1}\log Z$ \citep{hairer2013solving}, where $Z$ solves the multiplicative stochastic heat equation
\begin{equation}\label{eq:app_she}\tag{SHE}
\partial_tZ-\partial_x^2Z=\lambda\sigma\,Z\,\xi\quad\text{in }[0,0.05]\times\mathbb{T},
\end{equation}
with $Z(0)=e^{\lambda u_0}$ and the stochastic integral interpreted in the It\^o sense.
We replace $\xi$ in \eqref{eq:app_she} with the truncated noise $\xi^J$ from the direct KPZ benchmark and set $u_0(x)=x(1-x)$, $\lambda=0.5$, $\sigma=1$, and $J\in\{16,32,64,128\}$.
The resulting update $Z(t+\Delta t)=Z(t)+\Delta t\,\Delta_\varepsilon Z(t+\Delta t)+\lambda\sigma\,Z(t)\,\Delta W^J(t)$ requires no renormalization constant.

\section{Implementation Details}
\label{app:implementation}
In this section, we give the inputs, the network and the training of the models in Section~\ref{sec:fno_exp}, define the metrics, and list the results in all metrics.

\subsection{Models}
\paragraph{Inputs.}
FNO takes the trajectory \eqref{eq:fno_input}, and FNO-CF takes the current increment \eqref{eq:cf_input}.
For the dynamic $\boldsymbol{\Phi}^4_2$ and $\boldsymbol{\Phi}^4_3$ models, the trajectory consists of the values $W^J(t_m,x)$ at all times $t_m$, which carry the same information as the increments (Remark~\ref{rem:bound_inputs}).
NORS takes the MFVs in Table~\ref{tab:mfvs} with ordinary products, i.e., without renormalization, computed at the times $t_m$ and on the spatial grid of $u$ (Remark~\ref{rem:causal}).
For the dynamic $\boldsymbol{\Phi}^4_1$ model, the input of all three models also contains $u_0(x)$.
For the dynamic $\boldsymbol{\Phi}^4_3$ model, $t_m/t_T$ and the sine and cosine of $\pi(x_i+1)$ for $i=1,2,3$ replace $t_m$ and $x$ in the input of all three models (Remark~\ref{rem:variants}).

\begin{table}[ht]
\caption{MFVs of NORS in Section~\ref{sec:fno_exp}, with $\Psi=\mathcal{I}[\xi]$.}
\label{tab:mfvs}
\centering
\small
\begin{tblr}{
  width = \linewidth, colspec = {Q[l,m] Q[c,m] Q[l,m] X[l,m]},
  colsep = 4pt, rowsep = 1.5pt,
  column{1} = {leftsep=0pt}, column{Z} = {rightsep=0pt},
  hline{1,Z} = {0.8pt}, hline{2} = {0.5pt}, hline{3-6} = {0.3pt,black!30},
}
SPDE & Number & MFVs without products & Integrals of products\\
$\boldsymbol{\Phi}^4_1$ & $10$ & $\Psi$, $P$, $\mathcal{I}[\Psi]$, $\mathcal{I}[P]$ & $\mathcal{I}[\Psi^2]$, $\mathcal{I}[\Psi P]$, $\mathcal{I}[P^2]$, $\mathcal{I}[\Psi^3]$, $\mathcal{I}[\Psi^2P]$, $\mathcal{I}[\Psi P^2]$\\
\mbox{Navier--Stokes} & $7$ & $\Psi$, $P$, $\mathcal{I}[\Psi]$, $\mathcal{I}[P]$ & $\mathcal{I}[\Psi^2]$, $\mathcal{I}[\Psi P]$, $\mathcal{I}[P^2]$\\
KPZ & $7$ & $\Psi$, $P$, $\mathcal{I}[\Psi]$, $\mathcal{I}[P]$ & $\mathcal{I}[(\partial_x\Psi)^2]$, $\mathcal{I}[\partial_x\Psi\,\partial_xP]$, $\mathcal{I}[(\partial_xP)^2]$\\
$\boldsymbol{\Phi}^4_2$ & $15$ & $\Psi$, $P$, $\mathcal{I}[\Psi]$, $\mathcal{I}[P]$ & {$\mathcal{I}[\Psi^2]$, $\mathcal{I}[\Psi P]$, $\mathcal{I}[P^2]$, $\mathcal{I}[\Psi^3]$, $\mathcal{I}[\Psi^2P]$, $\mathcal{I}[\Psi P^2]$,\\$\mathcal{I}[P^3]$, $\mathcal{I}[\Psi^4]$, $\mathcal{I}[\Psi^3P]$, $\mathcal{I}[\Psi^2P^2]$, $\mathcal{I}[\Psi P^3]$}\\
$\boldsymbol{\Phi}^4_3$ & $7$ & $\Psi$, $\mathcal{I}[\Psi]$ & $\mathcal{I}[\Psi^2]$, $\mathcal{I}[\Psi^3]$, $\mathcal{I}[\Psi^4]$, $\mathcal{I}[\Psi^2\mathcal{I}[\Psi^2]]$, $\mathcal{I}[\Psi^2\mathcal{I}[\Psi^3]]$\\
\end{tblr}
\end{table}

\paragraph{Architecture.}
For each SPDE, the three models use the FNO of Section~\ref{sec:prelim} with the number of Fourier layers and modes in Table~\ref{tab:hyper}.
The activation $\rho$ is GELU and is omitted after the last Fourier layer, and the projection $Q$ has one hidden layer with $128$ channels.
We append six zero time points after the lifting layer and remove them before the projection.
SPDEBench does not list the hyperparameters of FNO for the dynamic $\boldsymbol{\Phi}^4_3$ model, and we extend its FNO to three space dimensions.
Since only the size of the lifting layer depends on the input, the numbers of parameters of the three models at the same width differ by less than $0.5\%$.

\paragraph{Training.}
We train all models with Adam at the initial learning rate $10^{-3}$ and minimize the relative $L^2$ error \eqref{eq:app_l2} for at most $1000$ epochs.
For the Navier--Stokes equations, the KPZ equation and the dynamic $\boldsymbol{\Phi}^4_2$ and $\boldsymbol{\Phi}^4_3$ models, we use the schedule of the FNO code of SPDEBench for all three models, which is based on the validation error.
The learning rate is divided by ten, down to a minimum of $10^{-7}$, if this error has not decreased by more than the fraction $10^{-6}$ of its value for more than $50$ epochs.
For NORS on the two-dimensional SPDEs this fraction is $10^{-4}$, which gives the same learning rates in our runs.
The training stops after $100$ epochs in which the error has not decreased by at least $10^{-4}$, and we keep the parameters at the last such decrease.

For the dynamic $\boldsymbol{\Phi}^4_1$ model, we train for all $1000$ epochs and evaluate the validation error every ten epochs.
The learning rate is halved, down to a minimum of $10^{-5}$, if the validation error has not decreased by more than the fraction $5\cdot10^{-4}$ of its value for more than five evaluations, and the norm of the gradient is clipped at one.
We keep the parameters with the smallest validation error.
After the last epoch, the test errors at the widths $8$, $16$ and $32$ are $0.0620$, $0.0508$ and $0.0300$ for FNO, $0.00107$, $0.00101$ and $0.000767$ for FNO-CF, and $0.000208$, $0.000161$ and $0.000184$ for NORS.
The factor between FNO and FNO-CF is thus $39$ to $58$ after the last epoch and $26$ to $42$ in Table~\ref{tab:main}.

\begin{table}[h]
\caption{Hyperparameters of FNO, FNO-CF and NORS. Parameters are counted for FNO-CF, and each complex weight counts once.}
\label{tab:hyper}
\centering
\small
\begin{tblr}{
  width = \linewidth, colspec = {X[l,m] Q[c,m] Q[c,m] Q[c,m] Q[c,m] Q[c,m] *{3}{Q[r,m]}},
  colsep = 4pt, rowsep = 1.5pt,
  column{1} = {leftsep=0pt}, column{Z} = {rightsep=0pt},
  hline{1,Z} = {0.8pt}, hline{3} = {0.5pt}, hline{2} = {7-9}{0.3pt},
}
\SetCell[r=2]{l,m} SPDE & \SetCell[r=2]{c,m} {Fourier\\layers} & \SetCell[r=2]{c,m} {Modes in\\space; time} & \SetCell[r=2]{c,m} {Batch\\size} & \SetCell[r=2]{c,m} {Weight\\decay} & \SetCell[r=2]{c,m} {Samples for training/\\validation/test} & \SetCell[c=3]{c} Parameters at width & & \\
 & & & & & & $8$ & $16$ & $32$\\
$\boldsymbol{\Phi}^4_1$ & $4$ & $32$; $32$ & $10$ & $10^{-6}$ & $840/180/180$ & $0.526$M & $2.10$M & $8.40$M\\
\mbox{Navier--Stokes} & $3$ & $8,8$; $8$ & $20$ & $10^{-4}$ & $840/180/180$ & $0.395$M & $1.58$M & $6.30$M\\
KPZ & $3$ & $16$; $16$ & $20$ & $10^{-4}$ & $840/180/180$ & $0.0998$M & $0.396$M & $1.58$M\\
$\boldsymbol{\Phi}^4_2$ & $3$ & $16,16$; $16$ & $20$ & $10^{-4}$ & $840/180/180$ & $3.15$M & $12.6$M & $50.3$M\\
$\boldsymbol{\Phi}^4_3$ & $3$ & $8,8,8$; $16$ & $20$ & $10^{-4}$ & $680/140/140$ & $12.6$M & $50.3$M & $201$M\\
\end{tblr}
\end{table}

\paragraph{DLR-Net.}
DLR-Net \citep{gong2023deep} takes MFVs as input and applies a network with one hidden layer to them at every grid point, whose output is a further field $v$.
It then computes the MFVs that contain $P$ again with $v$ in place of $P$, and its Fourier layers take both sets of MFVs.
DLR-Net thus differs from the other models beyond the input of the lifting layer.

We use the implementation of SPDEBench with its own MFVs.
On the dynamic $\boldsymbol{\Phi}^4_1$ model, these are the ones in Table~\ref{tab:mfvs}.
On the KPZ equation, $\mathcal{I}[(\partial_x\Psi)^2-J]$ replaces $\mathcal{I}[(\partial_x\Psi)^2]$, and on the dynamic $\boldsymbol{\Phi}^4_2$ model, only the first seven MFVs in Table~\ref{tab:mfvs} are used.
On the Navier--Stokes equations, the $33$ MFVs are $\Psi$, $P$, their first derivatives in space, and $\mathcal{I}$ of each of these six fields and of each product of two of them, including squares.
The numbers of Fourier layers and modes and the training are those of FNO, with two exceptions.
On the dynamic $\boldsymbol{\Phi}^4_1$ model, the implementation has $16$ modes in space and in time and thus about a quarter of the parameters of FNO at the same width.
On the KPZ equation and the dynamic $\boldsymbol{\Phi}^4_2$ model, it keeps the parameters with the smallest validation error.
The implementation does not cover the dynamic $\boldsymbol{\Phi}^4_3$ model, and we extend it to three dimensions with the MFVs and the Fourier layers of NORS.
Since $u_0=0$ there, these MFVs do not contain $P$, and the MFVs with $v$ are $v$, $\mathcal{I}[v]$, $\mathcal{I}[\Psi v]$, $\mathcal{I}[v^2]$, $\mathcal{I}[\Psi^2v]$, $\mathcal{I}[\Psi v^2]$, $\mathcal{I}[v^3]$, $\mathcal{I}[\Psi^3v]$, $\mathcal{I}[\Psi^2v^2]$ and $\mathcal{I}[\Psi v^3]$.

\subsection{Metrics}
We use five metrics of SPDEBench, where smaller values are better.
Let $u_n$ and $\hat u_n$ be the solution and the prediction for the samples $n=1,\dots,N$ of a test batch with $N=20$, and let $\|\cdot\|$ be the Euclidean norm over the grid points $z=(t_m,x)$ with $m\ge1$ as in Section~\ref{sec:fno_bound}.
We leave out $t_0$, where $u$ is the given initial condition.
The relative $L^2$ error is
\begin{equation}\label{eq:app_l2}
\frac1N\sum_{n=1}^N\frac{\|u_n-\hat u_n\|}{\|u_n\|}.
\end{equation}
For the relative $W^{1,2}$ error, we replace both norms in \eqref{eq:app_l2} by $\bigl(\sum_{m\ge1}\sum_k(1+|k|^2)\,|\mathcal{F}_xg(t_m,k)|^2\bigr)^{1/2}$ for $g=u_n-\hat u_n$ and $g=u_n$, where $\mathcal{F}_x$ is the discrete Fourier transform over the spatial grid with integer frequencies $k$.
The RMSE is the root of the mean of $|u_n(z)-\hat u_n(z)|^2$ over all samples and grid points.

The other two metrics compare correlations over the samples.
Let $r(z,z')$ and $\hat r(z,z')$ be the sample correlations of $u_n(z)$ and $u_n(z')$ and of $\hat u_n(z)$ and $\hat u_n(z')$ over $n$.
The autocorrelation error is the mean of $|r(z,z')-\hat r(z,z')|$ over all pairs of grid points at the same $x$ and at different times, and the cross-correlation error is its mean over all pairs at the same time and at different $x$.
As in SPDEBench, we average every metric over the test batches.

\subsection{Results in All Metrics}
Table~\ref{tab:main_std} gives the relative $L^2$ errors of Table~\ref{tab:main} with the standard deviation over the test paths.
Table~\ref{tab:cf_bound} compares the MSE of FNO-CF with the estimated lower bound for FNO in Table~\ref{tab:bound}.
Tables~\ref{tab:metrics1}, \ref{tab:metrics2} and~\ref{tab:metrics3} list the results of FNO, FNO-CF, NORS and DLR-Net in the five metrics, including the dynamic $\boldsymbol{\Phi}^4_2$ model with $J=64$.
For each SPDE and width, FNO, FNO-CF and NORS are in the same order in all five metrics.
DLR-Net has a smaller error than FNO-CF in all five metrics except on the dynamic $\boldsymbol{\Phi}^4_2$ model, where this holds only for $J=64$ and $w\ge16$.
Its relative $L^2$ error is $0.79$ to $1.33$ times that of NORS.
On the dynamic $\boldsymbol{\Phi}^4_2$ model with $J=64$ and $w=8$, the validation error of FNO stays close to one, and the training stops early.

\begin{table}[!ht]
\caption{Relative $L^2$ error on the test set in Table~\ref{tab:main}, given as the mean $\pm$ standard deviation over the test paths. Bold numbers are the smallest means in each row. The ratio is the error of FNO divided by the error of FNO-CF.}
\label{tab:main_std}
\centering
\small
\begin{tblr}{
  width = \linewidth, colspec = {Q[l,m] Q[c,m] *{3}{X[l,m]} Q[r,m]},
  colsep = 4pt, rowsep = 1.2pt,
  column{1} = {leftsep=0pt}, column{Z} = {rightsep=0pt},
  cell{2-Z}{4} = {bg=resultbg},
  hline{1,Z} = {0.8pt}, hline{2} = {0.5pt}, hline{5,8,11,14} = {0.3pt},
}
SPDE & Width & FNO & \mbox{FNO-CF} & NORS & Ratio\\
\SetCell[r=3]{l,m} $\boldsymbol{\Phi}^4_1$ & $8$ & $0.0444\pm0.0039$ & $0.00107\pm0.00034$ & $\mathbf{0.000208}\pm0.000089$ & $41.7$\\
 & $16$ & $0.0318\pm0.0029$ & $0.00101\pm0.00045$ & $\mathbf{0.000118}\pm0.000061$ & $31.4$\\
 & $32$ & $0.0194\pm0.0017$ & $0.000752\pm0.000209$ & $\mathbf{0.000135}\pm0.000086$ & $25.8$\\
\SetCell[r=3]{l,m} {Navier--\\Stokes} & $8$ & $0.0768\pm0.0062$ & $0.0388\pm0.0027$ & $\mathbf{0.0200}\pm0.0013$ & $1.98$\\
 & $16$ & $0.0511\pm0.0038$ & $0.0294\pm0.0021$ & $\mathbf{0.0195}\pm0.0014$ & $1.74$\\
 & $32$ & $0.0361\pm0.0026$ & $0.0287\pm0.0020$ & $\mathbf{0.0193}\pm0.0014$ & $1.25$\\
\SetCell[r=3]{l,m} KPZ & $8$ & $0.0304\pm0.0017$ & $0.00824\pm0.00051$ & $\mathbf{0.00268}\pm0.00052$ & $3.69$\\
 & $16$ & $0.0217\pm0.0012$ & $0.00809\pm0.00052$ & $\mathbf{0.00231}\pm0.00040$ & $2.69$\\
 & $32$ & $0.0146\pm0.0008$ & $0.00759\pm0.00045$ & $\mathbf{0.00198}\pm0.00033$ & $1.92$\\
\SetCell[r=3]{l,m} $\boldsymbol{\Phi}^4_2$ & $8$ & $0.0725\pm0.0024$ & $\mathbf{0.0335}\pm0.0003$ & $0.0427\pm0.0004$ & $2.16$\\
 & $16$ & $0.0629\pm0.0027$ & $\mathbf{0.0335}\pm0.0003$ & $0.0427\pm0.0004$ & $1.88$\\
 & $32$ & $0.0473\pm0.0004$ & $\mathbf{0.0335}\pm0.0003$ & $0.0409\pm0.0004$ & $1.41$\\
\SetCell[r=3]{l,m} $\boldsymbol{\Phi}^4_3$ & $8$ & $0.514\pm0.004$ & $0.179\pm0.002$ & $\mathbf{0.0727}\pm0.0005$ & $2.87$\\
 & $16$ & $0.372\pm0.003$ & $0.132\pm0.001$ & $\mathbf{0.0726}\pm0.0005$ & $2.81$\\
 & $32$ & $0.235\pm0.002$ & $0.113\pm0.001$ & $\mathbf{0.0727}\pm0.0005$ & $2.08$\\
\end{tblr}
\end{table}

\begin{table}[h]
\caption{MSE of FNO-CF and the estimated lower bound for FNO at the same width. The MSE is normalized as in Table~\ref{tab:bound}.}
\label{tab:cf_bound}
\centering
\small
\begin{tblr}{
  colspec = {Q[c,m] Q[l,m] *{4}{Q[l,m]}}, colsep = 8pt, rowsep = 1.2pt,
  column{1} = {leftsep=0pt}, column{Z} = {rightsep=0pt},
  cell{3,5,7}{2-Z} = {bg=resultbg},
  hline{1,Z} = {0.8pt}, hline{2} = {0.5pt}, hline{4,6} = {0.3pt},
}
Width & & $\boldsymbol{\Phi}^4_1$ & $\boldsymbol{\Phi}^4_2$ & $\boldsymbol{\Phi}^4_3$ & KPZ\\
\SetCell[r=2]{c,m} $8$ & Lower bound for FNO & $0.00164$ & $0.00473$ & $0.258$ & $0.000700$\\
 & FNO-CF & $1.18\times10^{-6}$ & $0.00112$ & $0.0320$ & $6.77\times10^{-5}$\\
\SetCell[r=2]{c,m} $16$ & Lower bound for FNO & $0.000875$ & $0.00343$ & $0.132$ & $0.000350$\\
 & FNO-CF & $1.11\times10^{-6}$ & $0.00112$ & $0.0175$ & $6.52\times10^{-5}$\\
\SetCell[r=2]{c,m} $32$ & Lower bound for FNO & $0.000327$ & $0.00201$ & $0.0505$ & $0.000113$\\
 & FNO-CF & $5.83\times10^{-7}$ & $0.00112$ & $0.0128$ & $5.74\times10^{-5}$\\
\end{tblr}
\end{table}

\begin{table}[!ht]
\caption{Relative $L^2$ and $W^{1,2}$ errors on the test set. Bold numbers are the smallest in each row for each metric.}
\label{tab:metrics1}
\centering
\small
\begin{tblr}{
  width = \linewidth, colspec = {Q[l,m] Q[c,m] *{8}{X[l,m]}},
  colsep = 4pt, rowsep = 1.2pt,
  column{1} = {leftsep=0pt}, column{Z} = {rightsep=0pt},
  cell{3-Z}{4,8} = {bg=resultbg},
  hline{1,Z} = {0.8pt}, hline{3} = {0.5pt}, hline{6,9,12,15,18} = {0.3pt},
  hline{2} = {3-6}{0.3pt,lr,endpos},
  hline{2} = {7-10}{0.3pt,lr,endpos},
}
\SetCell[r=2]{l,m} SPDE & \SetCell[r=2]{c,m} Width & \SetCell[c=4]{c} Relative $L^2$ error & & & & \SetCell[c=4]{c} Relative $W^{1,2}$ error & & &\\
 & & \mbox{FNO} & \mbox{FNO-CF} & \mbox{NORS} & \mbox{DLR-Net} & \mbox{FNO} & \mbox{FNO-CF} & \mbox{NORS} & \mbox{DLR-Net}\\
\SetCell[r=3]{l,m} $\boldsymbol{\Phi}^4_1$ & $8$ & $0.0444$ & $0.00107$ & $\mathbf{0.000208}$ & $0.000278$ & $0.253$ & $0.0242$ & $\mathbf{0.00124}$ & $0.00138$\\
 & $16$ & $0.0318$ & $0.00101$ & $\mathbf{0.000118}$ & $0.000123$ & $0.207$ & $0.0241$ & $0.000995$ & $\mathbf{0.000863}$\\
 & $32$ & $0.0194$ & $0.000752$ & $0.000135$ & $\mathbf{0.000112}$ & $0.161$ & $0.0233$ & $0.00151$ & $\mathbf{0.000908}$\\
\SetCell[r=3]{l,m} {Navier--\\Stokes} & $8$ & $0.0768$ & $0.0388$ & $0.0200$ & $\mathbf{0.0195}$ & $0.109$ & $0.0571$ & $0.0301$ & $\mathbf{0.0287}$\\
 & $16$ & $0.0511$ & $0.0294$ & $0.0195$ & $\mathbf{0.0192}$ & $0.0729$ & $0.0435$ & $0.0286$ & $\mathbf{0.0277}$\\
 & $32$ & $0.0361$ & $0.0287$ & $0.0193$ & $\mathbf{0.0192}$ & $0.0516$ & $0.0420$ & $0.0277$ & $\mathbf{0.0276}$\\
\SetCell[r=3]{l,m} KPZ & $8$ & $0.0304$ & $0.00824$ & $\mathbf{0.00268}$ & $0.00299$ & $0.118$ & $0.0628$ & $\mathbf{0.0325}$ & $0.0366$\\
 & $16$ & $0.0217$ & $0.00809$ & $0.00231$ & $\mathbf{0.00197}$ & $0.0962$ & $0.0598$ & $0.0276$ & $\mathbf{0.0217}$\\
 & $32$ & $0.0146$ & $0.00759$ & $\mathbf{0.00198}$ & $0.00202$ & $0.0759$ & $0.0556$ & $0.0212$ & $\mathbf{0.0210}$\\
\SetCell[r=3]{l,m} {$\boldsymbol{\Phi}^4_2$\\$J=32$} & $8$ & $0.0725$ & $\mathbf{0.0335}$ & $0.0427$ & $0.0425$ & $0.404$ & $\mathbf{0.241}$ & $0.293$ & $0.293$\\
 & $16$ & $0.0629$ & $\mathbf{0.0335}$ & $0.0427$ & $0.0394$ & $0.370$ & $\mathbf{0.241}$ & $0.294$ & $0.270$\\
 & $32$ & $0.0473$ & $\mathbf{0.0335}$ & $0.0409$ & $0.0393$ & $0.312$ & $\mathbf{0.241}$ & $0.280$ & $0.269$\\
\SetCell[r=3]{l,m} {$\boldsymbol{\Phi}^4_2$\\$J=64$} & $8$ & $0.993$ & $\mathbf{0.0645}$ & $0.0818$ & $0.0765$ & $1.03$ & $\mathbf{0.367}$ & $0.446$ & $0.412$\\
 & $16$ & $0.124$ & $0.0643$ & $0.0787$ & $\mathbf{0.0619}$ & $0.575$ & $0.366$ & $0.426$ & $\mathbf{0.359}$\\
 & $32$ & $0.0944$ & $0.0643$ & $0.0705$ & $\mathbf{0.0623}$ & $0.471$ & $0.366$ & $0.388$ & $\mathbf{0.362}$\\
\SetCell[r=3]{l,m} $\boldsymbol{\Phi}^4_3$ & $8$ & $0.514$ & $0.179$ & $0.0727$ & $\mathbf{0.0726}$ & $0.593$ & $0.242$ & $0.0936$ & $\mathbf{0.0935}$\\
 & $16$ & $0.372$ & $0.132$ & $\mathbf{0.0726}$ & $0.0727$ & $0.435$ & $0.182$ & $\mathbf{0.0935}$ & $0.0936$\\
 & $32$ & $0.235$ & $0.113$ & $\mathbf{0.0727}$ & $0.0728$ & $0.278$ & $0.159$ & $\mathbf{0.0937}$ & $\mathbf{0.0937}$\\
\end{tblr}
\end{table}

\begin{table}[!ht]
\caption{Autocorrelation and cross-correlation errors on the test set. Bold numbers are the smallest in each row for each metric.}
\label{tab:metrics2}
\centering
\small
\begin{tblr}{
  width = \linewidth, colspec = {Q[l,m] Q[c,m] *{8}{X[l,m]}},
  colsep = 4pt, rowsep = 1.2pt,
  column{1} = {leftsep=0pt}, column{Z} = {rightsep=0pt},
  cell{3-Z}{4,8} = {bg=resultbg},
  hline{1,Z} = {0.8pt}, hline{3} = {0.5pt}, hline{6,9,12,15,18} = {0.3pt},
  hline{2} = {3-6}{0.3pt,lr,endpos},
  hline{2} = {7-10}{0.3pt,lr,endpos},
}
\SetCell[r=2]{l,m} SPDE & \SetCell[r=2]{c,m} Width & \SetCell[c=4]{c} Autocorrelation error & & & & \SetCell[c=4]{c} Cross-correlation error & & &\\
 & & \mbox{FNO} & \mbox{FNO-CF} & \mbox{NORS} & \mbox{DLR-Net} & \mbox{FNO} & \mbox{FNO-CF} & \mbox{NORS} & \mbox{DLR-Net}\\
\SetCell[r=3]{l,m} $\boldsymbol{\Phi}^4_1$ & $8$ & $0.114$ & $0.00213$ & $\mathbf{0.000419}$ & $0.000443$ & $0.0911$ & $0.00201$ & $0.000408$ & $\mathbf{0.000365}$\\
 & $16$ & $0.0701$ & $0.00187$ & $\mathbf{0.000245}$ & $0.000261$ & $0.0616$ & $0.00187$ & $0.000215$ & $\mathbf{0.000214}$\\
 & $32$ & $0.0402$ & $0.00149$ & $0.000272$ & $\mathbf{0.000182}$ & $0.0372$ & $0.00144$ & $0.000245$ & $\mathbf{0.000168}$\\
\SetCell[r=3]{l,m} {Navier--\\Stokes} & $8$ & $0.0636$ & $0.0250$ & $0.0131$ & $\mathbf{0.0128}$ & $0.0596$ & $0.0292$ & $0.0155$ & $\mathbf{0.0152}$\\
 & $16$ & $0.0385$ & $0.0194$ & $0.0128$ & $\mathbf{0.0126}$ & $0.0402$ & $0.0228$ & $0.0153$ & $\mathbf{0.0151}$\\
 & $32$ & $0.0241$ & $0.0187$ & $0.0127$ & $\mathbf{0.0126}$ & $0.0279$ & $0.0223$ & $0.0152$ & $\mathbf{0.0151}$\\
\SetCell[r=3]{l,m} KPZ & $8$ & $0.138$ & $0.0296$ & $\mathbf{0.0113}$ & $0.0121$ & $0.109$ & $0.0296$ & $\mathbf{0.0128}$ & $0.0138$\\
 & $16$ & $0.0871$ & $0.0284$ & $0.00909$ & $\mathbf{0.00799}$ & $0.0770$ & $0.0281$ & $0.0111$ & $\mathbf{0.00957}$\\
 & $32$ & $0.0539$ & $0.0264$ & $0.00784$ & $\mathbf{0.00779}$ & $0.0512$ & $0.0259$ & $0.00987$ & $\mathbf{0.00975}$\\
\SetCell[r=3]{l,m} {$\boldsymbol{\Phi}^4_2$\\$J=32$} & $8$ & $0.261$ & $\mathbf{0.0857}$ & $0.115$ & $0.114$ & $0.199$ & $\mathbf{0.0862}$ & $0.110$ & $0.109$\\
 & $16$ & $0.200$ & $\mathbf{0.0855}$ & $0.115$ & $0.103$ & $0.167$ & $\mathbf{0.0859}$ & $0.110$ & $0.101$\\
 & $32$ & $0.130$ & $\mathbf{0.0856}$ & $0.109$ & $0.103$ & $0.122$ & $\mathbf{0.0860}$ & $0.105$ & $0.101$\\
\SetCell[r=3]{l,m} {$\boldsymbol{\Phi}^4_2$\\$J=64$} & $8$ & $0.577$ & $\mathbf{0.0751}$ & $0.0996$ & $0.0910$ & $0.245$ & $\mathbf{0.0761}$ & $0.0964$ & $0.0899$\\
 & $16$ & $0.174$ & $0.0749$ & $0.0943$ & $\mathbf{0.0721}$ & $0.149$ & $0.0759$ & $0.0925$ & $\mathbf{0.0731}$\\
 & $32$ & $0.117$ & $0.0749$ & $0.0827$ & $\mathbf{0.0725}$ & $0.112$ & $0.0758$ & $0.0826$ & $\mathbf{0.0735}$\\
\SetCell[r=3]{l,m} $\boldsymbol{\Phi}^4_3$ & $8$ & $0.166$ & $0.0453$ & $0.0181$ & $\mathbf{0.0180}$ & $0.137$ & $0.0471$ & $\mathbf{0.0193}$ & $\mathbf{0.0193}$\\
 & $16$ & $0.106$ & $0.0327$ & $\mathbf{0.0181}$ & $\mathbf{0.0181}$ & $0.0992$ & $0.0345$ & $\mathbf{0.0193}$ & $\mathbf{0.0193}$\\
 & $32$ & $0.0622$ & $0.0279$ & $\mathbf{0.0181}$ & $\mathbf{0.0181}$ & $0.0624$ & $0.0297$ & $\mathbf{0.0193}$ & $\mathbf{0.0193}$\\
\end{tblr}
\end{table}

\begin{table}[!ht]
\caption{RMSE on the test set. Bold numbers are the smallest in each row.}
\label{tab:metrics3}
\centering
\small
\begin{tblr}{
  width = 0.6\linewidth, colspec = {Q[l,m] Q[c,m] *{4}{X[l,m]}},
  colsep = 4pt, rowsep = 1.2pt,
  column{1} = {leftsep=0pt}, column{Z} = {rightsep=0pt},
  cell{3-Z}{4} = {bg=resultbg},
  hline{1,Z} = {0.8pt}, hline{3} = {0.5pt}, hline{6,9,12,15,18} = {0.3pt},
  hline{2} = {3-6}{0.3pt,lr,endpos},
}
\SetCell[r=2]{l,m} SPDE & \SetCell[r=2]{c,m} Width & \SetCell[c=4]{c} RMSE & & &\\
 & & \mbox{FNO} & \mbox{FNO-CF} & \mbox{NORS} & \mbox{DLR-Net}\\
\SetCell[r=3]{l,m} $\boldsymbol{\Phi}^4_1$ & $8$ & $0.00819$ & $0.000201$ & $\mathbf{0.0000402}$ & $0.0000525$\\
 & $16$ & $0.00586$ & $0.000194$ & $\mathbf{0.0000228}$ & $0.0000236$\\
 & $32$ & $0.00358$ & $0.000141$ & $0.0000267$ & $\mathbf{0.0000211}$\\
\SetCell[r=3]{l,m} {Navier--\\Stokes} & $8$ & $0.00794$ & $0.00401$ & $0.00206$ & $\mathbf{0.00201}$\\
 & $16$ & $0.00528$ & $0.00303$ & $0.00202$ & $\mathbf{0.00198}$\\
 & $32$ & $0.00373$ & $0.00297$ & $0.00199$ & $\mathbf{0.00198}$\\
\SetCell[r=3]{l,m} KPZ & $8$ & $0.00770$ & $0.00208$ & $\mathbf{0.000690}$ & $0.000769$\\
 & $16$ & $0.00550$ & $0.00205$ & $0.000593$ & $\mathbf{0.000504}$\\
 & $32$ & $0.00368$ & $0.00192$ & $\mathbf{0.000507}$ & $0.000517$\\
\SetCell[r=3]{l,m} {$\boldsymbol{\Phi}^4_2$\\$J=32$} & $8$ & $0.0375$ & $\mathbf{0.0174}$ & $0.0221$ & $0.0220$\\
 & $16$ & $0.0326$ & $\mathbf{0.0173}$ & $0.0221$ & $0.0204$\\
 & $32$ & $0.0245$ & $\mathbf{0.0174}$ & $0.0212$ & $0.0203$\\
\SetCell[r=3]{l,m} {$\boldsymbol{\Phi}^4_2$\\$J=64$} & $8$ & $0.525$ & $\mathbf{0.0341}$ & $0.0433$ & $0.0405$\\
 & $16$ & $0.0654$ & $0.0340$ & $0.0416$ & $\mathbf{0.0327}$\\
 & $32$ & $0.0500$ & $0.0340$ & $0.0373$ & $\mathbf{0.0330}$\\
\SetCell[r=3]{l,m} $\boldsymbol{\Phi}^4_3$ & $8$ & $0.483$ & $0.168$ & $0.0684$ & $\mathbf{0.0683}$\\
 & $16$ & $0.350$ & $0.124$ & $\mathbf{0.0684}$ & $\mathbf{0.0684}$\\
 & $32$ & $0.222$ & $0.107$ & $\mathbf{0.0685}$ & $\mathbf{0.0685}$\\
\end{tblr}
\end{table}

\section{Proofs and Evaluation of the Bounds}
\label{app:bound}

\subsection{Proof of the Lower Bound}\label{app:lower_bound}
\begin{proof}[Proof of Proposition~\ref{prop:bound}]
It suffices to consider $w<T$, since the sum in \eqref{eq:bound} is empty for $w\ge T$.
The normalized increments in $(\zeta_j)_j$ are independent standard Gaussian variables.
At each spatial point $x$, the noise component of \eqref{eq:fno_input} is
\begin{equation}\label{eq:app_traj}
\bigl(W^J(t_m,x)-W^J(t_{m-1},x)\bigr)_{m=1}^{T}=\sum_{j}\sqrt{q_j}\,\phi_j(x)\,\Gamma\zeta_j,
\end{equation}
where $\Gamma\in\mathbb{R}^{T\times T}$ is the diagonal matrix with the entries $\Gamma_{mm}=\sqrt{t_m-t_{m-1}}$.
For the lattice noise of the dynamic $\boldsymbol{\Phi}^4_3$ model, $j$ runs over the lattice points and $\sqrt{q_j}\,\phi_j=\varepsilon^{-3/2}\mathbf{1}_{\{j\}}$.
More generally, the proof only requires a representation $W^J(t,x)=\sum_j\phi'_j(x)\beta'_j(t)$ on the grid, where $\phi'_j=(\phi'_j(x))_x$ are real vectors and $\beta'_j$ are independent standard Brownian motions.
Such a representation exists whenever the grid values of $W^J$ form a Brownian motion with covariance matrix $\Sigma$, as in the Navier--Stokes equations.
In this case, we can choose linearly independent vectors satisfying $\sum_j\phi'_j\phi'^\top_j=\Sigma$.

Let $B_1\in\mathbb{R}^{w\times T}$ denote the block of $B$ that acts on the noise increments.
Since the initial condition is fixed in each dataset, the solution is a function of the noise.
The FNO parameters are independent of the noise and hence of the solution, so we condition on them throughout the proof.
By \eqref{eq:lifting} and \eqref{eq:app_traj}, $v_0$ and $\hat u$ then depend on the noise only through $(B_1\Gamma\zeta_j)_j$.

To identify the directions lost in the lifting layer, choose $T-w$ orthonormal vectors in the kernel of $B_1\Gamma$ as the columns of $H\in\mathbb{R}^{T\times(T-w)}$.
This is possible because the kernel has dimension at least $T-w$.
The entries of $(H^\top\zeta_j)_j$ are orthonormal in $L^2$ and jointly Gaussian with $(B_1\Gamma\zeta_{j'})_{j'}$.
Their cross-covariance $\mathbb{E}[B_1\Gamma\zeta_{j'}\,(H^\top\zeta_j)^\top]$ vanishes by independence for $j'\ne j$ and equals $B_1\Gamma H=0$ for $j'=j$.
Thus $(H^\top\zeta_j)_j$ is independent of $\hat u$.

We may assume $\mathbb{E}\|\hat u\|^2<\infty$, since \eqref{eq:bound} is trivial otherwise.
It follows that $\mathbb{E}[\hat u(z)\,H^\top\zeta_j]=0$ at each grid point $z$, so Bessel's inequality gives
\begin{equation}\label{eq:app_bessel}
\mathbb{E}|u(z)-\hat u(z)|^2\ \ge\ \sum_{j}\bigl|\mathbb{E}[u(z)\,H^\top\zeta_j]\bigr|^2=\sum_{j}\bigl|H^\top\mathbb{E}[u(z)\,\zeta_j]\bigr|^2.
\end{equation}
Summing \eqref{eq:app_bessel} over $z$ yields $\mathbb{E}\|u-\hat u\|^2\ge\operatorname{tr}(H^\top\Theta H)$.
Expanding the trace in an orthonormal eigenbasis $(\psi_m)$ of $\Theta$ gives $\operatorname{tr}(H^\top\Theta H)=\sum_{m=1}^{T}\theta_m|H^\top\psi_m|^2$.
Since the weights $|H^\top\psi_m|^2$ lie in $[0,1]$ and sum to $T-w$, the smallest possible weighted sum assigns unit weight to the $T-w$ smallest eigenvalues. Thus
\begin{equation}\label{eq:app_trace}
\operatorname{tr}(H^\top\Theta H)\ \ge\sum_{m=w+1}^{T}\theta_m,
\end{equation}
which proves \eqref{eq:bound}.
Inequality \eqref{eq:app_trace} holds for any symmetric matrix in place of $\Theta$ and any $H$ with orthonormal columns.

To prove strict positivity, choose $x_m$ and $j_m$ for each $m\ge1$ so that $\mathbb{E}[u(t_m,x_m)\,\zeta_{j_m,m}]\neq0$, as in the hypothesis.
Independence of $u(t_m,\cdot)$ from future Brownian increments implies that all entries after the $m$-th entry of $\mathbb{E}[u(t_m,x_m)\,\zeta_{j_m}]$ vanish.
These $T$ vectors therefore form a triangular matrix with nonzero diagonal and are linearly independent.
Since $\Theta$ dominates the sum of their outer products, $\Theta$ is positive definite and $\theta_T>0$.

\emph{The bound on $\mathcal{D}$.}
Suppose the restrictions of $\sqrt{q_j}\,\phi_j$ to the spatial grid are linearly independent.
Then there exist dual functions $\phi^*_j$ on the grid such that $\sum_x\phi^*_j(x)\sqrt{q_{j'}}\,\phi_{j'}(x)$ equals $1$ for $j=j'$ and $0$ otherwise.
By \eqref{eq:app_traj}, we can therefore recover each vector $\zeta_j$ from $V$ as $\zeta_j=\Gamma^{-1}\sum_x\phi^*_j(x)V(x)$.
Let $w<T$, $C\in\mathbb{R}^{w\times T}$ and $\hat u=\mathbb{E}[u\mid CV]$.
As above with $B_1=C$, let the columns of $H$ be orthonormal vectors in the kernel of $C\Gamma$, so that $\mathbb{E}[\hat u(z)\,H^\top\zeta_j]=0$.
Since $\hat u$ is a function of $V$, $\mathbb{E}\|u-\hat u\|^2=\mathcal{E}_0+\mathbb{E}\|\mathbb{E}[u\mid V]-\hat u\|^2$.
Bessel's inequality and $\mathbb{E}[\mathbb{E}[u(z)\mid V]\,\zeta_j]=\mathbb{E}[u(z)\,\zeta_j]$ give
\[
\mathbb{E}\bigl|\mathbb{E}[u(z)\mid V]-\hat u(z)\bigr|^2\ \ge\ \sum_j\bigl|H^\top\mathbb{E}[u(z)\,\zeta_j]\bigr|^2.
\]
Summing over the grid points $z$ with $m\ge1$ and applying \eqref{eq:app_trace} yields $\mathbb{E}\|u-\hat u\|^2\ge\mathcal{E}_0+\sum_{m=w+1}^T\theta_m$.
Taking the infimum over $C$ proves the claim.
\end{proof}
\begin{remark}\label{rem:bound_inputs}
The same argument covers three variants of \eqref{eq:fno_input}.
Using the values $W^J(t_m,x)$ in place of the increments replaces $\Gamma$ by a lower triangular matrix with entries $\Gamma_{mm'}=\sqrt{t_{m'}-t_{m'-1}}$ for $m'\le m$ and $\Gamma_{mm'}=0$ for $m'>m$.
Adding deterministic inputs such as $u_0(x)$ leaves $v_0$ a deterministic function of $(B_1\Gamma\zeta_j)_j$.
Finally, prepending a zero to the increments or including $W^J(t_0,x)=0$ adds a zero row to $\Gamma$ and a column to $B_1$.
The product $B_1\Gamma\in\mathbb{R}^{w\times T}$ still has a kernel of dimension at least $T-w$.
\end{remark}

\paragraph{Nonlinear lifting layer.}
Proposition~\ref{prop:bound} uses that the lifting layer is affine, as in the FNO of \citet{salvi2022neural} and \citet{li2025spdebench}.
It does not cover a nonlinear lifting layer, since $2T$ ReLU or GELU units can use $t_m$ to select the current increment from the trajectory to any accuracy.
In training, however, such a layer hardly reduces the error of FNO.
On the dynamic $\boldsymbol{\Phi}^4_1$ model, where $T=50$, one hidden layer of $128$ GELU units gives the relative $L^2$ errors $0.0438$, $0.0285$ and $0.0193$ at $w=8$, $16$ and $32$, which are at most $11\%$ below those of FNO and $26$ to $41$ times those of FNO-CF in Table~\ref{tab:main}.

\begin{remark}[Formal verification]\label{rem:lean}
We formalized Propositions~\ref{prop:bound} and~\ref{prop:heat}, Theorems~\ref{thm:width} and~\ref{thm:causal} and Corollaries~\ref{cor:computable} and~\ref{cor:rates} in Lean~4 \citep{moura2021lean} with the library Mathlib \citep{mathlib2020lean}.
For Proposition~\ref{prop:bound}, the formalization treats the layers after the lifting layer as an arbitrary measurable function, which includes the Fourier layers.
It covers the additional deterministic inputs in Remark~\ref{rem:bound_inputs}, but not the other two variants there.
For Theorems~\ref{thm:width} and~\ref{thm:causal} and Corollary~\ref{cor:computable}, it uses the Fourier transform over time and space and an affine projection, and does not cover the variants in Remark~\ref{rem:variants}.
Of the two features in Remark~\ref{rem:causal}, it covers the current increment, but not the MFVs of NORS.
The statements are in the folder \texttt{lean} in the supplementary material, with one file for each result, e.g., \texttt{lean/Theorem\_3\_5.lean}.
\end{remark}

\subsection{Proof of Theorem~\ref{thm:width}}
The main step in the upper bound is to approximate the conditional mean given $w'$ linear combinations of the entries of the feature $f$.
We first show how to approximate continuous functions of these combinations using grid averages.
We then implement the approximation with $d+5$ additional channels, using only the zero Fourier mode.

Write $\mathcal{Z}$ for the grid of points $z=(t_m,x)$ with $0\le m\le T$, $\mathcal{Z}_+$ for the subset with $m\ge1$, and $n_x$ for the number of spatial grid points.
For a field $v$ on $\mathcal{Z}$, let $\bar v=|\mathcal{Z}|^{-1}\sum_{z\in\mathcal{Z}}v(z)$ denote its mean.
For a random field $v$, write $\|v\|_2=(\mathbb{E}\|v\|^2)^{1/2}$.

Let $\mathcal{N}_w$ consist of all FNOs \eqref{eq:lifting}--\eqref{eq:projection} of width $w$ with input $a(z)=(f(z),t_m,x)$, the Fourier transform over time and space, arbitrary depth and parameters, and any set of Fourier modes containing the zero mode.
By retaining only this mode, we can realize any real $w\times w$ matrix acting on $\bar v$ through $\mathcal{F}^{-1}(R_\ell\cdot\mathcal{F}v)$.
We use an affine projection $Q$ for the upper bound and discuss the architectures used in our experiments in Remark~\ref{rem:variants}.
Throughout, $\rho$ satisfies the assumptions of Theorem~\ref{thm:width} and has Lipschitz constant $\mathrm{Lip}_\rho$.

\begin{lemma}\label{lem:identity}
For $\delta>0$ let $\iota_\delta(y)=(\rho(y_0+\delta y)-\rho(y_0))/(\delta\rho'(y_0))$.
Then $|\iota_\delta(y)|\le c_\rho|y|$ with $c_\rho=\mathrm{Lip}_\rho/|\rho'(y_0)|\ge1$, and $\iota_\delta(y_\delta)\to y$ whenever $y_\delta\to y$ as $\delta\to0$.
\end{lemma}
\begin{proof}
The bound follows from the Lipschitz property, and $|\rho'(y_0)|\le\mathrm{Lip}_\rho$ gives $c_\rho\ge1$.
Differentiability at $y_0$ gives $\rho(y_0+s)=\rho(y_0)+\rho'(y_0)s+o(s)$ as $s\to0$.
Since $y_\delta$ is bounded, $\iota_\delta(y_\delta)=y_\delta+o(\delta y_\delta)/(\delta\rho'(y_0))\to y$.
\end{proof}

\begin{lemma}\label{lem:bounded}
There is $h_\rho>0$ such that $\tilde\rho(y)=\rho(y)-\rho(y-h_\rho)$ is not constant.
The function $\tilde\rho$ is continuous, bounded by $\mathrm{Lip}_\rho h_\rho$, Lipschitz with constant $2\mathrm{Lip}_\rho$, and not a polynomial.
\end{lemma}
\begin{proof}
Suppose that $\rho(y)-\rho(y-h)$ is constant in $y$ for every $h>0$.
Evaluating at $y=h$ and shifting the argument gives $\rho(y+h)-\rho(y)=\rho(h)-\rho(0)$ for all $y$ and $h>0$.
Taking $y=-h$ yields $\rho(-h)-\rho(0)=\rho(0)-\rho(h)$, so the identity extends to negative $h$.
Thus $y\mapsto\rho(y)-\rho(0)$ is continuous and additive, hence linear. This contradicts the assumption that $\rho$ is nonaffine.
The bounds follow from the Lipschitz property of $\rho$, and no bounded nonconstant function is a polynomial.
\end{proof}
We call a function of the form $y\mapsto\varpi\cdot\tilde\rho(\Pi y)$ a $\tilde\rho$-network, where $\varpi$ is a vector, $\Pi$ is affine, and $\tilde\rho$ acts entrywise.
By Lemma~\ref{lem:bounded} and Theorem~1 of \citet{leshno1993multilayer}, these networks approximate any continuous function on a Euclidean space uniformly on compact sets.

\begin{lemma}\label{lem:dense}
For $Y=(Y(z))_{z\in\mathcal{Z}}\in(\mathbb{R}^{w'})^{\mathcal{Z}}$ and $z=(t_m,x)$ let $\Upsilon(z)=(Y(z),t_m,x)\in\mathbb{R}^{w'+d+1}$.
Let $S^\circ(Y,z)$ be continuous in $Y$ for every $z\in\mathcal{Z}$, let $\mathcal{K}\subset(\mathbb{R}^{w'})^{\mathcal{Z}}$ be compact, and let $\kappa>0$.
Then there are affine maps $\Pi_1$ and $\Pi'_0$, a linear map $\Pi'_1$ and a vector $\varpi$ such that
\[
S(Y,z)=\varpi\cdot\tilde\rho\bigl(\Pi'_1\overline{\tilde\rho(\Pi_1\Upsilon)}+\Pi'_0(t_m,x)\bigr)
\]
satisfies $|S(Y,z)-S^\circ(Y,z)|<\kappa$ for all $Y\in\mathcal{K}$ and $z\in\mathcal{Z}$.
\end{lemma}
\begin{proof}
Since the grid is finite, for each grid point we can choose a continuous function on $\mathbb{R}^{d+1}$ that equals one at that point and zero at all others.
Weighting these functions by the corresponding values $S^\circ(Y,z)$ and summing gives a continuous extension $\tilde S^\circ$ on $(\mathbb{R}^{w'})^{\mathcal{Z}}\times\mathbb{R}^{d+1}$ with $\tilde S^\circ(Y,t_m,x)=S^\circ(Y,z)$.
Approximating $\tilde S^\circ$ on $\mathcal{K}\times\{(t_m,x):z\in\mathcal{Z}\}$ by a $\tilde\rho$-network gives a vector $\varpi$, a linear map $\Pi_0$, and an affine map $\Pi'_0$ such that
\[
\bigl|S^\circ(Y,z)-\varpi\cdot\tilde\rho\bigl(\Pi_0Y+\Pi'_0(t_m,x)\bigr)\bigr|<\kappa/2\qquad(Y\in\mathcal{K},\ z\in\mathcal{Z}).
\]
It remains to express the global linear map $\Pi_0Y=\sum_{z\in\mathcal{Z}}\Pi_{0,z}Y(z)$ in terms of local evaluations and a grid average.
Using the same extension argument, choose a continuous function $F$ on $\mathbb{R}^{w'+d+1}$ with $F(y,t_m,x)=|\mathcal{Z}|\,\Pi_{0,z}y$ at every grid point $z=(t_m,x)$.
The mean of $F(\Upsilon(z))$ over $\mathcal{Z}$ then equals $\Pi_0Y$.

We approximate each component of $F$ by a $\tilde\rho$-network on the compact set of vectors $\Upsilon(z)$ with $Y\in\mathcal{K}$ and $z\in\mathcal{Z}$.
Combining their hidden units in one affine map $\Pi_1$ gives a linear output map $\Pi'_1$ such that $|\Pi_0Y-\Pi'_1\overline{\tilde\rho(\Pi_1\Upsilon)}|<\kappa'$ entrywise for $Y\in\mathcal{K}$.
Taking $\kappa'=\kappa/(4\mathrm{Lip}_\rho(1+\sum_i|\varpi_i|))$ bounds the additional error by $\kappa/2$, as $\tilde\rho$ is $2\mathrm{Lip}_\rho$-Lipschitz.
\end{proof}
For the trajectory, the upper bound also holds if $\mathcal{F}$ acts only on space, where the zero mode gives the spatial mean at each time.
In this case, $Y(z)=CV(x)$ does not depend on $t_m$, so $\Pi_0Y=\sum_x\Pi_{0,x}Y(z)$ with $\Pi_{0,x}=\sum_m\Pi_{0,(t_m,x)}$.
With $F(y,t_m,x)=n_x\Pi_{0,x}y$ at every grid point, the spatial mean of $F(\Upsilon(z))$ at each time still equals $\Pi_0Y$, so Lemma~\ref{lem:dense} remains valid for these $Y$.
The same applies to Lemma~\ref{lem:register} and its proof if $\bar v(z)$ denotes the spatial mean of $v$ at the time of $z$.
In general, this variant does not extend to time-varying features, as the prediction at $t_m$ depends only on $f(t_m,\cdot)$.

\begin{lemma}\label{lem:register}
Fix $C\in\mathbb{R}^{w'\times n_f}$ and let $S$ be as in Lemma~\ref{lem:dense}.
For a $\tilde\rho$-network $\Omega(y)=\varpi'\cdot\tilde\rho(\Pi_3y)$ on $\mathbb{R}$ with $\varpi'\in\mathbb{R}^{n_3}$, define $C_\Omega=\mathrm{Lip}_\rho h_\rho\sum_{i=1}^{n_3}c_\rho^{2(n_3-i)+1}|\varpi'_i|$.
Then $|\Omega|\le C_\Omega$ and there exists a family of FNOs in $\mathcal{N}_{w'+d+5}$ with predictions $\hat u_\delta$, $0<\delta\le1$, satisfying $\hat u_\delta(z)\to\Omega(S(Cf,z))$ as $\delta\to0$ for every input and $z\in\mathcal{Z}$.
The bound $|\hat u_\delta(z)|\le C_\Omega$ holds uniformly over $\delta$, $z$, and all inputs.
These FNOs lift $a(z)$ to $(\Upsilon(z),0,0,0,0)$ with $Y=Cf$, use only the zero Fourier mode, and have an affine projection.
\end{lemma}
\begin{proof}
We use $w'+d+1$ channels to carry $\Upsilon$ through the network, two to compute $\tilde\rho$, and two as accumulators $U_1$ and $U_2$.

\emph{Ideal program.}
Starting from $v^\circ_0=(\Upsilon,0,0,0,0)$, we first describe the ideal states $v^\circ_0,\dots,v^\circ_L$.
Each step copies the carriers and sets the two compute channels to $\rho(y)$ and $\rho(y-h_\rho)$, where the preactivation $y$ is affine in $(v^\circ_\ell(z),\bar v^\circ_\ell)$.
We set $y=0$ when these channels are unused.
Each accumulator either retains its value or receives an affine update in the same variables.
In an update, $\tilde\rho(y)$ denotes the difference between the two compute channels from the preceding step.

Let $n_1$ and $n_2$ denote the lengths of $\Pi_1\Upsilon$ and $\varpi$, respectively.
We evaluate the composition in two stages.
\begin{enumerate}
\item For each $i=1,\dots,n_2$, loop over $k=1,\dots,n_1$.
For each $k$, use one step to set $y=(\Pi_1\Upsilon)_k$ and the next to update $U_1\leftarrow U_1+(\Pi'_1)_{ik}\,\overline{\tilde\rho(y)}$.
After the inner loop, set $y=U_1+(\Pi'_0(t_m,x))_i$ in one step.
In the next, update $U_2\leftarrow U_2+\varpi_i\,\tilde\rho(y)$ and reset $U_1\leftarrow0$.
After all $n_2$ iterations, $U_2(z)=S(Cf,z)$ and $U_1=0$.
\item For each $i=1,\dots,n_3$, use one step to set $y=(\Pi_3U_2)_i$ and the next to update $U_1\leftarrow U_1+\varpi'_i\,\tilde\rho(y)$.
The final value is $U_1(z)=\Omega(S(Cf,z))$.
\end{enumerate}

\emph{Realization.}
To carry a value $y$ through the activation, we encode each carrier and accumulator as $\rho(y_0+\delta y)$.
The next layer reads this value through the affine decoder $y'\mapsto(y'-\rho(y_0))/(\delta\rho'(y_0))$.
The compute channels and the output of the lifting layer require no decoding.
Since the decoder commutes with averaging, each preactivation ($y_0+\delta y$ for an encoded channel and $y$ or $y-h_\rho$ for a compute channel) is affine in $(v_\ell(z),\bar v_\ell)$.
We can therefore write it as $A_\ell v_\ell(z)+\mathcal{F}^{-1}(R_\ell\cdot\mathcal{F}v_\ell)(z)$ with $R_\ell$ supported on the zero mode.
The projection $Q$ decodes $U_1$.
In the decoded states, each carrier or accumulator update replaces the ideal value $y$ by $\iota_\delta(y)$.

\emph{Convergence.}
By Lemma~\ref{lem:identity}, $\iota_\delta(y_\delta)\to y$ whenever $y_\delta\to y$.
Since the updates and $\rho$ are continuous, induction over the steps shows that the decoded states converge to the ideal states for every input as $\delta\to0$.

\emph{Bound.}
At the start of the second stage, the decoded $U_1$ equals $\iota_\delta(0)=0$.
The $i$-th pair of steps maps it to $\iota_\delta\bigl(\iota_\delta(U_1)+\varpi'_i(\rho(y)-\rho(y-h_\rho))\bigr)$.
Applying $|\iota_\delta(y)|\le c_\rho|y|$ and $|\rho(y)-\rho(y-h_\rho)|\le\mathrm{Lip}_\rho h_\rho$ at each iteration bounds the final output by $|\hat u_\delta|\le C_\Omega$.
Since $c_\rho\ge1$, we also have $|\Omega|\le\mathrm{Lip}_\rho h_\rho\sum_i|\varpi'_i|\le C_\Omega$.
\end{proof}

\begin{proof}[Proof of Theorem~\ref{thm:width}]
\emph{Lower bound.}
Write the lifting layer as $v_0(z)=B_1f(z)+B_2(t_m,x)+b$, where $B_1\in\mathbb{R}^{w\times n_f}$ and $B_2$ are the two blocks of $B$.
Conditioning on the parameters as in Proposition~\ref{prop:bound} makes the prediction $\hat u$ of any FNO in $\mathcal{N}_w$ a deterministic function of $B_1f$.
We may assume $\mathbb{E}\|\hat u\|^2<\infty$.
Optimality of the conditional mean then gives $\mathbb{E}\|u-\hat u\|^2\ge\mathbb{E}\|u-\mathbb{E}[u\mid B_1f]\|^2\ge\mathcal{E}_0+\mathcal{D}_f(w)$.

\emph{Monotonicity.}
We can increase the width from $w$ to $w+1$ without changing the prediction by adding a channel with a zero row in the lifting layer and zero weights into the other channels and $Q$.
Thus $\mathcal{E}^*_f(w)$ is nonincreasing.
The same holds for $\mathcal{D}_f(w)$ because appending a zero row to $C$ leaves $\mathbb{E}[u\mid Cf]$ unchanged.
Since $Cf$ is a function of $V$,
\[
\mathbb{E}\bigl\|u-\mathbb{E}[u\mid Cf]\bigr\|^2=\mathcal{E}_0+\mathbb{E}\bigl\|\mathbb{E}[u\mid V]-\mathbb{E}[u\mid Cf]\bigr\|^2.
\]
Hence $\mathcal{D}_f(w)\ge0$, and \eqref{eq:lossless} holds if and only if $\mathbb{E}[u\mid Cf]=\mathbb{E}[u\mid V]$ almost surely at the grid points in $\mathcal{Z}_+$.
For the trajectory, $\mathcal{D}(w)=0$ for $w\ge T$ by choosing $C$ so that $CV(x)=(V(x),0,\dots,0)$.

\emph{Upper bound.}
For $w\ge d+5$, set $w'=w-d-5$ and fix $C\in\mathbb{R}^{w'\times n_f}$.
Write $Y=Cf$ and choose a measurable version $u_Y(z)=\mathbb{E}[u(z)\mid Y]$, which satisfies $\|u_Y\|_2<\infty$.
We approximate $u_Y$ in five steps for an arbitrary $\kappa\in(0,1]$.
\begin{enumerate}
\item By density of compactly supported continuous functions in $L^2$ of the law of $Y$, choose such functions $S^\circ(\cdot,z)$ for $z\in\mathcal{Z}_+$ so that $\|u_Y-S^\circ(Y,\cdot)\|_2<\kappa$.
Set $S^\circ(\cdot,z)=0$ at the remaining grid points and let $S^\circ_\infty=\max_z\sup_Y|S^\circ(Y,z)|$.
\item Choose a $\tilde\rho$-network $\Omega$ on $\mathbb{R}$ with $|\Omega(y)-y|<\kappa$ for $|y|\le S^\circ_\infty+1$.
Lemma~\ref{lem:register} gives the global bound $|\Omega|\le C_\Omega$.
\item Choose a compact set $\mathcal{K}$ with $|\mathcal{Z}_+|(S^\circ_\infty+C_\Omega)^2\,\mathbb{P}(Y\notin\mathcal{K})<\kappa^2$.
\item Lemma~\ref{lem:dense} gives $S$ with $|S(Y,z)-S^\circ(Y,z)|<\kappa$ for $Y\in\mathcal{K}$.
There, $|S|\le S^\circ_\infty+1$ and hence $|\Omega(S)-S^\circ|\le|\Omega(S)-S|+|S-S^\circ|<2\kappa$, while $|\Omega(S)-S^\circ|\le C_\Omega+S^\circ_\infty$ for $Y\notin\mathcal{K}$.
Hence $\|\Omega(S(Y,\cdot))-S^\circ(Y,\cdot)\|_2\le2\kappa|\mathcal{Z}_+|^{1/2}+\kappa$.
\item Lemma~\ref{lem:register} gives FNOs in $\mathcal{N}_w$ with predictions $\hat u_\delta\to\Omega(S(Y,\cdot))$, both bounded by $C_\Omega$, so $\|\hat u_\delta-\Omega(S(Y,\cdot))\|_2\to0$ by dominated convergence.
\end{enumerate}
Since $\hat u_\delta$ is a function of $Y$, orthogonality gives $\mathbb{E}\|u-\hat u_\delta\|^2=\mathbb{E}\|u-u_Y\|^2+\|u_Y-\hat u_\delta\|_2^2$.
By steps 1, 4, and 5, the last term is at most $(\kappa(2+2|\mathcal{Z}_+|^{1/2})+o(1))^2$ as $\delta\to0$.
Letting $\kappa$ tend to zero yields $\mathcal{E}^*_f(w)\le\mathbb{E}\|u-\mathbb{E}[u\mid Cf]\|^2$ for every $C$.
Taking the infimum over $C$ gives $\mathcal{E}^*_f(w)\le\mathcal{E}_0+\mathcal{D}_f(w-d-5)$.
If the compression to $Cf$ is lossless for some $C\in\mathbb{R}^{(w-d-5)\times n_f}$, then $\mathcal{D}_f(w-d-5)=0$ and both bounds reduce to $\mathcal{E}_0$.
For the trajectory and $w\ge T+d+5$, the matrix $C$ with $CV(x)=(V(x),0,\dots,0)$ has this property.
\end{proof}

\begin{remark}\label{rem:modes}
The condition on the modes in Proposition~\ref{prop:bound} can be met without changing $u$, $V$ or $\Theta$ whenever the numerical scheme uses the noise only through its values at the spatial grid points.
Let $J'$ be the number of modes of $W^J$, and let the columns of $O\in\mathbb{R}^{J'\times r}$ be an orthonormal basis of the span of the vectors $(\sqrt{q_j}\,\phi_j(x))_j\in\mathbb{R}^{J'}$ over the spatial grid points $x$.
Then $W^J(t,x)=\sum_{i=1}^r\tilde\phi_i(x)\tilde\beta_i(t)$ at these points, with $\tilde\phi_i(x)=\sum_jO_{ji}\sqrt{q_j}\,\phi_j(x)$ and $\tilde\beta_i=\sum_jO_{ji}\beta_j$.
The $\tilde\beta_i$ are independent standard Brownian motions, and the restrictions of the $\tilde\phi_i$ are linearly independent.
This change of basis preserves the grid values of $W^J$ and hence both $u$ and $V$.
To see why it also preserves $\Theta$, complete $O$ to an orthogonal matrix by adjoining the columns of $O'$.
The Brownian motions $\sum_jO'_{ji}\beta_j$ are independent of $(\tilde\beta_i)_i$ and hence of $u$.
Thus for every $z$ and $m$, the vector $(\mathbb{E}[u(z)\,\zeta_{j,m}])_j\in\mathbb{R}^{J'}$ lies in the column space of $O$, so both representations give the same $\Theta$.

Two examples illustrate why the grid matters.
For the dynamic $\boldsymbol{\Phi}^4_1$ model, the mode $\sqrt2\sin(2\pi\cdot64x)$ vanishes at all $128$ grid points.
For the dynamic $\boldsymbol{\Phi}^4_2$ model with $J=32$, we evaluate the noise at $(k_1/31,k_2/31)$ with $k_1,k_2\in\{0,\dots,31\}$ (Appendix~\ref{app:simulation}).
Every mode takes the same value at $k_i=0$ and $k_i=31$.
On the $31$ distinct points $k/31$ with $0\le k\le30$, the first $31$ functions form a real Fourier basis, while $\phi_{31}=\sqrt2\cos(2\pi\cdot16x)$ coincides with $\sqrt2\cos(2\pi\cdot15x)$.
Consequently, the $1024$ modes span a space of dimension $31^2=961$ on the $32\times32$ grid.
For the KPZ equation and the lattice noise of the dynamic $\boldsymbol{\Phi}^4_3$ model, the restricted modes are already linearly independent.
\end{remark}

\begin{remark}\label{rem:variants}
Theorem~\ref{thm:width} extends to three variants used in our experiments.
\begin{enumerate}
\item \emph{Pointwise projection.}
We omit the activation in the last Fourier layer and use a pointwise network $Q$ with one hidden layer and activation $\rho$.
The lower bound holds for any $Q$.
For the upper bound, append a layer that copies the state from Lemma~\ref{lem:register} without applying an activation.
Given the decoded value $y$ of $U_1$, one hidden unit of $Q$ computes $\rho(y_0+\delta y)$ and the output layer decodes it.
The prediction $\iota_\delta(y)$ converges to $\Omega(S(Cf,z))$, with uniform bound $c_\rho C_\Omega$.
\item \emph{Zero padding.}
If the lifted field is extended by zeros to a larger grid $\mathcal{Z}'\supset\mathcal{Z}$ before the Fourier layers and restricted to $\mathcal{Z}$ before $Q$, the zero mode is the mean over $\mathcal{Z}'$.
In the construction, the decoded carriers at the added points stay exactly zero, since $\iota_\delta(0)=0$.
We read the means of the compute channels only after steps in which $y$ is an entry of $\Pi_1\Upsilon$.
At those steps, the compute channels take constant values at the added points.
Thus the mean of $\tilde\rho(y)$ over $\mathcal{Z}'$ equals $|\mathcal{Z}|/|\mathcal{Z}'|$ times its mean over $\mathcal{Z}$ plus a constant.
To recover $S$, multiply $(\Pi'_1)_{ik}$ by $|\mathcal{Z}'|/|\mathcal{Z}|$ and subtract the resulting constant from $\Pi'_0$.
The second stage acts pointwise and requires no adjustment.
\item \emph{Other inputs.}
For the trajectory, as in Remark~\ref{rem:bound_inputs}, we can replace $V(x)$ by $\sum_j\sqrt{q_j}\,\phi_j(x)\,\Gamma'\zeta_j$ for any matrix $\Gamma'$ of rank $T$ and include additional deterministic entries such as $u_0(x)$.
The two representations of the noise are related by a linear map with a left inverse, so $\mathcal{E}_0$ and $\mathcal{D}$ remain unchanged.
The lifting layer in Lemma~\ref{lem:register} ignores the deterministic entries, and a left inverse of $\Gamma'$ replaces $\Gamma^{-1}$ in the proofs.
For every feature $f$, the input may contain further deterministic entries in the same way, and $(t_m,x)$ may be replaced by deterministic entries of which $d+1$ linear combinations together take distinct values at distinct grid points.
For the dynamic $\boldsymbol{\Phi}^4_3$ model, these entries are $t_m/t_T$ and the sine and cosine of $\pi(x_i+1)$ for $i=1,2,3$, and for each $i$, a linear combination of the two with generic coefficients takes distinct values on the lattice.
\end{enumerate}
These variants can be combined because they affect separate parts of the construction. The first changes the last layer and $Q$, the second changes $\Pi'_1$ and $\Pi'_0$, and the third changes the lifting layer and $\Gamma$.
\end{remark}

\subsection{Proof of Theorem~\ref{thm:causal}}
\label{app:causal}
\begin{proof}
Let $m\ge1$, and suppose that $V_1,\dots,V_{m-1}$ are functions of the channel $Cf=(Cf(z))_z$.
By assumption, $V_m$ is a function of $Cf(t_m,\cdot)$ and $V_1,\dots,V_{m-1}$, so it is also a function of $Cf$.
By induction over $m$, $V$ is a function of $Cf$.
Since $Cf$ is a function of $V$, conditioning on $Cf$ is the same as conditioning on $V$, so $\mathbb{E}[u\mid Cf]=\mathbb{E}[u\mid V]$ and \eqref{eq:lossless} holds.
For $w\ge1$, adding $w-1$ zero rows to $C$ does not change $\mathbb{E}[u\mid Cf]$, so this compression to $w$ channels is also lossless and $\mathcal{D}_f(w)=0$.
For $w\ge d+6$, the same holds with $w-d-5\ge1$ rows, and Theorem~\ref{thm:width} gives $\mathcal{E}^*_f(w)=\mathcal{E}_0$.
\end{proof}
The proof uses only the condition on $V_m$.
It therefore also covers features that satisfy this condition without being causal, such as the pair of the current increment and the trajectory.

\begin{remark}\label{rem:causal}
The condition of Theorem~\ref{thm:causal} holds for the following features.
\begin{enumerate}
\item The current increment, $f(t_m,\cdot)=V_m$ for $m\ge1$ and $f(t_0,\cdot)=0$, with $C=1$.
\item The MFVs of NORS.
Since $u_0$ is deterministic in all our data sets, the MFVs are functions of $V$.
Let $C$ select $\Psi$, let $\Psi_m$ be the value of $\Psi$ on the spatial grid at time $t_m$, and let $\mathcal{L}_\varepsilon$ be the finite difference matrix that NORS uses for $\mathcal{L}$ on this grid.
With $\Delta_m=t_m-t_{m-1}$, $\Psi_0=0$ and the noise scaled by $\sigma$ as in Section~\ref{sec:mfv}, NORS computes
\[
\Psi_m=(I-\Delta_m\mathcal{L}_\varepsilon)^{-1}(\Psi_{m-1}+\sigma V_m)
\]
for the one- and three-dimensional SPDEs and $\Psi_m=(I+\Delta_m\mathcal{L}_\varepsilon)\Psi_{m-1}+\sigma V_m$ for the two-dimensional SPDEs.
In two dimensions, NORS uses the nine-point Laplacian with the weights $-3$ at the center, $1/2$ at the four nearest points and $1/4$ at the four diagonal points, divided by $\varepsilon^2$.
For the dynamic $\boldsymbol{\Phi}^4_2$ model with $\Delta_m=5\cdot10^{-4}$ and $\varepsilon=1/31$, the eigenvalues of $I+\Delta_m\mathcal{L}_\varepsilon$ lie between $-0.922$ and $1$, so this step is stable.
By induction, $\Psi_{m-1}$ is a function of $V_1,\dots,V_{m-1}$.
Solving for $V_m$ gives $\sigma V_m=(I-\Delta_m\mathcal{L}_\varepsilon)\Psi_m-\Psi_{m-1}$ in the first case and $\sigma V_m=\Psi_m-(I+\Delta_m\mathcal{L}_\varepsilon)\Psi_{m-1}$ in the second.
\end{enumerate}
\end{remark}

\subsection{Evaluation of the Bounds}
When the solution depends linearly on the noise, we can compute $\Theta$ in \eqref{eq:theta} explicitly.
For nonlinear equations, we choose a centered Gaussian field $\eta$ on the grid that depends linearly on the noise and define the remainder $\omega=u-\mathbb{E}u-\eta$.
Write $\Theta_\eta$ for \eqref{eq:theta} with $u$ replaced by $\eta$ and $\theta^\eta_1\ge\dots\ge\theta^\eta_T$ for its eigenvalues.
Define the eigenvalue tail $\theta^\eta_{>w}=\sum_{m=w+1}^{T}\theta^\eta_m$ and the error $\mathcal{E}^\eta_0=\mathbb{E}\|\eta-\mathbb{E}[\eta\mid V]\|^2$.
\begin{corollary}\label{cor:computable}
Under the assumptions of Theorem~\ref{thm:width}, let the restrictions of the functions $\sqrt{q_j}\,\phi_j$ to the spatial grid be linearly independent.
Then
\begin{align}
\mathcal{E}^*(w)&\ge\Bigl(\bigl(\mathcal{E}^\eta_0+\theta^\eta_{>w}\bigr)^{1/2}-\bigl(\mathbb{E}\|\omega\|^2\bigr)^{1/2}\Bigr)_+^2,\label{eq:app_estimate}\\
\mathcal{E}^*(w)&\le\Bigl(\bigl(\mathcal{E}^\eta_0+\theta^\eta_{>w-d-5}\bigr)^{1/2}+\bigl(\mathbb{E}\|\omega\|^2\bigr)^{1/2}\Bigr)^2,\label{eq:app_upper}
\end{align}
where $(\cdot)_+$ is the positive part and \eqref{eq:app_upper} requires $w\ge d+5$.
The inequality \eqref{eq:app_estimate} also holds with $\mathcal{E}^*(w)$ replaced by the error $\mathbb{E}\|u-\hat u\|^2$ of every FNO of width $w$ with the input \eqref{eq:fno_input} and with parameters independent of the noise.
If $\omega=0$, then $\mathcal{D}(w)=\theta^\eta_{>w}$ for every $w$.
\end{corollary}
\begin{proof}
Let $v$ be a square-integrable random field on the grid. For any $H$ with $T$ rows and orthonormal columns, define
\[
\|\mathcal{P}(v)\|^2=\mathbb{E}\bigl\|v-\mathbb{E}[v\mid V]\bigr\|^2+\sum_{z\in\mathcal{Z}_+}\sum_j\bigl|H^\top\mathbb{E}[v(z)\,\zeta_j]\bigr|^2,
\]
the squared norm of a vector $\mathcal{P}(v)$ that depends linearly on $v$ and vanishes for deterministic $v$.

\emph{Lower bound.}
Condition on the parameters of an FNO of width $w$ with the input \eqref{eq:fno_input} as in the proof of Proposition~\ref{prop:bound}, and denote its prediction by $\hat u$.
For $w<T$, choose $T-w$ orthonormal vectors in the kernel of $B_1\Gamma$ as the columns of $H$. For $w\ge T$, take $H$ to have no columns.
The proof of the bound on $\mathcal{D}$ in Proposition~\ref{prop:bound}, with $\hat u$ in place of $\mathbb{E}[u\mid CV]$, gives $\mathbb{E}\|u-\hat u\|^2\ge\|\mathcal{P}(u)\|^2$.
By Bessel's inequality, $\sum_j|H^\top\mathbb{E}[\omega(z)\,\zeta_j]|^2=\sum_j|H^\top\mathbb{E}[\mathbb{E}[\omega(z)\mid V]\,\zeta_j]|^2\le\mathbb{E}|\mathbb{E}[\omega(z)\mid V]|^2$, so $\|\mathcal{P}(\omega)\|^2\le\mathbb{E}\|\omega\|^2$.
By \eqref{eq:app_trace}, $\|\mathcal{P}(\eta)\|^2=\mathcal{E}^\eta_0+\operatorname{tr}(H^\top\Theta_\eta H)\ge\mathcal{E}^\eta_0+\theta^\eta_{>w}$.
The triangle inequality $\|\mathcal{P}(u)\|\ge\|\mathcal{P}(\eta)\|-\|\mathcal{P}(\omega)\|$ gives~\eqref{eq:app_estimate}.

\emph{Upper bound.}
Set $w'=\min(w-d-5,T)$, so $\theta^\eta_{>w'}=\theta^\eta_{>w-d-5}$.
By Theorem~\ref{thm:width} and the monotonicity of $\mathcal{D}$, we have $\mathcal{E}^*(w)\le\mathcal{E}_0+\mathcal{D}(w')$.
Let the rows of $O_\eta\in\mathbb{R}^{w'\times T}$ be orthonormal eigenvectors of $\Theta_\eta$ for $\theta^\eta_1,\dots,\theta^\eta_{w'}$, and let $C=O_\eta\Gamma^{-1}$.
By \eqref{eq:app_traj}, $CV(x)=\sum_j\sqrt{q_j}\,\phi_j(x)\,O_\eta\zeta_j$, and the functions $\phi^*_j$ of the proof of Proposition~\ref{prop:bound} give $O_\eta\zeta_j=\sum_x\phi^*_j(x)\,CV(x)$.
The vectors $O_\eta\zeta_j$ are independent standard Gaussian vectors, and $\eta$ is jointly Gaussian with them, so $\hat\eta=\mathbb{E}[\eta\mid CV]=\sum_j\mathbb{E}[\eta\,\zeta_j^\top]\,O_\eta^\top O_\eta\zeta_j$ and
\[
\mathbb{E}\|\eta-\hat\eta\|^2=\mathbb{E}\|\eta\|^2-\operatorname{tr}(O_\eta\Theta_\eta O_\eta^\top)=\mathcal{E}^\eta_0+\theta^\eta_{>w'}.
\]
The second identity uses $\mathbb{E}\|\mathbb{E}[\eta\mid V]\|^2=\operatorname{tr}\Theta_\eta$, which holds because $\mathbb{E}[\eta\mid V]=\sum_j\mathbb{E}[\eta\,\zeta_j^\top]\,\zeta_j$.
Hence $\mathcal{E}^*(w)\le\mathbb{E}\|u-\mathbb{E}[u\mid CV]\|^2\le\mathbb{E}\|u-\mathbb{E}u-\hat\eta\|^2$, and the triangle inequality with $u-\mathbb{E}u-\hat\eta=(\eta-\hat\eta)+\omega$ gives \eqref{eq:app_upper}.

When $\omega=0$, we have $\Theta=\Theta_\eta$ and $\mathcal{E}_0=\mathcal{E}^\eta_0$.
Proposition~\ref{prop:bound} then gives $\mathcal{D}(w)\ge\theta^\eta_{>w}$, and the same eigenvector construction with $w$ in place of $w'$ gives the reverse inequality for $w\le T$.
Both sides vanish for $w\ge T$.
\end{proof}
\paragraph{Numerical evaluation.}
The choice of $\eta$ depends on the equation.
For the dynamic $\boldsymbol{\Phi}^4_1$ model, we differentiate the solution of \eqref{eq:app_scheme} with respect to $\sigma$ at $\sigma=0$ and multiply the result by $\sigma$.
For the dynamic $\boldsymbol{\Phi}^4_2$ model, we take $\eta$ to be the numerical solution $X$ of \eqref{eq:app_X}.
For KPZ and the dynamic $\boldsymbol{\Phi}^4_3$ model, we set the initial condition to zero and retain only the Laplacian and the noise in the scheme. After reducing the modes to a linearly independent set as in Remark~\ref{rem:modes}, we compute $\Theta_\eta$ and $\mathcal{E}^\eta_0=\mathbb{E}\|\eta\|^2-\operatorname{tr}\Theta_\eta$ exactly from the scheme.
For KPZ and $\boldsymbol{\Phi}^4_1$, the input contains every noise increment, so $\mathcal{E}^\eta_0=0$.
For $\boldsymbol{\Phi}^4_2$ and $\boldsymbol{\Phi}^4_3$, the input aggregates increments over five time steps and $\mathcal{E}^\eta_0$ is positive.

We estimate $\mathbb{E}\|\omega\|^2$ and $\mathbb{E}\|u\|^2$ by test-set averages, using the mean of $u-\eta$ over all samples to estimate $\mathbb{E}u$.
For $\boldsymbol{\Phi}^4_3$, we use the exact value $\mathbb{E}u=0$ because $u_0=0$ and the scheme \eqref{eq:app_phi43_scheme} is odd under a joint sign change of $u$ and the noise.
We note that the lower bound \eqref{eq:app_estimate} is zero for the schemes of $\boldsymbol{\Phi}^4_1$, $\boldsymbol{\Phi}^4_2$ and $\boldsymbol{\Phi}^4_3$, since their explicit cubic terms let events of negligible probability dominate $\mathbb{E}\|\omega\|^2$ \citep{hutzenthaler2011strong}.
Therefore, we evaluate the bounds for the schemes obtained by clipping the arguments of the nonlinear terms to $[-R,R]$, with $R$ so large that the clipping changes neither the simulated paths nor $\eta$.
Table~\ref{tab:bound} compares the bounds obtained by substituting these estimates into \eqref{eq:app_estimate} and \eqref{eq:app_upper} with the test MSE of the FNO in Section~\ref{sec:fno_exp}.

\subsection{Irreversible Error for the Stochastic Heat Equation with Additive Noise}
For the stochastic heat equation with additive noise, $\partial_tu-\partial_x^2u=\sigma\,\xi^J$, we can quantify how each spatial mode contributes to the irreversible error $\mathcal{D}(w)$ as the width varies.
Removing the reaction term from \eqref{eq:app_scheme} and setting $\eta(0)=0$ gives $\eta(t+\Delta t)=\eta(t)+\Delta t\,\Delta_\varepsilon\eta(t+\Delta t)+\sigma\,\Delta W^J(t)$ at times $t_m=m\Delta t$.
Assume that the restrictions of $\phi_j$ to the spatial grid are eigenvectors of $\Delta_\varepsilon$ with eigenvalues $-\mu_j\le0$, as for the real Fourier basis on a uniform periodic grid.
With $\vartheta_j=1/(1+\mu_j\Delta t)$, define
\begin{align*}
\varsigma_m(\vartheta)&=(1-\vartheta)^2+4\vartheta\sin^2\frac{m\pi}{2T+2},\\
\mathcal{H}(w)&=\sigma^2\Delta t\sum_jq_j\sum_x\phi_j(x)^2\,\vartheta_j^2\sum_{m=w+1}^{T}\frac{1}{\varsigma_m(\vartheta_j)}.
\end{align*}
\begin{proposition}\label{prop:heat}
For $0\le w\le T$, $\mathcal{H}(w)\le\theta^\eta_{>w}\le3\mathcal{H}(w)$, and $\mathcal{E}^\eta_0=0$.
\end{proposition}
For any deterministic initial condition, the same scheme gives $u-\mathbb{E}u=\eta$.
If the restrictions of $\sqrt{q_j}\,\phi_j$ to the spatial grid are linearly independent, applying Corollary~\ref{cor:computable} with $\omega=0$ and Theorem~\ref{thm:width} yields $\mathcal{E}_0=0$ and
\[
\mathcal{H}(w)\le\mathcal{D}(w)\le3\mathcal{H}(w)\quad\text{and}\quad\mathcal{H}(w)\le\mathcal{E}^*(w)\le3\mathcal{H}(w-d-5),
\]
where the last inequality requires $w\ge d+5$ and $\mathcal{H}(w)=0$ for $w\ge T$.
\begin{corollary}\label{cor:rates}
Let $\mathcal{H}_j(w)=\vartheta_j^2\sum_{m=w+1}^{T}\varsigma_m(\vartheta_j)^{-1}$ be the factor of mode $j$ in $\mathcal{H}(w)$, and let $0\le w<T$.
If $1-\vartheta_j\le2\sqrt{\vartheta_j}\sin\frac{(w+1)\pi}{2T+2}$, then
\begin{align*}
\mathcal{H}_j(w)&\ge\frac{\vartheta_j}{2\pi^2}(T+1)^2\Bigl(\frac{1}{w+1}-\frac{1}{T+1}\Bigr),\\
\mathcal{H}_j(w)&\le\frac{\vartheta_j}{4}(T+1)^2\Bigl(\frac{1}{w}-\frac{1}{T}\Bigr),
\end{align*}
where the second inequality requires $w\ge1$.
If $\mu_j\Delta t\ge2+2\sqrt2$, then
\[
\frac{\vartheta_j^2(T-w)}{2(1-\vartheta_j)^2}\le\mathcal{H}_j(w)\le\frac{\vartheta_j^2(T-w)}{(1-\vartheta_j)^2}.
\]
\end{corollary}
The two regimes differ in how the error decreases with width.
For slowly decaying modes satisfying the first condition, the contribution scales as $1/w-1/T$ for $w\ge1$, or approximately $1/w$ when $w\ll T$.
The spatial mean ($\mu_0=0$, $\vartheta_0=1$) satisfies this condition for every $w<T$.
For rapidly decaying modes satisfying the second condition, the contribution scales linearly with $T-w$.
\begin{proof}[Proof of Proposition~\ref{prop:heat}]
The field $\eta$ is a linear function of $V$, so $\mathcal{E}^\eta_0=0$.
Let $\eta_j(t_0)=0$ and $\eta_j(t_m)=\vartheta_j\bigl(\eta_j(t_{m-1})+\sigma\sqrt{q_j\Delta t}\,\zeta_{j,m}\bigr)$.
Since $\Delta_\varepsilon\phi_j=-\mu_j\phi_j$ on the grid, $\sum_j\eta_j\phi_j$ obeys the same recursion and initial condition as $\eta$.
Solving the scalar recursion shows that $\mathbb{E}[\eta(t_m,x)\,\zeta_j]$ equals $\sigma\sqrt{q_j\Delta t}\,\phi_j(x)$ times the transpose of the $m$-th row of $\vartheta_j(I-\vartheta_jS_-)^{-1}$, where $S_-$ is the lower shift matrix.
Substitution into \eqref{eq:theta} gives
\[
\Theta_\eta=\sigma^2\Delta t\sum_jq_j\sum_x\phi_j(x)^2\,\vartheta_j^2\,\mathcal{T}_{\vartheta_j}^{-1},
\]
where $\mathcal{T}_\vartheta=(I-\vartheta S_-)(I-\vartheta S_-)^\top$ is tridiagonal with diagonal $(1,1+\vartheta^2,\dots,1+\vartheta^2)$ and off-diagonal entries $-\vartheta$.
Replacing the first diagonal entry by $1+\vartheta^2$ gives the Toeplitz matrix $\mathcal{T}^0_\vartheta$ with eigenvalues $\varsigma_m(\vartheta)$ for $m=1,\dots,T$.
Crucially, the corresponding eigenvectors $s_m$ with entries $s_m(i)=\sqrt{2/(T+1)}\sin(im\pi/(T+1))$ are independent of $\vartheta$.

\emph{Lower bound.}
Since $\mathcal{T}_\vartheta=\mathcal{T}^0_\vartheta-\vartheta^2e_1e_1^\top$ with the first unit vector $e_1$, the $m$-th smallest eigenvalue of $\mathcal{T}_\vartheta$ is at most $\varsigma_m(\vartheta)$, so the $m$-th largest eigenvalue of $\vartheta^2\mathcal{T}_\vartheta^{-1}$ is at least $\vartheta^2/\varsigma_m(\vartheta)$.
The sum of the $T-w$ smallest eigenvalues is superadditive over sums of symmetric matrices by Ky Fan's principle, so $\theta^\eta_{>w}\ge\mathcal{H}(w)$.

\emph{Upper bound.}
By Ky Fan's principle, $\theta^\eta_{>w}\le\sum_{m=w+1}^{T}s_m^\top\Theta_\eta s_m$.
The Sherman--Morrison formula gives $s_m^\top\mathcal{T}_\vartheta^{-1}s_m=\varsigma_m^{-1}+\vartheta^2s_m(1)^2\varsigma_m^{-2}\det\mathcal{T}^0_\vartheta/\det\mathcal{T}_\vartheta$, where $\varsigma_m=\varsigma_m(\vartheta)$, $\det\mathcal{T}_\vartheta=1$ and $\det\mathcal{T}^0_\vartheta=\sum_{i=0}^{T}\vartheta^{2i}\le T+1$.
With $y_m=m\pi/(2T+2)$, we have $s_m(1)^2=8\sin^2y_m\cos^2y_m/(T+1)$ and $\varsigma_m\ge4\vartheta\sin^2y_m$, so the second term is at most $2\vartheta\cos^2y_m\,\varsigma_m^{-1}\le2\varsigma_m^{-1}$.
Hence $s_m^\top\vartheta^2\mathcal{T}_\vartheta^{-1}s_m\le3\vartheta^2\varsigma_m^{-1}$ and $\theta^\eta_{>w}\le3\mathcal{H}(w)$.
\end{proof}
\begin{proof}[Proof of Corollary~\ref{cor:rates}]
Set $y_m=m\pi/(2T+2)\in(0,\pi/2]$.
The inequalities $2y/\pi\le\sin y\le y$ on this interval give $4(T+1)^2/(\pi^2m^2)\le\sin^{-2}y_m\le(T+1)^2/m^2$.
Integral comparison yields $1/(w+1)-1/(T+1)\le\sum_{m=w+1}^{T}m^{-2}\le1/w-1/T$, where the upper bound requires $w\ge1$.
By definition, $\varsigma_m(\vartheta)\ge4\vartheta\sin^2y_m$.
Under the first condition, $(1-\vartheta_j)^2\le4\vartheta_j\sin^2y_m$ for $m\ge w+1$, so $\varsigma_m(\vartheta_j)\le8\vartheta_j\sin^2y_m$ and $\frac{\vartheta_j}{8}\sum_{m>w}\sin^{-2}y_m\le\mathcal{H}_j(w)\le\frac{\vartheta_j}{4}\sum_{m>w}\sin^{-2}y_m$.
Under the second condition, $(1-\vartheta_j)^2\ge4\vartheta_j$, so $(1-\vartheta_j)^2\le\varsigma_m(\vartheta_j)\le(1-\vartheta_j)^2+4\vartheta_j\le2(1-\vartheta_j)^2$.
\end{proof}

\clearpage
\section{MFV Stability and Prediction Errors across Noise Truncations}
\label{app:noise_truncation}

We measure how much the renormalization of Section~\ref{sec:renorm_alg} reduces the change in individual MFVs as the noise truncation $J$ doubles. For the reaction--diffusion and KPZ equations, we also ask whether a model trained at one truncation then predicts the solution more accurately at another.

\subsection{Stability of Individual MFVs}
\label{app:mfv_stability}

We couple the noises at $J$ and $2J$ by reusing the Brownian increments of all shared Fourier modes. For each raw, centered or BPHZ feature $F$ (Section~\ref{sec:renorm_alg}), we estimate $\|F^{2J}-F^J\|_2$ by summing squared differences over spatial sites and times $t>0$, averaging over paths and taking the square root.

Tables~\ref{tab:mfv_stability} and~\ref{tab:rd_ito} use the grids and noise strengths in Appendix~\ref{app:simulation}, with $1{,}024$, $256$ and $128$ paths in one, two and three dimensions, respectively. For $\boldsymbol{\Phi}^4_3$, we evaluate products on the $17^3$ and $33^3$ lattices before projecting both outputs onto modes $|k_i|\le4$ on a common $9^3$ grid. We estimate 95\% confidence intervals (CIs) for the ratios using $4{,}000$ paired bootstrap resamples of whole paths.

\begin{table}[!ht]
\caption{$L^2$ change in each MFV as $J$ doubles. The trees use the conventions of Table~\ref{tab:tree_rules}. The smallest change in each row is in bold. Ratios above one favor BPHZ. A dash marks identical features, for which the ratio is one in every bootstrap resample.}
\label{tab:mfv_stability}
\newcommand{\CIdash}{\scalebox{2.1}[1.2]{\textemdash}}
\newcommand{\truncpair}[2]{$\mathmakebox[1em][r]{#1}\to\mathmakebox[1.5em][l]{#2}$}
\centering
\small
\begin{tblr}{
  width = \linewidth, colspec = {Q[c,m] Q[l,m] Q[c,m] Q[l,m] *{3}{X[l,m]} Q[r,m] Q[r,m] Q[l,m]},
  colsep = 3pt, rowsep = 1.2pt,
  column{1} = {leftsep=0pt}, column{Z} = {rightsep=0pt},
  cell{3-Z}{7} = {bg=resultbg},
  row{3-Z} = {rowsep=2pt},
  hline{1,Z} = {0.8pt}, hline{3} = {0.5pt}, hline{2} = {5-7}{0.3pt,lr,endpos}, hline{2} = {8-Z}{0.3pt,l,endpos},
  hline{8,11} = {0.3pt}, hline{5,6,7} = {2-Z}{0.3pt,black!30},
  hline{4,9,10,12-15} = {3-Z}{0.3pt,black!18},
}
\SetCell[r=2]{c,m} \truncpair{J}{2J} & \SetCell[r=2]{l,m} SPDE & \SetCell[r=2]{c,m} Tree & \SetCell[r=2]{l,m} MFV
 & \SetCell[c=3]{c} $L^2$ change & & & \SetCell[c=3]{c} Ratio to BPHZ & & \\
 & & & & Raw & Centered & BPHZ & Raw & \SetCell[c=2]{c} Centered (95\% CI) & \\
\SetCell[r=5]{c,m} \truncpair{64}{128} & \SetCell[r=2]{l,m} Reaction--diffusion & \GReaction{1} & $\mathcal{I}[\xi\Psi]$ & $\phantom{0}2.83$ & $\mathbf{0.162}$ & $\mathbf{0.162}$ & $17.44$ & $1.00$ & \SetCell{c} \CIdash\\
 &  & \GReaction{2} & $\mathcal{I}[\xi\,\mathcal{I}[\xi\Psi]]$ & $\phantom{0}0.790$ & $0.790$ & $\mathbf{0.0507}$ & $15.59$ & $15.59$ & $[15.30,\,15.89]$\\
 & KPZ (direct) & \GKPZ & $\mathcal{I}[(\partial_x\Psi)^2]$ & $\phantom{0}0.0121$ & $\mathbf{0.000493}$ & $\mathbf{0.000493}$ & $24.61$ & $1.00$ & \SetCell{c} \CIdash\\
 & KPZ (Hopf--Cole) & \GKPZ & $\mathcal{I}[(\partial_x\Psi)^2]$ & $\phantom{0}1.21$ & $\mathbf{0.0493}$ & $\mathbf{0.0493}$ & $24.61$ & $1.00$ & \SetCell{c} \CIdash\\
 & $\boldsymbol{\Phi}^4_1$ & \GPower{3} & $\mathcal{I}[\Psi^3]$ & $\phantom{0}\mathbf{2.16\times10^{-8}}$ & $\mathbf{2.16\times10^{-8}}$ & $\mathbf{2.16\times10^{-8}}$ & $1.00$ & $1.00$ & \SetCell{c} \CIdash\\
\SetCell[r=3]{c,m} \truncpair{32}{64} & \SetCell[r=3]{l,m} $\boldsymbol{\Phi}^4_2$ & \GPower{2} & $\mathcal{I}[\Psi^2]$ & $\phantom{0}0.138$ & $\mathbf{0.0289}$ & $\mathbf{0.0289}$ & $4.79$ & $1.00$ & \SetCell{c} \CIdash\\
 &  & \GPower{3} & $\mathcal{I}[\Psi^3]$ & $\phantom{0}0.0345$ & $0.0345$ & $\mathbf{0.0101}$ & $3.42$ & $3.42$ & $[3.38,\,3.46]$\\
 &  & \GPower{4} & $\mathcal{I}[\Psi^4]$ & $\phantom{0}0.0321$ & $0.0116$ & $\mathbf{0.00405}$ & $7.93$ & $2.86$ & $[2.83,\,2.89]$\\
\SetCell[r=5]{c,m} \truncpair{8}{16} & \SetCell[r=5]{l,m} $\boldsymbol{\Phi}^4_3$ & \GPower{2} & $\mathcal{I}[\Psi^2]$ & $\phantom{0}2.35$ & $\mathbf{0.133}$ & $\mathbf{0.133}$ & $17.64$ & $1.00$ & \SetCell{c} \CIdash\\
 &  & \GPower{3} & $\mathcal{I}[\Psi^3]$ & $\phantom{0}1.23$ & $1.23$ & $\mathbf{0.290}$ & $4.25$ & $4.25$ & $[4.20,\,4.30]$\\
 &  & \GPower{4} & $\mathcal{I}[\Psi^4]$ & $15.3$ & $1.45$ & $\mathbf{0.618}$ & $24.77$ & $2.35$ & $[2.33,\,2.38]$\\
 &  & \GNestedPower{2} & $\mathcal{I}[\Psi^2\mathcal{I}[\Psi^2]]$ & $\phantom{0}0.0677$ & $0.00524$ & $\mathbf{0.00107}$ & $63.18$ & $4.89$ & $[4.80,\,4.98]$\\
 &  & \GNestedPower{3} & $\mathcal{I}[\Psi^2\mathcal{I}[\Psi^3]]$ & $\phantom{0}0.0275$ & $0.0275$ & $\mathbf{0.00213}$ & $12.93$ & $12.93$ & $[12.57,\,13.30]$\\
\end{tblr}
\end{table}

For both KPZ benchmarks, centering $\mathcal{I}[(\partial_x\Psi)^2]$ accounts for the entire $24.61$-fold reduction in $L^2$ change (Table~\ref{tab:mfv_stability}). The nested reaction--diffusion feature $\mathcal{I}[\xi\,\mathcal{I}[\xi\Psi]]$ and the cubic features are odd in the Gaussian noise, so their means vanish and centering leaves them unchanged. By correcting divergent subproducts, BPHZ reduces the change by a factor of $15.59$ for the nested feature and by factors of $3.42$ and $4.25$ for the $\boldsymbol{\Phi}^4_2$ and $\boldsymbol{\Phi}^4_3$ cubics, respectively.

\paragraph{Effect of the spatial grid.}
For $\boldsymbol{\Phi}^4_2$, distinct Fourier modes can coincide on the $32^2$ grid (Remark~\ref{rem:modes}). We therefore compare the BPHZ cubic feature $\mathcal{I}[\Psi^3]$ on two grids using the same $128$ new paths and $50$ observation times ($\Delta t=10^{-4}$). On the $64^2$ grid, the $L^2$ change decreases with each doubling of $J$ from $4$ to $32$. On the $32^2$ grid, this trend reverses at the last doubling, with the change rising from $3.86\times10^{-5}$ ($8\to16$) to $4.41\times10^{-5}$ ($16\to32$).

\newpage
\paragraph{It\^o discretization.}
For reaction--diffusion, we replace $F_n\Delta W_n$ with $F_{n-1}\Delta W_n$. Since $F_{n-1}$ is independent of $\Delta W_n$, BPHZ adds no further correction. Compared with BPHZ alone, the It\^o rule reduces the $L^2$ change by $20\%$ for $\mathcal{I}[\xi\Psi]$ and $32\%$ for $\mathcal{I}[\xi\,\mathcal{I}[\xi\Psi]]$ (Table~\ref{tab:rd_ito}). The rule does not apply to the KPZ and $\boldsymbol{\Phi}^4_d$ trees in Table~\ref{tab:mfv_stability}, which contain no $F_n\Delta W_n$, whereas BPHZ applies to the products of all these equations.

\begin{table}[H]
\caption{$L^2$ change in the reaction--diffusion MFVs from $J=64$ to $128$. The smallest change in each row is in bold.}
\label{tab:rd_ito}
\centering
\small
\begin{tblr}{
  width = \linewidth, colspec = {Q[c,m] Q[l,m] *{3}{X[l,m]} Q[l,m]},
  colsep = 4pt, rowsep = 1.2pt,
  column{1} = {leftsep=0pt}, column{Z} = {rightsep=0pt},
  cell{2-Z}{3} = {bg=resultbg},
  row{2-Z} = {rowsep=2pt},
  hline{1,Z} = {0.8pt}, hline{2} = {0.5pt}, hline{3} = {0.3pt,black!18},
}
Tree & MFV & BPHZ & It\^o & It\^o + BPHZ & It\^o/BPHZ (95\% CI)\\
\GReaction{1} & $\mathcal{I}[\xi\Psi]$ & $0.162$ & $\mathbf{0.130}$ & $\mathbf{0.130}$ & $0.80\,[0.79,\,0.81]$\\
\GReaction{2} & $\mathcal{I}[\xi\,\mathcal{I}[\xi\Psi]]$ & $0.0507$ & $\mathbf{0.0343}$ & $\mathbf{0.0343}$ & $0.68\,[0.66,\,0.69]$\\
\end{tblr}
\end{table}

\subsection{Prediction Errors}
\label{app:crossJ}

For KPZ via the Hopf--Cole transform, BPHZ reduces the $L^2$ change in $\mathcal{I}[(\partial_x\Psi)^2]$ from $J=64$ to $128$ by a factor of $24.61$ (Table~\ref{tab:mfv_stability}). With training at $J=64$ and testing at $J=128$, the relative $L^2$ error~\eqref{eq:app_l2} of NORS at width $8$ decreases from $0.0243$ with raw MFVs to $0.0217$ with BPHZ (Table~\ref{tab:crossJ_kpz}).

\paragraph{Settings.}
The data are those of the reaction--diffusion equation and of the KPZ equation via the Hopf--Cole transform in Appendix~\ref{app:simulation}, with $\sigma=1$ and $1200$ samples for each $J$. The architecture, the training and the split of the samples are those of the KPZ equation in Table~\ref{tab:hyper}. We keep the learned weights fixed and test each model on the $180$ test samples at each $J$, recomputing the BPHZ corrections at the test truncation.

For the reaction--diffusion equation, we form the MFVs recursively, starting from $\Psi$ and $P$. In each step, we add $\mathcal{I}[f]$ and $\mathcal{I}[\xi f]$ for every MFV $f$ obtained so far, and $\mathcal{I}[\tau']$ for every product $\tau'$ of two or three of them with $|\tau'|+2\le\delta$ for a chosen limit $\delta$. One step gives the MFVs of height at most $2$, and two steps give those of height at most $3$. For $\delta=5$, the $10$ MFVs of height at most $2$ are $\Psi$, $P$, $\mathcal{I}[\Psi]$, $\mathcal{I}[P]$, $\mathcal{I}[\xi\Psi]$, $\mathcal{I}[\xi P]$, $\mathcal{I}[\Psi^2]$, $\mathcal{I}[\Psi P]$, $\mathcal{I}[\Psi^3]$ and $\mathcal{I}[\Psi^2P]$, and there are $34$ MFVs of height at most $3$. For $\delta=7.5$, these numbers are $12$ and $86$, and Section~\ref{sec:renorm_exp} uses the $34$ MFVs with $\delta=5$. For this equation, $P$ is computed with zero values at the two ends of the interval, as $u_0$ has, whereas $\mathcal{I}$ is periodic. For the KPZ equation, we use the seven MFVs in Table~\ref{tab:mfvs}.

\paragraph{Raw and renormalized MFVs.}
Tables~\ref{tab:crossJ_rd} and~\ref{tab:crossJ_kpz} compare raw and renormalized MFVs for training at $J=16$ and $128$ on the reaction--diffusion equation and at all four values of $J$ on the KPZ equation. On the reaction--diffusion equation, the renormalized MFVs have the smaller error in all $72$ cases with different $J$ for training and testing. The factor is $3.1$ to $10.8$ for training at $J=16$ and $1.4$ to $6.4$ for training at $J=128$. On the KPZ equation, they have the smaller error in all $36$ such cases, by a factor of $1.1$ to $5.2$. At the same $J$, the error with raw MFVs is $0.93$ to $1.23$ times that with renormalized MFVs on the reaction--diffusion equation and $0.49$ to $1.17$ times on the KPZ equation, where raw MFVs have the smaller error in $7$ of $12$ cases. On the dynamic $\boldsymbol{\Phi}^4_2$ model, with data at $J=16$, $32$, $64$ and $128$ generated as in Appendix~\ref{app:simulation}, the error with raw MFVs is $1.00$ to $1.04$ times that with renormalized MFVs for training at $J=16$ and testing at $J=32$, $64$ and $128$. On these data, the solution minus its mean and its part linear in the noise is $0.04$ to $0.18\%$ of the solution, suggesting that the products changed by BPHZ contribute little to the prediction.

\begin{table}[ht]
\caption{Relative $L^2$ error on the reaction--diffusion equation for all heights and sets of MFVs. The smaller error of raw and BPHZ is in bold.}
\label{tab:crossJ_rd}
\centering
\small
\begin{tblr}{
  width = \linewidth, colspec = {*{4}{Q[c,m]} *{8}{X[l,m]}},
  colsep = 4pt, rowsep = 1.2pt,
  column{1} = {leftsep=0pt}, column{Z} = {rightsep=0pt},
  cell{3-Z}{9-Z} = {bg=resultbg},
  hline{1,Z} = {0.8pt}, hline{3} = {0.5pt}, hline{2} = {5-8}{0.3pt,lr,endpos}, hline{2} = {9-Z}{0.3pt,l,endpos},
  hline{15} = {0.3pt}, hline{6,9,12,18,21,24} = {3-Z}{0.3pt,black!30},
}
\SetCell[r=2]{c,m} {Training\\$J$} & \SetCell[r=2]{c,m} Height & \SetCell[r=2]{c,m} {Number\\of MFVs} & \SetCell[r=2]{c,m} Width & \SetCell[c=4]{c} Raw, tested at $J$ & & & & \SetCell[c=4]{c} BPHZ, tested at $J$ & & & \\
 &  &  &  & $16$ & $32$ & $64$ & $128$ & $16$ & $32$ & $64$ & $128$\\
\SetCell[r=12]{c,m} $16$ & \SetCell[r=6]{c,m} $2$ & \SetCell[r=3]{c,m} $10$ & $8$ & $0.00831$ & $0.0413$ & $0.0658$ & $0.0859$ & $\mathbf{0.00779}$ & $\mathbf{0.0117}$ & $\mathbf{0.0121}$ & $\mathbf{0.0118}$\\
 &  &  & $16$ & $0.00738$ & $0.0503$ & $0.0805$ & $0.104$ & $\mathbf{0.00602}$ & $\mathbf{0.0111}$ & $\mathbf{0.0122}$ & $\mathbf{0.0115}$\\
 &  &  & $32$ & $0.00603$ & $0.0513$ & $0.0815$ & $0.104$ & $\mathbf{0.00556}$ & $\mathbf{0.0102}$ & $\mathbf{0.0109}$ & $\mathbf{0.0106}$\\
 &  & \SetCell[r=3]{c,m} $12$ & $8$ & $0.00815$ & $0.0414$ & $0.0660$ & $0.0853$ & $\mathbf{0.00774}$ & $\mathbf{0.0115}$ & $\mathbf{0.0122}$ & $\mathbf{0.0116}$\\
 &  &  & $16$ & $\mathbf{0.00629}$ & $0.0581$ & $0.0927$ & $0.119$ & $0.00676$ & $\mathbf{0.0116}$ & $\mathbf{0.0125}$ & $\mathbf{0.0122}$\\
 &  &  & $32$ & $0.00623$ & $0.0507$ & $0.0812$ & $0.105$ & $\mathbf{0.00606}$ & $\mathbf{0.0108}$ & $\mathbf{0.0117}$ & $\mathbf{0.0111}$\\
 & \SetCell[r=6]{c,m} $3$ & \SetCell[r=3]{c,m} $34$ & $8$ & $0.00847$ & $0.0395$ & $0.0621$ & $0.0805$ & $\mathbf{0.00815}$ & $\mathbf{0.0126}$ & $\mathbf{0.0131}$ & $\mathbf{0.0125}$\\
 &  &  & $16$ & $0.00692$ & $0.0495$ & $0.0794$ & $0.102$ & $\mathbf{0.00688}$ & $\mathbf{0.0114}$ & $\mathbf{0.0121}$ & $\mathbf{0.0120}$\\
 &  &  & $32$ & $0.00579$ & $0.0588$ & $0.0957$ & $0.124$ & $\mathbf{0.00554}$ & $\mathbf{0.0111}$ & $\mathbf{0.0121}$ & $\mathbf{0.0115}$\\
 &  & \SetCell[r=3]{c,m} $86$ & $8$ & $0.00826$ & $0.0456$ & $0.0707$ & $0.0913$ & $\mathbf{0.00776}$ & $\mathbf{0.0120}$ & $\mathbf{0.0125}$ & $\mathbf{0.0123}$\\
 &  &  & $16$ & $0.00607$ & $0.0535$ & $0.0846$ & $0.108$ & $\mathbf{0.00568}$ & $\mathbf{0.0106}$ & $\mathbf{0.0111}$ & $\mathbf{0.0110}$\\
 &  &  & $32$ & $0.00594$ & $0.0557$ & $0.0897$ & $0.115$ & $\mathbf{0.00582}$ & $\mathbf{0.0110}$ & $\mathbf{0.0122}$ & $\mathbf{0.0116}$\\
\SetCell[r=12]{c,m} $128$ & \SetCell[r=6]{c,m} $2$ & \SetCell[r=3]{c,m} $10$ & $8$ & $0.0666$ & $0.0364$ & $0.0186$ & $0.0122$ & $\mathbf{0.0115}$ & $\mathbf{0.0110}$ & $\mathbf{0.0115}$ & $\mathbf{0.0114}$\\
 &  &  & $16$ & $0.0665$ & $0.0380$ & $0.0181$ & $\mathbf{0.0106}$ & $\mathbf{0.0111}$ & $\mathbf{0.0104}$ & $\mathbf{0.0110}$ & $0.0110$\\
 &  &  & $32$ & $0.0708$ & $0.0444$ & $0.0206$ & $0.00993$ & $\mathbf{0.0168}$ & $\mathbf{0.00963}$ & $\mathbf{0.00998}$ & $\mathbf{0.00990}$\\
 &  & \SetCell[r=3]{c,m} $12$ & $8$ & $0.0704$ & $0.0383$ & $0.0196$ & $0.0120$ & $\mathbf{0.0121}$ & $\mathbf{0.0107}$ & $\mathbf{0.0110}$ & $\mathbf{0.0109}$\\
 &  &  & $16$ & $0.0694$ & $0.0389$ & $0.0188$ & $0.0114$ & $\mathbf{0.0120}$ & $\mathbf{0.0101}$ & $\mathbf{0.0107}$ & $\mathbf{0.0106}$\\
 &  &  & $32$ & $0.0543$ & $0.0313$ & $0.0167$ & $0.0118$ & $\mathbf{0.0159}$ & $\mathbf{0.00955}$ & $\mathbf{0.0101}$ & $\mathbf{0.00983}$\\
 & \SetCell[r=6]{c,m} $3$ & \SetCell[r=3]{c,m} $34$ & $8$ & $0.0601$ & $0.0329$ & $0.0174$ & $\mathbf{0.0123}$ & $\mathbf{0.0105}$ & $\mathbf{0.0122}$ & $\mathbf{0.0123}$ & $0.0125$\\
 &  &  & $16$ & $0.0776$ & $0.0461$ & $0.0212$ & $\mathbf{0.00995}$ & $\mathbf{0.0122}$ & $\mathbf{0.0104}$ & $\mathbf{0.0107}$ & $0.0107$\\
 &  &  & $32$ & $0.0623$ & $0.0352$ & $0.0181$ & $0.0117$ & $\mathbf{0.0120}$ & $\mathbf{0.00955}$ & $\mathbf{0.0101}$ & $\mathbf{0.00998}$\\
 &  & \SetCell[r=3]{c,m} $86$ & $8$ & $0.0655$ & $0.0378$ & $0.0193$ & $0.0120$ & $\mathbf{0.0127}$ & $\mathbf{0.0108}$ & $\mathbf{0.0111}$ & $\mathbf{0.0112}$\\
 &  &  & $16$ & $0.0593$ & $0.0344$ & $0.0170$ & $\mathbf{0.0108}$ & $\mathbf{0.0121}$ & $\mathbf{0.0104}$ & $\mathbf{0.0111}$ & $\mathbf{0.0108}$\\
 &  &  & $32$ & $0.0792$ & $0.0468$ & $0.0217$ & $\mathbf{0.0101}$ & $\mathbf{0.0144}$ & $\mathbf{0.0101}$ & $\mathbf{0.0107}$ & $0.0103$\\
\end{tblr}
\end{table}

\begin{table}[ht]
\caption{Relative $L^2$ error on the KPZ equation via the Hopf--Cole transform. The smaller error of raw and BPHZ is in bold.}
\label{tab:crossJ_kpz}
\centering
\small
\begin{tblr}{
  width = \linewidth, colspec = {*{2}{Q[c,m]} *{8}{X[l,m]}},
  colsep = 4pt, rowsep = 1.2pt,
  column{1} = {leftsep=0pt}, column{Z} = {rightsep=0pt},
  cell{3-Z}{7-Z} = {bg=resultbg},
  hline{1,Z} = {0.8pt}, hline{3} = {0.5pt}, hline{2} = {3-6}{0.3pt,lr,endpos}, hline{2} = {7-Z}{0.3pt,l,endpos},
  hline{6,9,12} = {0.3pt},
}
\SetCell[r=2]{c,m} {Training\\$J$} & \SetCell[r=2]{c,m} Width & \SetCell[c=4]{c} Raw, tested at $J$ & & & & \SetCell[c=4]{c} BPHZ, tested at $J$ & & & \\
 &  & $16$ & $32$ & $64$ & $128$ & $16$ & $32$ & $64$ & $128$\\
\SetCell[r=3]{c,m} $16$ & $8$ & $0.0156$ & $0.0755$ & $0.119$ & $0.143$ & $\mathbf{0.0142}$ & $\mathbf{0.0213}$ & $\mathbf{0.0263}$ & $\mathbf{0.0277}$\\
 & $16$ & $0.0125$ & $0.0564$ & $0.0938$ & $0.113$ & $\mathbf{0.0107}$ & $\mathbf{0.0446}$ & $\mathbf{0.0606}$ & $\mathbf{0.0673}$\\
 & $32$ & $0.00963$ & $0.0412$ & $0.0757$ & $0.0919$ & $\mathbf{0.00935}$ & $\mathbf{0.0383}$ & $\mathbf{0.0654}$ & $\mathbf{0.0742}$\\
\SetCell[r=3]{c,m} $32$ & $8$ & $0.0700$ & $\mathbf{0.0249}$ & $0.0495$ & $0.0697$ & $\mathbf{0.0234}$ & $0.0267$ & $\mathbf{0.0274}$ & $\mathbf{0.0284}$\\
 & $16$ & $0.0333$ & $\mathbf{0.0129}$ & $0.0312$ & $0.0434$ & $\mathbf{0.0231}$ & $0.0264$ & $\mathbf{0.0275}$ & $\mathbf{0.0282}$\\
 & $32$ & $0.0369$ & $\mathbf{0.0149}$ & $0.0336$ & $0.0458$ & $\mathbf{0.0348}$ & $0.0159$ & $\mathbf{0.0208}$ & $\mathbf{0.0242}$\\
\SetCell[r=3]{c,m} $64$ & $8$ & $0.0999$ & $0.0438$ & $\mathbf{0.0197}$ & $0.0243$ & $\mathbf{0.0193}$ & $\mathbf{0.0198}$ & $0.0206$ & $\mathbf{0.0217}$\\
 & $16$ & $0.0556$ & $0.0289$ & $\mathbf{0.0158}$ & $0.0191$ & $\mathbf{0.0413}$ & $\mathbf{0.0195}$ & $0.0165$ & $\mathbf{0.0179}$\\
 & $32$ & $0.0479$ & $0.0248$ & $0.0163$ & $0.0195$ & $\mathbf{0.0339}$ & $\mathbf{0.0185}$ & $\mathbf{0.0161}$ & $\mathbf{0.0179}$\\
\SetCell[r=3]{c,m} $128$ & $8$ & $0.108$ & $0.0546$ & $0.0242$ & $\mathbf{0.0202}$ & $\mathbf{0.0254}$ & $\mathbf{0.0210}$ & $\mathbf{0.0201}$ & $0.0209$\\
 & $16$ & $0.0675$ & $0.0385$ & $0.0179$ & $\mathbf{0.0155}$ & $\mathbf{0.0527}$ & $\mathbf{0.0236}$ & $\mathbf{0.0168}$ & $0.0169$\\
 & $32$ & $0.0602$ & $0.0324$ & $0.0217$ & $0.0214$ & $\mathbf{0.0205}$ & $\mathbf{0.0196}$ & $\mathbf{0.0186}$ & $\mathbf{0.0196}$\\
\end{tblr}
\end{table}

\paragraph{Centering and BPHZ.}
For the reaction--diffusion equation, the nested MFV $\mathcal{I}[\xi\,\mathcal{I}[\xi\Psi]]$ first appears at height $3$. Figure~\ref{fig:cut_trees} shows the two cuts that contribute to its renormalization. From $J=64$ to $128$, its $L^2$ change is $0.790$ both before and after centering and $0.0507$ with BPHZ (Table~\ref{tab:mfv_stability}). One of the BPHZ corrections subtracts a constant times $\mathcal{I}[\Psi]$. To test the effect of such corrections on prediction, we also train the model of height $3$ with two simpler corrections. The first centers each MFV that contains the noise as in Section~\ref{sec:renorm_alg}. The second subtracts the mean of every product that contains the noise, starting from the innermost product. We compute all means exactly for the $J$ of the data.

For training at $J=16$ and testing at $J=128$, the error with centered MFVs is $1.5$ to $2.2$ times that with BPHZ (Table~\ref{tab:crossJ_mean}). Subtracting the mean of each product gives errors closer to those of BPHZ, with ratios of $1.00$ to $1.10$ in this case and $0.94$ to $1.41$ over all cases with different $J$ for training and testing. This subtraction gives the same correction as BPHZ for the product $\xi\Psi$ but leaves $\Psi^3$ in the dynamic $\boldsymbol{\Phi}^4_2$ model unchanged, since its mean is zero, whereas BPHZ subtracts $3\mathbb{E}[(\Psi^J)^2]\Psi^J$ (Section~\ref{sec:renorm_alg}).

\begin{table}[ht]
\caption{Relative $L^2$ error on the reaction--diffusion equation for four versions of the MFVs of height $3$. The smallest error is in bold.}
\label{tab:crossJ_mean}
\centering
\small
\begin{tblr}{
  width = \linewidth, colspec = {Q[c,m] Q[c,m] Q[l,m] *{8}{X[l,m]}},
  colsep = 3.5pt, rowsep = 1.2pt,
  column{1} = {leftsep=0pt}, column{Z} = {rightsep=0pt},
  cell{6,10,14,18,22,26}{3-Z} = {bg=resultbg},
  hline{1,Z} = {0.8pt}, hline{3} = {0.5pt}, hline{2} = {4-7}{0.3pt,lr,endpos}, hline{2} = {8-Z}{0.3pt,l,endpos},
  hline{15} = {0.3pt}, hline{7,11,19,23} = {2-Z}{0.3pt,black!35},
}
\SetCell[r=2]{c,m} {Training\\$J$} & \SetCell[r=2]{c,m} Width & \SetCell[r=2]{l,m} {Subtracted\\from the MFVs} & \SetCell[c=4]{c} $34$ MFVs, tested at $J$ & & & & \SetCell[c=4]{c} $86$ MFVs, tested at $J$ & & & \\
 & & & $16$ & $32$ & $64$ & $128$ & $16$ & $32$ & $64$ & $128$\\
\SetCell[r=12]{c,m} $16$ & \SetCell[r=4]{c,m} $8$ & Nothing (raw) & $0.00847$ & $0.0395$ & $0.0621$ & $0.0805$ & $0.00826$ & $0.0456$ & $0.0707$ & $0.0913$\\
 &  & Mean of each MFV & $\mathbf{0.00775}$ & $0.0141$ & $0.0186$ & $0.0190$ & $0.00748$ & $0.0149$ & $0.0202$ & $0.0217$\\
 &  & Mean of each product & $0.00797$ & $\mathbf{0.0123}$ & $\mathbf{0.0128}$ & $\mathbf{0.0125}$ & $\mathbf{0.00741}$ & $\mathbf{0.0120}$ & $0.0130$ & $0.0129$\\
 &  & BPHZ & $0.00815$ & $0.0126$ & $0.0131$ & $\mathbf{0.0125}$ & $0.00776$ & $\mathbf{0.0120}$ & $\mathbf{0.0125}$ & $\mathbf{0.0123}$\\
 & \SetCell[r=4]{c,m} $16$ & Nothing (raw) & $0.00692$ & $0.0495$ & $0.0794$ & $0.102$ & $0.00607$ & $0.0535$ & $0.0846$ & $0.108$\\
 &  & Mean of each MFV & $0.00729$ & $0.0144$ & $0.0200$ & $0.0213$ & $0.00569$ & $0.0121$ & $0.0153$ & $0.0161$\\
 &  & Mean of each product & $\mathbf{0.00608}$ & $\mathbf{0.0113}$ & $0.0125$ & $0.0124$ & $0.00752$ & $0.0116$ & $0.0123$ & $0.0121$\\
 &  & BPHZ & $0.00688$ & $0.0114$ & $\mathbf{0.0121}$ & $\mathbf{0.0120}$ & $\mathbf{0.00568}$ & $\mathbf{0.0106}$ & $\mathbf{0.0111}$ & $\mathbf{0.0110}$\\
 & \SetCell[r=4]{c,m} $32$ & Nothing (raw) & $0.00579$ & $0.0588$ & $0.0957$ & $0.124$ & $0.00594$ & $0.0557$ & $0.0897$ & $0.115$\\
 &  & Mean of each MFV & $\mathbf{0.00540}$ & $0.0145$ & $0.0210$ & $0.0221$ & $\mathbf{0.00578}$ & $0.0161$ & $0.0236$ & $0.0251$\\
 &  & Mean of each product & $0.00542$ & $\mathbf{0.0111}$ & $0.0127$ & $0.0124$ & $0.00592$ & $0.0112$ & $0.0129$ & $0.0126$\\
 &  & BPHZ & $0.00554$ & $\mathbf{0.0111}$ & $\mathbf{0.0121}$ & $\mathbf{0.0115}$ & $0.00582$ & $\mathbf{0.0110}$ & $\mathbf{0.0122}$ & $\mathbf{0.0116}$\\
\SetCell[r=12]{c,m} $128$ & \SetCell[r=4]{c,m} $8$ & Nothing (raw) & $0.0601$ & $0.0329$ & $0.0174$ & $0.0123$ & $0.0655$ & $0.0378$ & $0.0193$ & $0.0120$\\
 &  & Mean of each MFV & $0.0112$ & $0.0118$ & $\mathbf{0.0117}$ & $\mathbf{0.0117}$ & $0.0176$ & $0.0130$ & $0.0121$ & $0.0117$\\
 &  & Mean of each product & $0.0108$ & $\mathbf{0.0117}$ & $0.0121$ & $0.0120$ & $\mathbf{0.0124}$ & $0.0113$ & $0.0116$ & $0.0116$\\
 &  & BPHZ & $\mathbf{0.0105}$ & $0.0122$ & $0.0123$ & $0.0125$ & $0.0127$ & $\mathbf{0.0108}$ & $\mathbf{0.0111}$ & $\mathbf{0.0112}$\\
 & \SetCell[r=4]{c,m} $16$ & Nothing (raw) & $0.0776$ & $0.0461$ & $0.0212$ & $\mathbf{0.00995}$ & $0.0593$ & $0.0344$ & $0.0170$ & $0.0108$\\
 &  & Mean of each MFV & $0.0210$ & $0.0133$ & $0.0114$ & $0.0104$ & $0.0171$ & $0.0112$ & $0.0110$ & $0.0107$\\
 &  & Mean of each product & $\mathbf{0.0116}$ & $0.0107$ & $0.0109$ & $0.0109$ & $\mathbf{0.0117}$ & $\mathbf{0.00989}$ & $\mathbf{0.0104}$ & $\mathbf{0.0103}$\\
 &  & BPHZ & $0.0122$ & $\mathbf{0.0104}$ & $\mathbf{0.0107}$ & $0.0107$ & $0.0121$ & $0.0104$ & $0.0111$ & $0.0108$\\
 & \SetCell[r=4]{c,m} $32$ & Nothing (raw) & $0.0623$ & $0.0352$ & $0.0181$ & $0.0117$ & $0.0792$ & $0.0468$ & $0.0217$ & $0.0101$\\
 &  & Mean of each MFV & $0.0246$ & $0.0115$ & $0.0101$ & $0.00978$ & $0.0252$ & $0.0128$ & $0.0113$ & $\mathbf{0.0100}$\\
 &  & Mean of each product & $0.0169$ & $\mathbf{0.00928}$ & $\mathbf{0.00997}$ & $\mathbf{0.00965}$ & $0.0150$ & $\mathbf{0.0101}$ & $0.0108$ & $0.0103$\\
 &  & BPHZ & $\mathbf{0.0120}$ & $0.00955$ & $0.0101$ & $0.00998$ & $\mathbf{0.0144}$ & $\mathbf{0.0101}$ & $\mathbf{0.0107}$ & $0.0103$\\
\end{tblr}
\end{table}

\paragraph{Expectations at $J=16$.}
In Section~\ref{sec:renorm_exp}, we reset the expectations of the divergent products for the models trained on raw MFVs at $J=16$. To this end, we compute the MFVs of the test data as in Section~\ref{sec:renorm_alg} but with the corrections $c_\tau^J-c_\tau^{16}$ in place of $c_\tau^J$, so that the corrections vanish at $J=16$. Table~\ref{tab:crossJ_reset} lists the errors, which are smaller than with raw MFVs except on the KPZ equation at $w=32$ and $J=32$. On the reaction--diffusion equation, the errors for the other heights and sets of MFVs are also between $0.0103$ and $0.0127$ with these corrections.

\begin{table}[ht]
\caption{Relative $L^2$ error of NORS trained at $J=16$. Reset denotes the models trained on raw MFVs and tested with the corrections $c_\tau^J-c_\tau^{16}$.}
\label{tab:crossJ_reset}
\centering
\small
\begin{tblr}{
  width = \linewidth, colspec = {Q[l,m] Q[c,m] *{9}{X[l,m]}},
  colsep = 3.5pt, rowsep = 1.2pt,
  column{1} = {leftsep=0pt}, column{Z} = {rightsep=0pt},
  cell{3-Z}{6-8} = {bg=resultbg},
  hline{1,Z} = {0.8pt}, hline{3} = {0.5pt}, hline{2} = {3-5}{0.3pt,lr,endpos}, hline{2} = {6-8}{0.3pt,lr,endpos}, hline{2} = {9-Z}{0.3pt,l,endpos}, hline{6} = {0.3pt},
}
\SetCell[r=2]{l,m} SPDE & \SetCell[r=2]{c,m} Width & \SetCell[c=3]{c} Raw, tested at $J$ & & & \SetCell[c=3]{c} Reset, tested at $J$ & & & \SetCell[c=3]{c} BPHZ, tested at $J$ & & \\
 & & $32$ & $64$ & $128$ & $32$ & $64$ & $128$ & $32$ & $64$ & $128$\\
\SetCell[r=3]{l,m} Reaction--diffusion & $8$ & $0.0395$ & $0.0621$ & $0.0805$ & $0.0123$ & $0.0127$ & $0.0123$ & $0.0126$ & $0.0131$ & $0.0125$\\
 & $16$ & $0.0495$ & $0.0794$ & $0.102$ & $0.0114$ & $0.0122$ & $0.0117$ & $0.0114$ & $0.0121$ & $0.0120$\\
 & $32$ & $0.0588$ & $0.0957$ & $0.124$ & $0.0109$ & $0.0119$ & $0.0114$ & $0.0111$ & $0.0121$ & $0.0115$\\
\SetCell[r=3]{l,m} {KPZ\\(Hopf--Cole)} & $8$ & $0.0755$ & $0.119$ & $0.143$ & $0.0224$ & $0.0284$ & $0.0301$ & $0.0213$ & $0.0263$ & $0.0277$\\
 & $16$ & $0.0564$ & $0.0938$ & $0.113$ & $0.0306$ & $0.0414$ & $0.0461$ & $0.0446$ & $0.0606$ & $0.0673$\\
 & $32$ & $0.0412$ & $0.0757$ & $0.0919$ & $0.0468$ & $0.0631$ & $0.0718$ & $0.0383$ & $0.0654$ & $0.0742$\\
\end{tblr}
\end{table}

\paragraph{FNO-CF across noise truncations.}
We also train FNO-CF at $J=16$ in the settings above and test it at all four values of $J$ (Table~\ref{tab:crossJ_cf}).
At every $J$, its error is larger than that of NORS with raw or renormalized MFVs in Table~\ref{tab:crossJ}, and it increases by a factor of $23$ to $120$ from $J=16$ to $J=128$.
This increase comes mainly from the modes $j>16$ of the noise in \eqref{eq:app_noise}, which are absent in training.
If we remove these modes from the test input, FNO-CF has a smaller error than NORS with raw MFVs in $13$ of the $18$ cases with $J>16$, but its error is still $1.3$ to $4.0$ times that with renormalized MFVs.
On both equations, NORS thus keeps its advantage over FNO-CF with renormalized MFVs.
On the dynamic $\boldsymbol{\Phi}^4_2$ model, where raw and renormalized MFVs give similar errors, FNO-CF has the smaller error at every $J$, as in Table~\ref{tab:main}.

\begin{table}[ht]
\caption{Relative $L^2$ error of FNO-CF trained at $J=16$. On the right, the test input lacks the modes $j>16$ of the noise in \eqref{eq:app_noise}.}
\label{tab:crossJ_cf}
\centering
\small
\begin{tblr}{
  width = \linewidth, colspec = {Q[l,m] Q[c,m] *{7}{X[l,m]}},
  colsep = 4pt, rowsep = 1.2pt,
  column{1} = {leftsep=0pt}, column{Z} = {rightsep=0pt},
  hline{1,Z} = {0.8pt}, hline{3} = {0.5pt}, hline{2} = {3-6}{0.3pt,lr,endpos}, hline{2} = {7-Z}{0.3pt,l,endpos}, hline{6} = {0.3pt},
}
\SetCell[r=2]{l,m} SPDE & \SetCell[r=2]{c,m} Width & \SetCell[c=4]{c} All modes, tested at $J$ & & & & \SetCell[c=3]{c} Without $j>16$, tested at $J$ & & \\
 & & $16$ & $32$ & $64$ & $128$ & $32$ & $64$ & $128$\\
\SetCell[r=3]{l,m} Reaction--diffusion & $8$ & $0.0150$ & $0.127$ & $0.272$ & $0.401$ & $0.0266$ & $0.0280$ & $0.0285$\\
 & $16$ & $0.0122$ & $0.131$ & $0.294$ & $0.479$ & $0.0252$ & $0.0266$ & $0.0272$\\
 & $32$ & $0.00862$ & $0.117$ & $0.251$ & $0.367$ & $0.0234$ & $0.0252$ & $0.0258$\\
\SetCell[r=3]{l,m} {KPZ\\(Hopf--Cole)} & $8$ & $0.0414$ & $0.207$ & $0.523$ & $0.972$ & $0.0855$ & $0.0955$ & $0.102$\\
 & $16$ & $0.0278$ & $0.241$ & $0.640$ & $1.25$ & $0.0799$ & $0.0905$ & $0.0973$\\
 & $32$ & $0.0106$ & $0.249$ & $0.645$ & $1.27$ & $0.0749$ & $0.0861$ & $0.0930$\\
\end{tblr}
\end{table}

\clearpage
\section{Details of the Generator Experiment}
\label{app:generator}
We give the settings and all results of the task in Section~\ref{sec:generator}.

\paragraph{Inputs.}
Every model takes independent standard Gaussian variables in place of the increments $V_m(x)$ of Definition~\ref{def:causal}, one at each spatial grid point $x$ and time $t_m$ with $m\ge1$, and zero at $t_0$ as in \eqref{eq:cf_input}.
Unlike $V_m(x)$, these variables are independent across grid points.
On the dynamic $\boldsymbol{\Phi}^4_1$ model, FNO and FNO-CF take these variables, and NORS computes its MFVs from the variables multiplied by $\sqrt{0.129}$, the variance of $V_m(x)$, since its MFVs are nonlinear in the noise.
On the dynamic $\boldsymbol{\Phi}^4_2$ model, all models take the variables multiplied by $\sqrt{0.513}$, the variance of $V_m(x)$ averaged over the grid points, and FNO takes their sums over time in place of $W^J(t_m,x)$ (Appendix~\ref{app:implementation}).
We compute $0.513$ from the increments of the training data, and the definition of the noise in Appendix~\ref{app:simulation} gives the same value to four digits.

For \mbox{NORS + BPHZ}, we compute the expectations of Section~\ref{sec:renorm_alg} under the law of these variables, so BPHZ subtracts the same expectations in training and generation.
On the dynamic $\boldsymbol{\Phi}^4_1$ model, the noise is additive and enters the trees of Table~\ref{tab:mfvs} only through $\Psi$, so every product in these trees and their cuts has its factors among $\Psi$, $P$ and $\mathcal{I}[\mathbf{1}]$.
With $\alpha=-1.5$, every subtree in $\mathcal{R}_n$ has degree at least $|\Psi^2|=2\alpha+4=1$, and $\mathcal{T}_-$ is empty.
BPHZ leaves all ten MFVs unchanged, and the renormalized MFVs computed by our code equal the raw MFVs.

\paragraph{Loss.}
For $N$ generated paths $\tilde u_1,\dots,\tilde u_N$ and $N$ data paths $u_1,\dots,u_N$, we estimate the energy score by
\begin{equation}\label{eq:app_energy}
S=\frac1{N^2}\sum_{i,j=1}^N\|\tilde u_i-u_j\|-\frac1{2N(N-1)}\sum_{i\ne i'}\|\tilde u_i-\tilde u_{i'}\|,
\end{equation}
where $\|\cdot\|$ is the Euclidean norm over the grid points $z=(t_m,x)$ with $m\ge1$ as in Section~\ref{sec:fno_bound}.
The loss adds $S$ for the paths and $S$ for their changes $u(t_m,\cdot)-u(t_{m-1},\cdot)$, each divided by its standard deviation over $2000$ pairs of batches of ten real training paths, so that both terms have standard deviation one on real data.
Since $u(t_0)=u_0$ is fixed, the changes determine the paths, so each term, and hence the loss, has the smallest expectation only for generated paths with the law of the data \citep{gneiting2007strictly}.
The estimator \eqref{eq:app_energy} is unbiased, and since the real training paths have the law of the data, the expected score of each term is $\mathbb{E}\|\tilde u-u\|-\frac12\mathbb{E}\|\tilde u-\tilde u'\|-\frac12\mathbb{E}\|u-u'\|$ divided by its standard deviation above, where $\tilde u,\tilde u'$ are independent generated paths and $u,u'$ independent data paths.
This is half the energy distance between the two laws \citep{szekely2013energy}.

\paragraph{Training.}
We train each model for $1000$ epochs with Adam at the initial learning rate $10^{-3}$ and weight decay $10^{-6}$, with batches of ten data paths and ten generated paths, and clip the norm of the gradient at one.
After the first epoch and every ten epochs, we evaluate the loss of generated paths with fixed Gaussian variables against the $180$ validation paths.
The learning rate is halved, down to a minimum of $10^{-5}$, if this loss has not decreased by more than the fraction $5\cdot10^{-4}$ of its value for more than five evaluations, and we keep the parameters with the smallest loss.

\paragraph{Evaluation.}
For each trained model, we generate ten sets of paths with new Gaussian variables, each set with as many paths as the test set ($180$).
All models use the same ten sets of Gaussian variables.
For each set, we compute the loss against all test paths and the relative errors of the pointwise mean and the pointwise standard deviation of the paths against those of the test paths, both in the norm of \eqref{eq:app_energy}.
For real data, we compute the same numbers for four blocks of real training paths of the same size.
The score is the mean loss over the ten sets minus its mean over these four blocks.
Its standard error is $(s_{\mathrm{set}}^2/10+s_{\mathrm{block}}^2/4)^{1/2}$, where $s_{\mathrm{set}}^2$ and $s_{\mathrm{block}}^2$ are the sample variances of the loss over the sets and the blocks.

The blocks cancel in the difference between the scores of two models, and all models use the same ten sets of Gaussian variables, so we give the standard error of this difference over the sets.
The score of FNO is larger than that of FNO-CF by $4.7$ to $14$ of these standard errors in the six cases.
With its standard error, the score of FNO-CF minus that of NORS is $-0.020\pm0.012$ at $w=16$ on the dynamic $\boldsymbol{\Phi}^4_1$ model and $0.069\pm0.028$ at $w=8$ on the dynamic $\boldsymbol{\Phi}^4_2$ model, and in the other four cases this difference is at least $3.2$ standard errors away from zero.
On the dynamic $\boldsymbol{\Phi}^4_2$ model, the score of \mbox{NORS + BPHZ} minus that of NORS is $-0.002\pm0.011$, $-0.001\pm0.006$ and $-0.016\pm0.008$ at $w=8$, $16$ and $32$.
Without the selection on the validation paths, i.e., with the parameters after the last epoch, the scores on the dynamic $\boldsymbol{\Phi}^4_1$ model at $w=8$, $16$ and $32$ are $0.610$, $0.608$ and $0.590$ for FNO, $0.261$, $0.274$ and $0.307$ for FNO-CF and $0.592$, $0.298$ and $0.249$ for NORS.
The comparisons of FNO-CF with FNO and NORS in Section~\ref{sec:generator} thus hold also after the last epoch.

\begin{figure}[ht]
\centering
\includegraphics[width=\textwidth]{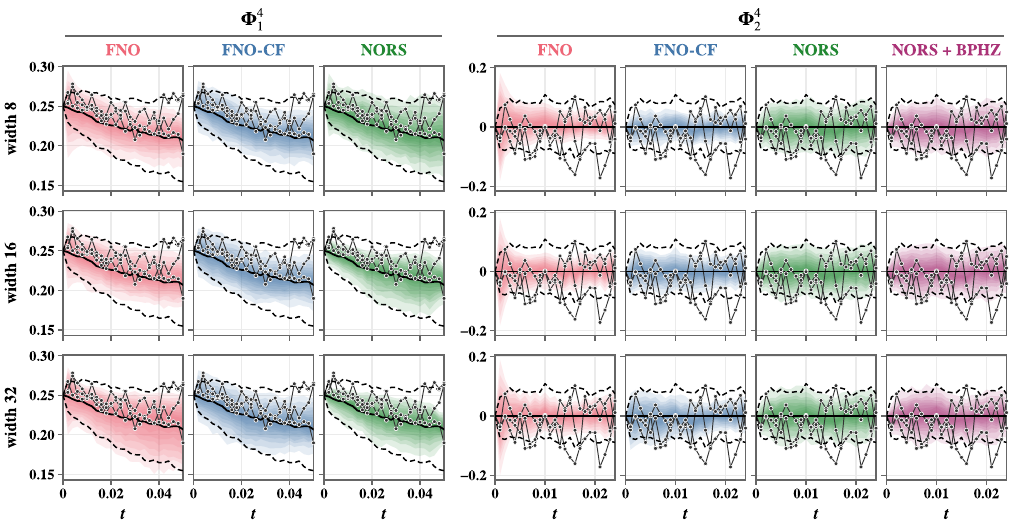}
\caption{Generated paths and test paths as in Figure~\ref{fig:generator}, at the widths $8$, $16$ and $32$.}
\label{fig:generator_all}
\end{figure}

Figure~\ref{fig:generator} and Figure~\ref{fig:generator_all}, which adds $w=16$, show the first set at $x=1/2$ on the dynamic $\boldsymbol{\Phi}^4_1$ model and at $x=(16/31,16/31)$ on the dynamic $\boldsymbol{\Phi}^4_2$ model, at every second time $t_m$, with the $5$--$95\%$, $10$--$90\%$, \dots, $45$--$55\%$ quantile ranges of the generated paths as shaded bands.

\begin{table}[!ht]
\caption{Score with its standard error and relative $L^2$ errors of the pointwise mean and standard deviation of the generated paths, averaged over the ten sets, and the same errors for blocks of real training paths.}
\label{tab:generator_all}
\centering
\small
\begin{tblr}{
  width = \linewidth, colspec = {Q[l,m] Q[c,m] X[1.3,c,m] X[c,m] X[c,m] X[1.3,c,m] X[c,m] X[c,m]},
  colsep = 4pt, rowsep = 1.2pt,
  column{1} = {leftsep=0pt}, column{Z} = {rightsep=0pt},
  cell{6-8}{3-Z} = {bg=resultbg},
  row{1,2} = {rowsep=2pt},
  hline{1,Z} = {0.8pt}, hline{3} = {0.5pt}, hline{6,9,12,15} = {0.3pt},
  hline{2} = {3-5}{0.3pt,lr,endpos}, hline{2} = {6-8}{0.3pt,lr,endpos},
}
\SetCell[r=2]{l,m} Model & \SetCell[r=2]{c,m} Width & \SetCell[c=3]{c} $\boldsymbol{\Phi}^4_1$ & & & \SetCell[c=3]{c} $\boldsymbol{\Phi}^4_2$ & & \\
 & & Score & Mean & SD & Score & Mean & SD\\
\SetCell[r=3]{l,m} FNO & $8$ & $0.432\pm0.015$ & $0.0138$ & $0.400$ & $1.416\pm0.093$ & $0.0125$ & $0.525$\\
 & $16$ & $0.417\pm0.031$ & $0.0145$ & $0.391$ & $2.801\pm0.354$ & $0.0138$ & $0.458$\\
 & $32$ & $0.552\pm0.027$ & $0.0156$ & $0.397$ & $2.529\pm0.148$ & $0.0122$ & $0.466$\\
\SetCell[r=3]{l,m} \mbox{FNO-CF} & $8$ & $0.255\pm0.013$ & $0.0115$ & $0.248$ & $0.260\pm0.028$ & $0.0113$ & $0.278$\\
 & $16$ & $0.274\pm0.012$ & $0.0117$ & $0.245$ & $0.407\pm0.036$ & $0.0114$ & $0.198$\\
 & $32$ & $0.303\pm0.014$ & $0.0115$ & $0.239$ & $0.613\pm0.040$ & $0.0122$ & $0.406$\\
\SetCell[r=3]{l,m} NORS & $8$ & $0.586\pm0.028$ & $0.0130$ & $0.250$ & $0.191\pm0.025$ & $0.0112$ & $0.125$\\
 & $16$ & $0.294\pm0.011$ & $0.0120$ & $0.323$ & $0.229\pm0.031$ & $0.0110$ & $0.126$\\
 & $32$ & $0.252\pm0.013$ & $0.0115$ & $0.336$ & $0.273\pm0.025$ & $0.0110$ & $0.135$\\
\SetCell[r=3]{l,m} \mbox{NORS + BPHZ} & $8$ & \SetCell[r=3,c=3]{c,m} same as NORS & & & $0.189\pm0.028$ & $0.0112$ & $0.126$\\
 & $16$ &  & & & $0.229\pm0.029$ & $0.0110$ & $0.126$\\
 & $32$ &  & & & $0.257\pm0.030$ & $0.0112$ & $0.134$\\
Training paths & & $0$ & $0.0103$ & $0.0653$ & $0$ & $0.0108$ & $0.0748$\\
\end{tblr}
\end{table}

\section{Future Directions}
\label{app:future}
For subcritical SPDEs, the divergent products in MFVs correspond to finitely many trees of negative degree \citep{hairer2014theory}, and \texttt{BPHZ-Renorm} renormalizes these products according to the BPHZ renormalization \citep{bruned2019algebraic}.
However, the critical two-dimensional stochastic heat equation has infinitely many such trees, and its solution is constructed by coarse-graining the noise \citep{caravenna2023critical}.
Furthermore, since this solution becomes independent of the noise in the continuum limit \citep{gu2025black}, one needs to learn its law instead of a map from the noise.
Therefore, an important future direction is to design renormalization-group (RG) enhanced NOs that coarse-grain the noise scale by scale and learn the law of the solution, as FNO-CF does in Section~\ref{sec:generator}.

Besides the current increment used by FNO-CF, Definition~\ref{def:causal} admits a broad class of causal features, such as the signature of the noise up to $t_m$ \citep{lyons2014rough}, MFVs, and their combinations indexed by multi-indices instead of trees \citep{linares2023structure,bruned2024topdown}.
It is then natural to ask which causal features of lowest dimension give a fixed NO its best performance for a given equation.
Therefore, another important future direction is to explore more valid causal features in this class.

\end{document}